\documentclass[10pt,twocolumn,letterpaper]{article}
\PassOptionsToPackage{table}{xcolor}
\usepackage[pagenumbers]{cvpr}

\usepackage{amsmath,amsfonts,bm}

\def\eqref#1{equation~\ref{#1}}

\def\1{\bm{1}}

\DeclareMathAlphabet{\mathsfit}{\encodingdefault}{\sfdefault}{m}{sl}
\SetMathAlphabet{\mathsfit}{bold}{\encodingdefault}{\sfdefault}{bx}{n}

\newcommand{\R}{\mathbb{R}}

\usepackage{mathtools,amsthm}
\usepackage{array,multirow}
\usepackage{float,placeins,longtable}
\usepackage{algorithm,algpseudocode}
\usepackage{microtype,needspace}
\usepackage[nospread]{flushend}
\definecolor{cvprblue}{rgb}{0.21,0.49,0.74}
\usepackage[pagebackref,breaklinks,colorlinks,allcolors=cvprblue]{hyperref}
\hypersetup{
  pdftitle={PNFSurf: Gaussian Surface Reconstruction Guided by Projective Normal Fields},
  pdfauthor={Jianan Zou, Haihong Xiao, Jiayi Kong, Junhui Hou, Wenping Wang, Ying He}
}

\newcommand{\rankfirst}[1]{\cellcolor{red!20}#1}
\newcommand{\ranksecond}[1]{\cellcolor{orange!25}#1}
\newcommand{\rankthird}[1]{\cellcolor{yellow!30}#1}

\newcommand{\method}{PNFSurf\xspace}

\newcommand{\Cset}{\mathcal{C}}
\newcommand{\ip}[2]{\left\langle #1,#2\right\rangle}
\newcommand{\norm}[1]{\left\lVert #1\right\rVert}
\newcommand{\red}[1]{#1}

\newcommand{\suppfinalfigurewidth}{0.933}
\newcommand{\supplementarybibliography}{}

\newtheorem{proposition}{Proposition}[section]
\newtheorem{theorem}[proposition]{Theorem}

\def\confName{CVPR}
\def\confYear{2027}
\title{PNFSurf: Gaussian Surface Reconstruction Guided by Projective Normal Fields}
\author{
  Jianan Zou\textsuperscript{1}\hspace{1.65em}%
  Haihong Xiao\textsuperscript{2}\hspace{1.65em}%
  Jiayi Kong\textsuperscript{3}\hspace{1.65em}%
  Junhui Hou\textsuperscript{4}\hspace{1.65em}%
  Wenping Wang\textsuperscript{5}\hspace{1.65em}%
  Ying He\textsuperscript{3}\thanks{Corresponding author}\\[4pt]
  \textsuperscript{1}\,South China University of Technology\qquad%
  \textsuperscript{2}\,Hefei University of Technology\\
  \textsuperscript{3}\,Nanyang Technological University\quad%
  \textsuperscript{4}\,City University of Hong Kong\quad%
  \textsuperscript{5}\,Texas A\&M University
}
\makeatletter
\patchcmd{\@maketitle}{\vskip .375in}{\vskip 17pt}{}{\PackageError{PNFSurf}{Unexpected CVPR title format}{}}
\patchcmd{\@maketitle}{\vspace*{24pt}}{\vspace*{14pt}}{}{\PackageError{PNFSurf}{Unexpected CVPR title format}{}}
\patchcmd{\@maketitle}{\vspace*{12pt}}{\vspace*{0pt}}{}{\PackageError{PNFSurf}{Unexpected CVPR title format}{}}
\makeatother

\begin{document}
\flushbottom
\setcounter{dbltopnumber}{2}
\renewcommand{\dbltopfraction}{0.94}
\renewcommand{\topfraction}{0.9}
\renewcommand{\textfraction}{0.05}
\maketitle

\AtEndEnvironment{abstract}{%
  \unskip\space Our project page is available at \mbox{\url{https://elezou.github.io/PNFSurf/}}.%
}
\begin{abstract}
Recovering coherent surfaces from 3D Gaussian representations
remains challenging when weak texture, occlusion, and uneven
camera coverage leave local geometry ambiguous. We introduce \method{}, a projective normal field framework for multi-view surface reconstruction. A visibility- and appearance-guided graph aggregates normal-axis evidence across compatible Gaussians, while Gaussian-aware anchors
combine covariance-derived axes with neighborhood geometry. A rendering term aligns alpha-composited field tensors with normal projectors derived from the current rendered depth, incorporating image-space geometric consistency into field inference. With geometry and rendering evidence fixed and positive anchoring weights, the field objective is strongly convex and admits a unique global minimizer. We alternate field inference with Gaussian optimization, using the inferred field to guide orientations and positions while enforcing depth-normal and cross-view consistency. Experiments span object benchmarks (DTU and NeRF-Synthetic), indoor benchmarks (Replica, ScanNet++, and MuSHRoom), and
mixed indoor/outdoor benchmarks (Tanks and Temples and
Mip-NeRF~360). Integrations with PGSR and AmbiSuR improve surface reconstruction
quality over their respective backbones, while rendering evaluations show competitive performance. These results demonstrate the benefits of normal-field guidance across different
Gaussian reconstruction pipelines.
\end{abstract}

\section{Introduction}
\label{sec:intro}

Differentiable rendering techniques, including neural radiance fields (NeRFs)~\citep{mildenhall2020nerf} and 3D Gaussian splatting (3DGS)~\citep{kerbl2023}, have substantially advanced multi-view reconstruction and novel-view synthesis by optimizing 3D representations directly from posed images. Accurate surface recovery nevertheless remains challenging. Weakly textured object surfaces, nearly uniform indoor structures, and outdoor facades and paved ground provide limited photometric
cues. Occlusions and uneven camera coverage further restrict geometric support, while nearby observations may originate from distinct surfaces. High rendering quality therefore does not necessarily imply accurate geometry. Reliable reconstruction requires combining uncertain local observations into coherent geometric evidence while preserving
surface boundaries. 

Existing approaches address this ambiguity through explicit surface representations, geometric consistency, and additional
priors. Neural implicit surface methods, including
NeuS~\citep{wang2021neus}, VolSDF~\citep{yariv2021volsdf}, and UNISURF~\citep{oechsle2021unisurf}, connect image
formation to signed-distance or occupancy fields but require repeated field evaluations along camera rays. Gaussian-based methods retain efficient rasterization while introducing geometric structure. 2DGS~\citep{huang2024gs2d},
Gaussian Surfels~\citep{surfels}, and
PGSR~\citep{chen2024pgsr} adopt planar Gaussian primitives, with PGSR additionally enforcing single- and multi-view consistency.
AmbiSuR~\citep{li2026ambisur} addresses photometric ambiguities, while PlanarGS~\citep{jin2025planargs}
introduces planar priors and depth-normal guidance for indoor reconstruction. We address a complementary challenge: jointly reconciling uncertain orientation cues across compatible primitives so that their local tangent planes describe a coherent surface.

\begin{figure}[!h]
    \centering
    \includegraphics[width=\linewidth]{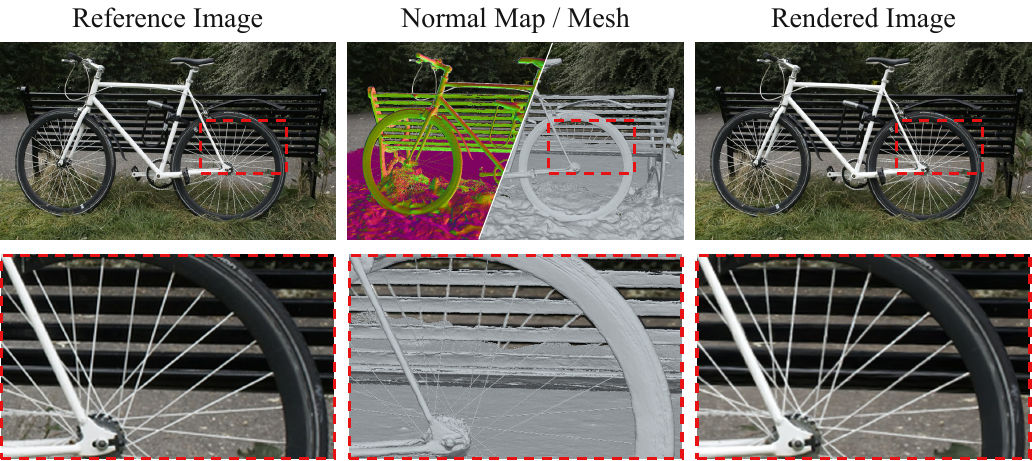}
    \vspace{-0.1in}  \caption{Reconstruction of the \textit{bicycle} scene from Mip-NeRF~360 using \method{}-P. Columns show the reference image, normal map and mesh visualizations, and the rendered image. }
    \label{fig:teaser}
\end{figure}

We introduce \method{}, a framework that guides Gaussian surface reconstruction with a jointly inferred normal-axis field. Our formulation builds on Projective Normal Fields (PNF)~\citep{kong2026pnf}, which estimates sign-invariant orientation tensors from point clouds through convex optimization. This representation suits Gaussian geometry because a
covariance-derived normal axis has no preferred sign. \method{} combines Gaussian-aware geometric evidence with image-space constraints on rendered field tensors. We alternate field inference with Gaussian optimization, holding the inferred field fixed while updating the Gaussian primitives. This process coordinates local tangent geometry without requiring a global inside--outside orientation. 

We implement \method{} with PGSR and AmbiSuR, yielding \method{}-P and \method{}-A.
Both improve mean surface reconstruction over their
respective backbones on the evaluated object and scene reconstruction benchmarks.
On DTU, mean Chamfer distance decreases from
0.52 to 0.45\,mm with PGSR and from 0.46 to 0.44\,mm
with AmbiSuR. Across Replica, ScanNet++, and MuSHRoom,
\method{}-A achieves the lowest mean Chamfer distance
and highest mean F-score among the compared methods.
Experiments on NeRF-Synthetic and Tanks and Temples
further demonstrate reconstruction improvements, while
Mip-NeRF~360 evaluations show competitive rendering quality for both variants. Figure~\ref{fig:teaser} illustrates a representative result.

Our main contributions are threefold. (1) We construct a visibility- and appearance-guided graph that combines spatial and normal-axis compatibility, shared view coverage, depth agreement, opacity, and radiance similarity to aggregate evidence across compatible Gaussians. (2) We formulate a rendering-aware PNF objective that
incorporates image-space geometric constraints through
alpha-composited field tensors.
We establish strong convexity and a unique global minimizer
when geometric and rendering evidence is fixed and anchoring
weights are positive. (3) We develop a modular alternating framework that transfers
inferred normal-field information to Gaussian orientations and positions while enforcing depth-normal and cross-view consistency. Integrations with PGSR and AmbiSuR demonstrate its
effectiveness with different reconstruction backbones.
\section{Related work}
\label{sec:related}

\noindent\textbf{Neural implicit surface reconstruction.}
Structure-from-Motion (SfM)~\citep{schonberger2016sfm} estimates camera poses and sparse geometry, providing a foundation for dense reconstruction. Neural rendering methods optimize continuous scene representations from posed images. NeRF~\citep{mildenhall2020nerf} models volumetric density and radiance for novel view synthesis, while neural implicit surface methods~\citep{yariv2020idr,oechsle2021unisurf,wang2021neus,yariv2021volsdf} explicitly connect image formation to surface geometry through occupancy or signed-distance representations. Subsequent advances in representation, rendering, and optimization~\citep{muller2022instant,wang2023neus2,li2023neuralangelo,toussaint2025probesdf} improve efficiency and reconstruction quality. Nevertheless, repeated field evaluations and ray sampling remain significant computational costs, motivating explicit representations with efficient rasterization.

\noindent\textbf{Surface reconstruction with Gaussian splatting.} 3DGS~\citep{kerbl2023} enables efficient scene optimization and rendering using explicit Gaussian primitives. Recovering surfaces from this representation requires additional geometric structure. SuGaR~\citep{guedon2024sugar} encourages surface alignment, while 2DGS~\citep{huang2024gs2d}, Gaussian Surfels~\citep{surfels}, and PGSR~\citep{chen2024pgsr} adopt planar Gaussian primitives together with geometric regularization. Other approaches recover surfaces from Gaussian opacity fields~\citep{yu2024gof_tog}, model geometry fields using Gaussian surfels~\citep{jiang2025geometryfield}, or combine Gaussian representations with signed-distance fields~\citep{yu2024gsdf,gao2025surfacesplat}. Related mesh-native methods directly optimize explicit surface geometry~\citep{weidenfeller2026adele}. Complementary developments improve rendering quality and scalability through anti-aliasing~\citep{yu2024mipsplatting}, structured anchors~\citep{lu2024scaffoldgs}, and frequency control~\citep{zhang2024fregs}. We complement them by jointly inferring an auxiliary normal field over compatible Gaussian primitives.

\noindent\textbf{Geometric priors.}
Photometric ambiguity motivates constraints beyond image reconstruction losses. AmbiSuR~\citep{li2026ambisur} explicitly addresses ambiguities in Gaussian reconstruction, while MGSR~\citep{zhou2025mgsr} accounts for challenging illumination conditions. Monocular depth and normal estimates provide geometric supervision for both implicit fields~\citep{yu2022monosdf} and Gaussian representations~\citep{turkulainen2025dnsplatter}. For indoor scenes, PlanarGS~\citep{jin2025planargs} incorporates vision-language planar priors, whereas PlanarSplatting~\citep{tan2025planarsplatting} directly optimizes planar surface primitives. Sparse2DGS~\citep{wu2025sparse2dgs} uses learned multi-view stereo for initialization and geometric guidance, and QuickSplat~\citep{liu2025quicksplat} learns Gaussian initialization and subsequent optimization updates. Geometric evidence is also combined across observations through multi-view normal integration~\citep{cao2024supernormal} and dense mapping~\citep{zhu2022niceslam,sandstrom2023pointslam}.

\noindent\textbf{Normal-field inference.}
Classical approaches estimate local normal axes through PCA-based tangent-plane fitting and propagate their orientations over neighborhood graphs~\citep{hoppe1992surface}. iPSR~\citep{ipsr} alternates between point orientation and surface reconstruction. GCNO~\citep{xu2023globally} formulates normal orientation as an optimization problem by regularizing the generalized winding-number field, while WNNC~\citep{lin2024fast} enforces consistency between normals and the negative gradient of the induced winding-number field. Another line of work exploits sign-invariant normal information to reconstruct surfaces from unoriented points. VAD~\citep{kong2025vad} optimizes bidirectional normals through consistency between local projection-distance fields and uses the resulting directions to construct an unsigned distance field (UDF). PNF~\citep{kong2026pnf} jointly estimates sign-invariant
normal-axis tensors through strongly convex inference on
a fixed point-cloud graph and uses the inferred axes and
directional confidence for UDF construction.
Our method brings this field representation into iterative
Gaussian reconstruction, where both the geometry and
image-derived evidence evolve during optimization.

\section{Preliminaries}
\label{sec:setup}

\noindent\textbf{3D Gaussian splatting.} Given calibrated RGB images $\{I_m\}_{m=1}^M$ of an object or scene and their camera parameters $\{\Pi_m\}_{m=1}^M$, we represent the scene using $N$ anisotropic Gaussians $\mathcal{G}=\{(\boldsymbol{\mu}_i,\boldsymbol{\Sigma}_i,\alpha_i,\mathbf{c}_i)\}_{i=1}^N$, where $\boldsymbol{\mu}_i\in\R^3$ is the center, $\boldsymbol{\Sigma}_i\in\mathbb{S}_{++}^3$ is the covariance, $\alpha_i\in[0,1]$ is the opacity, and $\mathbf{c}_i$ contains the view-dependent color parameters. Differentiable splatting renders an RGB image and a depth map from each camera $\Pi_m$. A unit eigenvector $\mathbf{n}_i$ associated with the smallest eigenvalue of $\boldsymbol{\Sigma}_i$ provides a local surface-normal cue. We represent its unoriented axis by the rank-one projector 
$\mathbf{Q}_i^G=\mathbf{n}_i \mathbf{n}_i^\top$, which is unchanged when $\mathbf{n}_i$ is replaced by $-\mathbf{n}_i$. The axis is uniquely determined when the smallest covariance eigenvalue is simple.

\noindent\textbf{Projective normal fields.}
A rank-one projector specifies a single normal axis. To accommodate ambiguous or competing directional evidence, PNF~\citep{kong2026pnf} relaxes the non-convex set of these projectors to its convex hull $\Cset=\{\mathbf{X}\in\mathbb{S}^3:\mathbf{X}\succeq0,\operatorname{tr}(\mathbf{X})=1\}$,
where $\mathbb{S}^3$ denotes the space of real symmetric $3\times3$ matrices. We associate each Gaussian with a soft field tensor $\mathbf{P}_i\in\Cset$, forming the projective normal field $\mathbf{P}=(\mathbf{P}_1,\ldots,\mathbf{P}_N)$. Write the spectral decomposition as 
$\mathbf{P}_i=\mathbf{U}_i\operatorname{diag}(\lambda_{i1},\lambda_{i2},\lambda_{i3})\mathbf{U}_i^\top$, where $\mathbf{U}_i$ is an orthogonal matrix. Its eigenvalues satisfy
$\lambda_{i1}\geq\lambda_{i2}\geq\lambda_{i3}\geq0$
and $\sum_{k=1}^3\lambda_{ik}=1$.
The spectrum describes directional concentration: a rank-one tensor concentrates all weight on one unoriented axis, whereas multiple substantial eigenvalues retain competing directional preferences.
A unit principal eigenvector $\mathbf u_{i1}$ defines a
nearest rank-one projector
$\mathbf u_{i1}\mathbf u_{i1}^{\top}$ to $\mathbf P_i$
in the Frobenius norm.
This projector is unique when $\lambda_{i1}>\lambda_{i2}$.

\begin{figure*}[h]
  \centering
  \includegraphics[width=\textwidth]{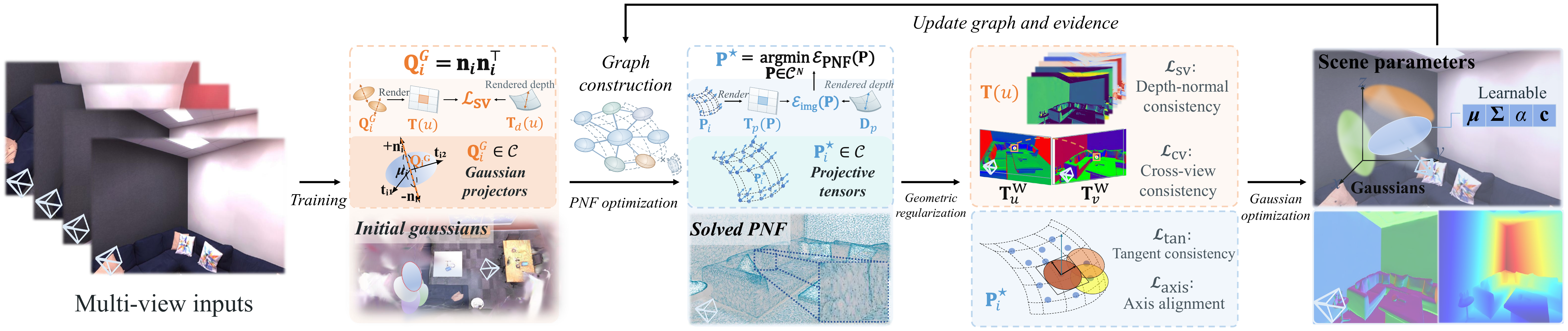}
  \vspace{-0.1in}
\caption{Overview of \method{}. An initial Gaussian reconstruction provides the graph, anchors, and rendered-depth normal targets. With this evidence fixed, projected FISTA infers a soft normal-axis field from geometric and rendered-field consistency. The field then guides Gaussian orientations and positions, while rendered-projector losses enforce depth-normal and cross-view consistency. We alternate field inference and Gaussian optimization, refreshing the graph and evidence as the geometry evolves.}
  \label{fig:overview}
\end{figure*}

\section{Method}
\label{sec:method}

\method{} augments a Gaussian reconstruction backbone
with alternating normal-field inference and Gaussian
optimization.
We first train PGSR~\citep{chen2024pgsr} or
AmbiSuR~\citep{li2026ambisur} for 15,000 iterations
to obtain an initial reconstruction.
From the current Gaussians, we construct a connectivity
graph, Gaussian-aware anchors, and depth-normal targets.
Holding this evidence fixed, we infer a soft normal-axis
field from geometric and rendered-field consistency.
The inferred field then guides Gaussian orientations and
positions, while rendered-projector losses enforce
depth-normal and cross-view consistency.
We refresh the graph and evidence as the geometry evolves.
Figure~\ref{fig:overview} summarizes the pipeline.
\subsection{Visibility- and appearance-guided graph}\label{sec:evidence}

We construct a symmetrized $k$-nearest-neighbor graph
over Gaussian centers.
Opacity, normal-axis agreement, shared-view coverage,
and depth-discontinuity tests filter the spatial candidates
to form the gated graph $E_0$.
For each retained edge, define
$\mathbf d_{ij}=\boldsymbol\mu_j-\boldsymbol\mu_i$ and
$\mathbf r_{ij}=\mathbf d_{ij}/\|\mathbf d_{ij}\|_2$,
and let $s$ denote the median retained edge length.
We assign each edge a weight combining six compatibility
factors.

\noindent\textbf{Spatial, orientation, and opacity support.}
Spatial proximity
$\kappa_{ij}^{\rm dist}
=\exp(-\|\mathbf d_{ij}\|_2^2/(2s^2))$
favors nearby centers.
Normal-axis agreement
$\kappa_{ij}^{\rm norm}
=(\mathbf n_i^\top\mathbf n_j)^2$
favors compatible tangent-plane orientations and is
invariant to normal reversal.
Opacity weighting
$\kappa_{ij}^{\rm opac}=\sqrt{\alpha_i\alpha_j}$
reduces the influence of low-opacity primitives.

\noindent\textbf{Shared view coverage and depth compatibility.}
Let $V_i$ contain the training views in which Gaussian
$i$'s center lies in front of the camera and projects
inside the image.
This center-based proxy measures view coverage without
explicitly resolving occlusion.
We retain only pairs with $V_{ij}=V_i\cap V_j\neq\varnothing$
and define
$\kappa_{ij}^{\rm vis}
=|V_{ij}|/\sqrt{|V_i||V_j|}$.
This normalized overlap favors Gaussians covered by similar
sets of cameras.
We also use
$\kappa_{ij}^{\rm depth}
=\exp(-\bar\delta^z_{ij}/\tau_z)$,
where $\bar\delta^z_{ij}$ is the mean relative depth
difference over shared views and $\tau_z>0$ controls
the decay.
This soft weight complements the hard rejection of
recurring depth jumps.

\noindent\textbf{Radiance similarity.}
Nearby Gaussians on a common surface often have similar
appearance within locally uniform regions.
Let $\widehat{\mathbf c}_i^{(m)}$ be Gaussian $i$'s
predicted RGB value in the viewing direction of camera $m$.
We define
$
D_{ij}^{\rm rad}
=
\frac{1}{|V_{ij}|}
\sum_{m\in V_{ij}}
\left\|
\widehat{\mathbf c}_i^{(m)}
-\widehat{\mathbf c}_j^{(m)}
\right\|_2^2
$ and $
\kappa_{ij}^{\rm rad}
=
\exp\!\left(-\frac{D_{ij}^{\rm rad}}
{2\tau_{\rm rad}^2}\right)$.
Radiance remains a soft compatibility cue: appearance
may vary within one surface, while distinct surfaces
may have similar colors.

\begin{figure}[t]
  \centering  \includegraphics[width=\linewidth]{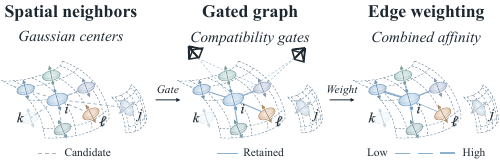} \vspace{-0.1in}
\caption{Visibility- and appearance-guided graph construction. Spatial kNN candidates (left) are filtered by opacity, normal-axis agreement, shared-view coverage, and depth
continuity to form the gated graph $E_0$ (middle). Edges $(i,j)$ and $(i,k)$ are rejected by the depth and
opacity gates, respectively.
Retained edges receive affinity weights $\omega_{ij}$
(right), with thicker lines indicating larger weights.
Radiance disagreement attenuates the weight of
$(i,\ell)$ without removing the edge.}
  \label{fig:graph-construction}
\end{figure}

\noindent\textbf{Edge weights.} The combined edge weight is
\[
\omega_{ij}
=
\kappa_{ij}^{\rm dist}
\kappa_{ij}^{\rm norm}
\kappa_{ij}^{\rm opac}
\kappa_{ij}^{\rm vis}
\kappa_{ij}^{\rm depth}
\kappa_{ij}^{\rm rad}.
\]
All factors are symmetric and lie in $[0,1]$.
Their product therefore attenuates interactions when any
cue indicates low compatibility.
The graph and its weights remain fixed during each field
solve.
Figure~\ref{fig:graph-construction} illustrates the construction.

\subsection{Gaussian-aware anchors}
\label{subsec:anchors}

We combine two complementary orientation cues: the spatial arrangement of neighboring Gaussian centers and each Gaussian's covariance-derived axis. Consider Gaussian $i$. For the neighbors $\mathcal N(i)$ in the gated graph $E_0$, we compute the local
scatter matrix $\mathbf{S}_i=
 \frac{1}{|\mathcal N(i)|}
 \sum_{j\in\mathcal N(i)}
 \frac{\mathbf{d}_{ij}\mathbf{d}_{ij}^\top}{s^2}$, which summarizes how points spread around $\boldsymbol{\mu}_i$. Its eigenvectors describe the principal directions of that spread, and its eigenvalues measure the amount of spread along those directions. When neighboring Gaussian centers lie approximately on the same plane, their displacements have little component perpendicular to that plane, so the surface normal is a direction of low scatter. 
 
Following PNF~\citep{kong2026pnf}, we encode this preference with a soft-PCA tensor $\mathbf{A}_i^{\rm PCA}
 =
\exp(-\mathbf{S}_i/\tau_i)/\operatorname{tr}\left(\exp(-\mathbf{S}_i/\tau_i)\right)$,
where $\exp$ denotes the matrix exponential and $\tau_i>0$
is a temperature adapted to the local scatter.
This construction assigns greater weight to low-scatter
directions while retaining multiple candidate axes when
the neighborhood does not determine a unique normal.

We combine this neighborhood cue with the Gaussian
normal-axis projector to form the anchor $\mathbf{A}_i=\eta_i\mathbf{Q}_i^G+(1-\eta_i)\mathbf{A}_i^{\rm PCA}$,
where $\eta_i\in[0,1]$ increases with Gaussian opacity
and the number of supporting views.
Thus, stronger opacity and view support give greater weight
to the covariance-derived axis.
Both component tensors belong to $\Cset$, so their convex
combination is also feasible.

\subsection{Rendering-aware convex PNF inference}
\label{sec:objective}

The field should reconcile neighboring normal-axis cues
and agree with the geometry represented in the training views.
We therefore combine PNF's geometric energy with a
rendered-field consistency term.
During each solve, Gaussian parameters, graph connectivity,
anchors, selected pixels, rendering weights, depth-normal
targets, and confidence weights remain fixed; only
$\mathbf P$ is optimized.

\noindent\textbf{Geometric regularization.}
We retain the geometric energy of point-cloud PNF~\citep{kong2026pnf},  evaluated on the graph $E_0$ with  Gaussian-aware anchors $\mathbf{A}_i$:
\begin{displaymath}
\begin{aligned}
 &\mathcal{E}_{\rm geom}(\mathbf{P})
 = \sum_i \gamma_i\operatorname{tr}(\mathbf{S}_i\mathbf{P}_i)
+\frac12\sum_i\rho_i\norm{\mathbf{P}_i-\mathbf{A}_i}_F^2
 \\ &+\frac12\sum_{(i,j)\in E_0}\omega_{ij}
 \Big[
 \beta_s\norm{\mathbf{P}_i-\mathbf{P}_j}_F^2+\beta_t\norm{(\mathbf{P}_i+\mathbf{P}_j)\mathbf{r}_{ij}}_2^2\\
 &+\beta_q
 \big(\mathbf{r}_{ij}^\top(\mathbf{P}_i-\mathbf{P}_j)\mathbf{r}_{ij}\big)^2
 \Big].
\end{aligned}
\end{displaymath}
Here, $\omega_{ij}$ is the graph edge weight. We require $\rho_i>0$ for every Gaussian and all other coefficients and weights to be nonnegative. 

The trace term measures the spread of neighboring Gaussian
centers along the directions represented by $\mathbf P_i$.
For a rank-one tensor $\mathbf P_i=\mathbf u\mathbf u^\top$
with unit vector $\mathbf u$,
\[
\operatorname{tr}(\mathbf S_i\mathbf P_i)
=
\mathbf u^\top\mathbf S_i\mathbf u
=
\frac{1}{|\mathcal N(i)|}
\sum_{j\in\mathcal N(i)}
\left(\frac{\mathbf u^\top\mathbf d_{ij}}{s}\right)^2.
\]
This is the mean squared distance of neighboring centers
to the plane through $\boldsymbol\mu_i$ with normal
$\mathbf u$, normalized by $s^2$.
For a soft tensor, the trace term averages these directional
penalties according to its eigenvalues.
The anchor term keeps the field close to its local
orientation prior.

The three edge terms encourage agreement between
neighboring tensors, suppress their combined normal response
along each edge, and match their directional quadratic forms.
Up to fixed scale factors, these terms correspond to
discrepancies between the Hessians, midpoint gradients,
and midpoint values of neighboring quadratic models.

\noindent\textbf{Rendered-field consistency.}
A pixel typically receives contributions from several
Gaussians.
Their field tensors should jointly predict an orientation
consistent with the surface implied by the rendered depth.
Let $p=(m,u)$ index a selected valid pixel in training view $m$,
and let $\nu_{pi}$ denote Gaussian $i$'s alpha-compositing
contribution, including its projected footprint, opacity,
and transmittance.
For pixels with sufficient accumulated opacity, define
$b_{pi}=\nu_{pi}/\sum_j\nu_{pj}$.
Using the world-to-camera rotation $\mathbf R_m$,
we render the field as
\[
\mathbf T_p(\mathbf P)
=
\sum_i b_{pi}\mathbf R_m\mathbf P_i\mathbf R_m^\top.
\]
With the rendering weights fixed, this operator is linear
in $\mathbf P$.
It uses the spatial support and visibility of Gaussian
rendering, and maps feasible field tensors to
$\mathbf T_p(\mathbf P)\in\mathcal C$.

From the current rendered depth, we estimate a unit normal
$\hat{\mathbf n}_p^d$ in camera coordinates and form the
fixed target
$\mathbf D_p=\hat{\mathbf n}_p^d(\hat{\mathbf n}_p^d)^\top$.
The rendered-field term is
\[
\mathcal E_{\rm img}(\mathbf P)
=
\frac12\sum_p\omega_p
\|\mathbf T_p(\mathbf P)-\mathbf D_p\|_F^2,
\]
where $\omega_p\geq0$ accounts for pixel validity,
confidence, and normalization.

The shared residual constrains all tensors contributing
to a pixel.
A normalized mixture of feasible tensors can equal a
rank-one normal projector only when every positively
weighted contributor agrees with it in camera coordinates.
Different views constrain different mixtures of the same
field, bringing image-space evidence into joint normal-axis
inference.
Because the targets come from the current rendered depth,
this term enforces geometric self-consistency.

\noindent\textbf{Combined objective.}
We infer the field by solving
\[
\mathbf P^\star
=
\operatorname*{arg\,min}_{\mathbf P\in\mathcal C^N}
\underbrace{
\left[
\mathcal E_{\rm geom}(\mathbf P)
+\lambda_{\rm img}\mathcal E_{\rm img}(\mathbf P)
\right]}_{\mathcal E_{\rm PNF}(\mathbf P)},
\qquad \lambda_{\rm img}\geq0.
\]
With rendering weights and depth-normal targets fixed,
$\mathcal E_{\rm img}$ is a convex quadratic.
Positive anchoring weights make the complete objective
strongly convex with modulus at least
$m_\rho=\min_i\rho_i>0$, yielding a unique global minimizer.
This guarantee applies to each fixed field subproblem.
Gaussian optimization uses the numerical approximation
returned by projected FISTA and holds it fixed during
each Gaussian update.

\begin{figure}[t]
  \centering
  \includegraphics[width=\linewidth]{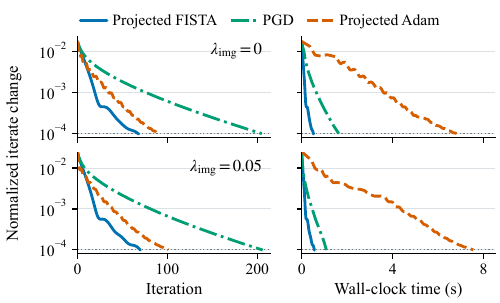}
\caption{Projected solver comparison on fixed PNF subproblems.
The top and bottom rows use $\lambda_{\rm img}=0$ and
$\lambda_{\rm img}=0.05$, respectively.
Normalized iterate change is plotted against iteration count
(left) and wall-clock time (right); dotted lines mark the
$10^{-4}$ stopping threshold.
On these subproblems, projected FISTA reaches the threshold
in fewer iterations and less time than projected gradient
descent (PGD) and projected Adam.}
  \label{fig:convergenceplots}
\end{figure}

\noindent\textbf{Projected FISTA.}
We solve each fixed subproblem using projected
FISTA~\citep{beck2009fista}, which combines accelerated
gradient updates with spectral projection onto the
positive-semidefinite, unit-trace constraint set.
With exact projection and a step size satisfying the
standard FISTA conditions, the objective gap decreases
at the rate $O(t^{-2})$.
Figure~\ref{fig:convergenceplots} compares solver progress;
the supplementary material provides the update rules,
step-size selection, and stopping criterion.

\noindent\textbf{Relation to point-cloud PNF.}
Point-cloud PNF estimates normal axes from fixed point
positions and neighborhood geometry, then uses the inferred
directions for UDF construction.
We retain its tensor representation and geometric energy.
\method{} introduces Gaussian-aware anchors and
visibility- and appearance-guided neighborhoods, adds
image-space constraints through Gaussian rendering,
and uses the inferred field to guide evolving Gaussian
geometry.
In particular, $\mathcal E_{\rm img}$ introduces interactions
between tensors that contribute to the same pixels,
complementing those defined by the spatial graph.
The resulting field subproblem remains convex within
the non-convex reconstruction process.

\subsection{Field-guided Gaussian optimization}
\label{sec:coupling}

We use the inferred field to guide Gaussian orientations and positions, while losses on rendered Gaussian projectors enforce depth-normal and cross-view consistency. Gradients update  Gaussian parameters without passing
through graph construction or field inference.

\noindent\textbf{Axis alignment.} We encourage each Gaussian's covariance-derived normal axis to agree with the inferred field. We weight alignment by the directional confidence  $c_i=\lambda_{i1}-\lambda_{i2}$, where $\lambda_{i1}\geq\lambda_{i2}$ are the two largest eigenvalues of $\mathbf{P}_i^\star$.
A larger eigengap indicates a more clearly defined normal
axis, whereas similar leading eigenvalues indicate directional
ambiguity and reduce the alignment weight. The axis-alignment loss is:
\[
 \mathcal{L}_{\rm axis}=\frac{\sum_i c_i(1-\mathbf{n}_i^\top \mathbf{P}_i^\star \mathbf{n}_i)}{\sum_i c_i},
 \]
which is invariant to normal sign and favors alignment with
the dominant eigenvector of each field tensor.

\noindent\textbf{Tangent consistency.} We use the inferred field to guide the relative positions of neighboring Gaussian centers. For each edge $(i,j)\in E_0$, let $\boldsymbol{\delta}_{ij}=\mathbf{d}_{ij}/s$ denote the normalized center displacement and $\mathbf{P}_{ij}^\star=( \mathbf{P}_i^\star+\mathbf{P}_j^\star)/2$ the average field tensor. We define:
\[
 \mathcal{L}_{\rm tan}
 =
 \frac{
 \sum_{(i,j)\in E_0}
 \omega_{ij}\boldsymbol{\delta}_{ij}^\top \mathbf{P}_{ij}^\star\boldsymbol{\delta}_{ij}
 }{
 \sum_{(i,j)\in E_0}\omega_{ij}
 }.
 \]
When neighboring field tensors concentrate around a common
normal axis, the quadratic form approximates the squared
normal component of their normalized displacement.
Minimizing this loss therefore encourages neighboring centers
to lie along the inferred tangent plane.

\noindent\textbf{Depth-normal consistency.}
We render the current Gaussian projectors $\mathbf{Q}_i^G$ in camera coordinates. Alpha compositing followed by normalization by accumulated opacity yields a tensor $\mathbf{T}(u)$ at each valid pixel. We compare this tensor with $\mathbf{T}_d(u)=\hat {\mathbf{n}}_d(u)\hat{\mathbf{ n}}_d(u)^\top$, where $\hat{\mathbf{n}}_d(u)$ is the unit normal computed from rendered depth. The depth-normal consistency loss is:
\[
 \mathcal{L}_{\rm sv}
 =
 \frac{\sum_u w_u
 \left[1-\ip{\mathbf{T}(u)}{\mathbf{T}_d(u)}_F\right]}
 {\sum_u w_u},
 \]
where $w_u$ weights pixel reliability.
This loss encourages Gaussian orientations to agree with
the local surface geometry implied by the depth map.

\noindent\textbf{Cross-view consistency.}
Observations of the same surface should provide consistent
normal-axis evidence across views.
For corresponding pixels $u\leftrightarrow v$, let
$\mathbf{T}_u^{\rm w}$ and $\mathbf{T}_v^{\rm w}$ denote their rendered tensors
rotated into world coordinates. We define:
\[
 \mathcal{L}_{\rm cv}
 =
 \frac{\sum_{u\leftrightarrow v}w_{uv}
 \left[1-\ip{\mathbf{T}_u^{\rm w}}{\mathbf{T}_v^{\rm w}}_F\right]}
 {\sum_{u\leftrightarrow v}w_{uv}},
 \]
where $w_{uv}$ weights correspondence reliability.
Expressing both tensors in a common frame allows their
orientations to be compared independently of camera pose.
The inner product favors agreement on a common,
well-defined normal axis.

\noindent\textbf{Gaussian optimization.}
These four terms augment the backbone's photometric and
geometric objective $\mathcal{L}_{\rm base}$:
\[
 \mathcal{L}
 =
 \mathcal{L}_{\rm base}
 +\lambda_a\mathcal{L}_{\rm axis}
 +\lambda_t\mathcal{L}_{\rm tan}
 +\lambda_s\mathcal{L}_{\rm sv}
 +\lambda_c\mathcal{L}_{\rm cv}.
 \] During Gaussian optimization, we hold the inferred field,
depth-normal targets, and reliability weights fixed while updating Gaussian positions, covariances, opacities, and radiance parameters.

\section{Experimental Results}\label{sec:experiments}

\noindent\textbf{Datasets and baselines.}
We evaluate \method{} on benchmarks spanning individual
objects and indoor and outdoor scenes.
Object benchmarks comprise 15 DTU scans~\citep{jensen2014dtu}
and eight NeRF-Synthetic scenes~\citep{mildenhall2020nerf}.
Indoor benchmarks comprise eight Replica
scenes~\citep{straub2019replica} with 100 rendered views each,
four ScanNet++ DSLR sequences~\citep{yeshwanth2023scannetpp},
and five MuSHRoom iPhone sequences~\citep{ren2024mushroom}.
We also evaluate six Tanks and Temples
scenes~\citep{knapitsch2017tanks} and nine Mip-NeRF~360
scenes~\citep{mipnerf360}; both benchmarks include indoor
and outdoor environments.
Our comparisons include Gaussian reconstruction methods
and additional implicit, voxel-based, and rendering baselines, as appropriate for each benchmark.
PGSR~\citep{chen2024pgsr} and AmbiSuR~\citep{li2026ambisur}
serve as our reconstruction backbones and primary baselines.

\noindent\textbf{Metrics.}
For indoor surface reconstruction, we report Chamfer
distance (CD) in centimeters and F-score and normal
consistency (NC) as percentages.
We sample 200,000 points per mesh in a common coordinate
system, fix the sampling seed to 0, and compute F-score
at a 5\,cm threshold.
For DTU, we report CD in millimeters.
For NeRF-Synthetic, we report CD multiplied by $10^2$
and NC as a percentage.
For Tanks and Temples, we report F-score on a scale of $0$--$1$.
Dataset-level results average the scores across the
evaluated objects or scenes.
Rendering quality is measured using PSNR in dB, SSIM,
and LPIPS with VGG features~\citep{zhang2018lpips}.

\noindent\textbf{Implementation details and training strategy.}
We integrate \method{} with PGSR and AmbiSuR, yielding
\method{}-P and \method{}-A, respectively.
Both variants use the Depth Anything~3
(DA3)~\citep{depthanything3} initialization adopted by
AmbiSuR and train for 30,000 iterations.
At iteration 15,000, we construct the graph, begin field
inference, and activate the four additional losses for
Gaussian optimization.
Over the next 5,000 iterations, we linearly increase the
axis-alignment and tangent-consistency weights from zero
to $\lambda_a=0.05$ and $\lambda_t=0.01$, respectively.
We set $\lambda_s=0.1$ and $\lambda_c=0.05$ and use
$k=16$ neighbors for graph construction.
After activation, we solve the PNF subproblem at every
training iteration using projected FISTA with a normalized
iterate-change tolerance of $10^{-4}$.
Each solve warm-starts from the preceding field whenever
compatible with the current Gaussian set.
The supplementary material provides graph-update rules,
solver settings, loss weights, and mesh-extraction details.
\begin{table}[tb]
\centering
\captionsetup{skip=4pt}
\caption{Surface reconstruction and novel-view synthesis
on indoor benchmarks.
Results are averaged over scenes.
CD is in centimeters, F-score and NC are percentages,
and PSNR is in dB.
Red, orange, and yellow mark the three best distinct values
for each dataset and metric; ties share a color.}
\label{tab:main}
\footnotesize
\setlength{\tabcolsep}{2pt}
\renewcommand{\arraystretch}{0.86}
\setlength{\aboverulesep}{1pt}
\setlength{\belowrulesep}{1pt}

\begin{tabular}{*{8}{c}}
\toprule
& \multirow{2}{*}{Method}
& \multicolumn{3}{c}{Reconstruction}
& \multicolumn{3}{c}{Rendering} \\
\cmidrule(lr){3-5}
\cmidrule(lr){6-8}
& & CD $\downarrow$
  & F-score $\uparrow$
  & NC $\uparrow$
  & PSNR $\uparrow$
  & SSIM $\uparrow$
  & LPIPS $\downarrow$ \\
\midrule

\multirow{7}{*}{\rotatebox[origin=c]{90}{\textit{Replica}}} & 3DGS~\cite{kerbl2023} & 16.41 & 30.95 & 62.01 & 38.42 & 0.973 & 0.165 \\
   & 2DGS~\cite{huang2024gs2d} & 11.05 & 51.13 & 79.22 & 38.04 & 0.972 & 0.105 \\
   & GOF~\cite{yu2024gof_tog} & 9.71 & 52.97 & 74.34 & \ranksecond{38.72} & \ranksecond{0.975} & 0.149 \\
   & PGSR~\cite{chen2024pgsr} & 8.51 & 63.67 & 82.48 & 38.09 & 0.973 & 0.101 \\
   & AmbiSuR~\cite{li2026ambisur} & \rankthird{6.15} & \rankthird{72.29} & \rankthird{86.85} & 38.13 & 0.973 & \rankthird{0.081} \\
   \cmidrule(lr){2-8}
   & \textbf{\method{}-P} & \ranksecond{4.95} & \ranksecond{74.77} & \ranksecond{87.97} & \rankfirst{\textbf{38.88}} & \rankfirst{\textbf{0.976}} & \ranksecond{0.073} \\
   & \textbf{\method{}-A} & \rankfirst{\textbf{4.75}} & \rankfirst{\textbf{76.10}} & \rankfirst{\textbf{88.50}} & \rankthird{38.59} & \rankthird{0.974} & \rankfirst{\textbf{0.070}} \\
\midrule

\multirow{7}{*}{\rotatebox[origin=c]{90}{\textit{ScanNet++}}} & 3DGS~\cite{kerbl2023} & 13.35 & 32.46 & 63.75 & \ranksecond{30.22} & \rankfirst{\textbf{0.929}} & 0.246 \\
   & 2DGS~\cite{huang2024gs2d} & 7.20 & 59.59 & 83.33 & 30.04 & \ranksecond{0.928} & \rankthird{0.171} \\
   & GOF~\cite{yu2024gof_tog} & \rankthird{6.04} & 60.35 & 70.96 & \rankfirst{\textbf{30.27}} & \rankfirst{\textbf{0.929}} & 0.250 \\
   & PGSR~\cite{chen2024pgsr} & \rankthird{6.04} & \rankthird{66.72} & \rankthird{85.03} & 29.99 & \ranksecond{0.928} & \ranksecond{0.169} \\
   & AmbiSuR~\cite{li2026ambisur} & 7.67 & 58.64 & 83.06 & 29.24 & 0.922 & 0.179 \\ \cmidrule(lr){2-8}
   & \textbf{\method{}-P} & \ranksecond{3.75} & \ranksecond{77.57} & \rankfirst{\textbf{88.95}} & \rankthird{30.16} & \ranksecond{0.928} & \rankfirst{\textbf{0.162}} \\
   & \textbf{\method{}-A} & \rankfirst{\textbf{3.31}} & \rankfirst{\textbf{84.72}} & \ranksecond{88.86} & 28.59 & \rankthird{0.923} & 0.177 \\
\midrule

\multirow{7}{*}{\rotatebox[origin=c]{90}{\textit{MuSHRoom}}} & 3DGS~\cite{kerbl2023} & 15.62 & 34.63 & 58.60 & \rankfirst{\textbf{26.08}} & \rankthird{0.886} & 0.263 \\
   & 2DGS~\cite{huang2024gs2d} & 10.22 & 51.49 & 71.77 & \rankthird{25.58} & 0.872 & 0.231 \\
   & GOF~\cite{yu2024gof_tog} & 11.72 & 46.89 & 62.75 & 24.87 & 0.863 & 0.294 \\
   & PGSR~\cite{chen2024pgsr} & 11.30 & 56.37 & 72.09 & 25.48 & 0.873 & 0.219 \\
   & AmbiSuR~\cite{li2026ambisur} & \rankthird{6.32} & \rankthird{67.56} & \ranksecond{81.09} & 25.20 & 0.878 & \rankthird{0.217} \\ \cmidrule(lr){2-8}
   & \textbf{\method{}-P} & \ranksecond{5.91} & \ranksecond{68.38} & \rankthird{79.68} & \ranksecond{25.97} & \ranksecond{0.890} & \rankfirst{\textbf{0.198}} \\
   & \textbf{\method{}-A} & \rankfirst{\textbf{4.87}} & \rankfirst{\textbf{72.40}} & \rankfirst{\textbf{82.54}} & 25.51 & \rankfirst{\textbf{0.891}} & \ranksecond{0.206} \\

\bottomrule
\end{tabular}
\end{table}

\begin{figure*}[t]
\centering
\includegraphics[width=\textwidth]{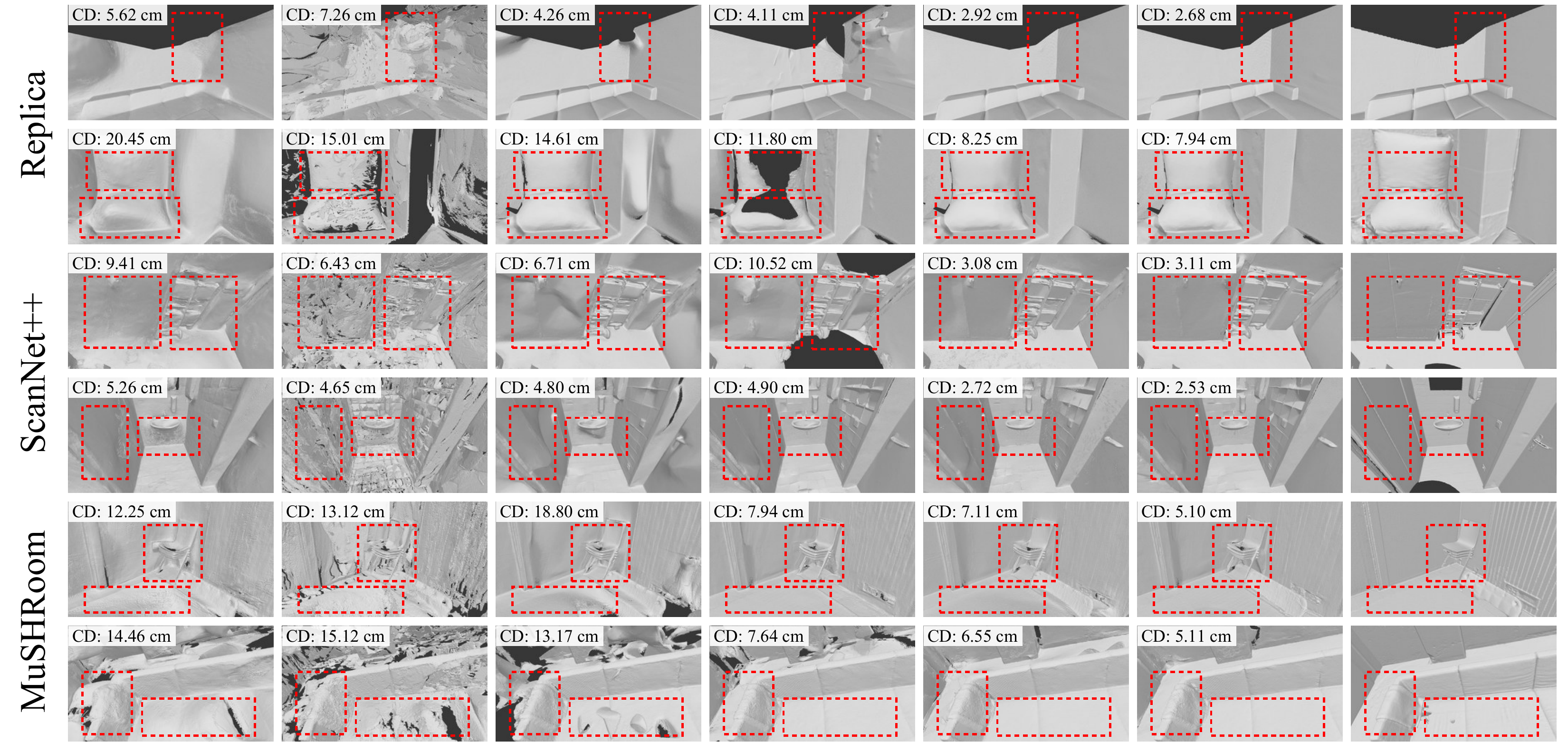}\par
\noindent\makebox[\textwidth][l]{%
\hspace*{0.0407197\textwidth}%
\makebox[0.1363636\textwidth]{2DGS}%
\makebox[0.1363636\textwidth]{GOF}%
\makebox[0.1363636\textwidth]{PGSR}%
\makebox[0.1363636\textwidth]{AmbiSuR}%
\makebox[0.1363636\textwidth]{PNFSurf-P}%
\makebox[0.1363636\textwidth]{PNFSurf-A}%
\makebox[0.1363636\textwidth]{GT}%
}\par
\vspace{-0.1in}
\caption{Qualitative comparison of indoor surface reconstruction on Replica (top two rows), ScanNet++ (middle two rows), and MuSHRoom (bottom two rows). Red dashed boxes highlight differences in surface continuity, planarity, and local detail.}
\label{fig:qualitative-mesh}
\end{figure*}

\noindent\textbf{Indoor surface reconstruction.}
Table~\ref{tab:main} shows that both variants improve
mean CD, F-score, and NC over their respective backbones
on all three indoor benchmarks.
\method{}-A achieves the lowest mean CD and highest
mean F-score among the compared methods.
Its largest gain over AmbiSuR occurs on ScanNet++,
where CD decreases from $7.67$ to $3.31$\,cm and F-score
increases from $58.64\%$ to $84.72\%$. For orientation accuracy, \method{}-A achieves the highest
NC on Replica and MuSHRoom, while \method{}-P ranks
first on ScanNet++.
On MuSHRoom, \method{}-P improves over PGSR but remains
below AmbiSuR in NC.
Applying field guidance to AmbiSuR increases NC from
$81.09\%$ to $82.54\%$, showing that it can complement
the backbone's existing geometric constraints. Figure~\ref{fig:qualitative-mesh} compares the reconstructed surfaces and highlights improved continuity and local structure.

\begin{table}[tbp]
\centering
\caption{Object reconstruction and rendering quality
on DTU and NeRF-Synthetic. CD is in millimeters for DTU and multiplied by $10^{2}$ for NeRF-Synthetic; NC is a percentage and reported DTU runtimes are in hours.}
\vspace{-0.1in}
\label{tab:object-reconstruction}
\footnotesize
\setlength{\tabcolsep}{2pt}
\renewcommand{\arraystretch}{0.95}
\setlength{\aboverulesep}{1pt}
\setlength{\belowrulesep}{1pt}
\resizebox{\linewidth}{!}{%
\begin{tabular}{ccccccc}
\toprule
\multirow{2}{*}{Method}
& \multicolumn{3}{c}{DTU}
& \multicolumn{3}{c}{NeRF-Synthetic} \\
\cmidrule(lr){2-4}
\cmidrule(lr){5-7}
& CD $\downarrow$
& PSNR $\uparrow$
& Time $\downarrow$
& CD $\downarrow$
& NC $\uparrow$
& PSNR $\uparrow$ \\
\midrule

NeuS~\cite{wang2021neus}
& 0.84 & 28.55 & $>12$ & 2.33 & -- & 30.20 \\

2DGS~\cite{huang2024gs2d}
& 0.80 & 34.28 & \ranksecond{0.3}
& 2.13 & 73.22 & 33.09 \\

GOF~\cite{yu2024gof_tog}
& 0.74 & \rankthird{34.91} & 1.2
& 2.29 & 76.74 & \rankthird{33.25} \\

GS2Mesh~\cite{wolf2024gs2mesh}
& 0.68 & \rankfirst{\textbf{35.75}} & \rankfirst{\textbf{0.1}}
& 3.55 & 73.54 & \ranksecond{33.33} \\

VCR-GauS~\cite{chen2024vcrgaus}
& 0.80 & 33.63 & \rankthird{0.4}
& 1.97 & \rankthird{78.30} & 32.33 \\

PGSR~\cite{chen2024pgsr}
& 0.52 & 33.73 & 0.8
& 1.82 & 76.76 & 31.84 \\

MILo~\cite{guedon2025milo}
& 0.68 & \ranksecond{35.05} & 1.1
& 1.77 & 76.04 & \rankfirst{\textbf{33.66}} \\

GeoSVR~\cite{li2025geosvr}
& 0.47 & 30.13 & 1.3  & 1.69 & 74.67 & 31.92 \\

AmbiSuR~\cite{li2026ambisur}
& \rankthird{0.46} & 32.77 & 0.7
& \rankthird{1.67} & 76.81 & 30.46 \\

\midrule

\textbf{\method{}-P}
& \ranksecond{0.45} & 33.17 & 1.9
& \rankfirst{\textbf{1.58}} & \ranksecond{78.75} & 31.48 \\

\textbf{\method{}-A}
& \rankfirst{\textbf{0.44}} & 32.91 & 1.7
& \ranksecond{1.61} & \rankfirst{\textbf{78.86}} & 30.49 \\

\bottomrule
\end{tabular}%
}
\end{table}

\noindent\textbf{Object reconstruction.}
Table~\ref{tab:object-reconstruction} reports results
on DTU and NeRF-Synthetic.
On DTU, \method{}-P reduces mean CD from PGSR's
$0.52$ to $0.45$\,mm, while \method{}-A reduces it
from AmbiSuR's $0.46$ to $0.44$\,mm.
On NeRF-Synthetic, the two variants achieve the lowest
and second-lowest mean CD, respectively, together with
the two highest mean NC values.
These results show that normal-field guidance benefits
object reconstruction with both backbones.

\begin{figure*}[t]
\centering
\includegraphics[width=\textwidth]{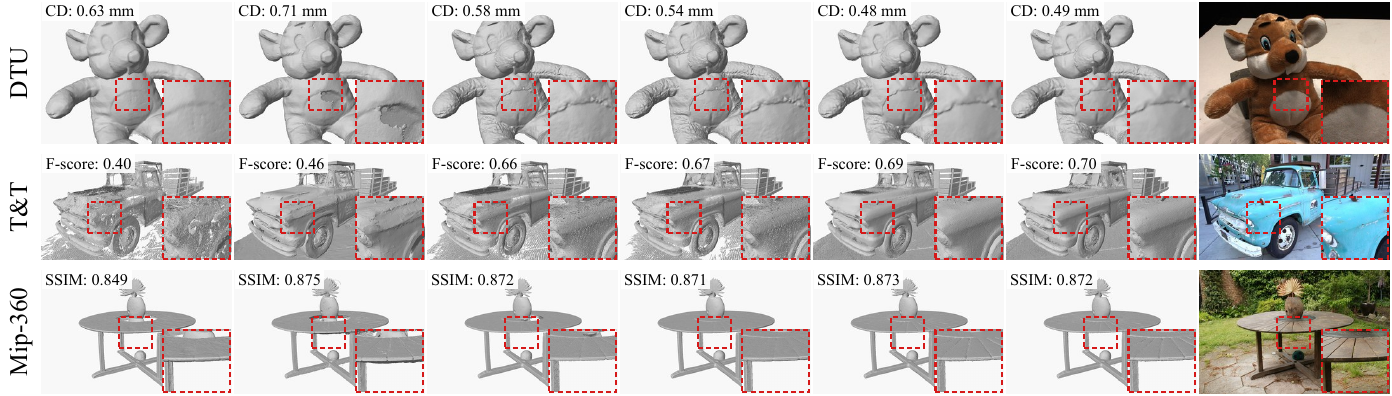}\par
\noindent\makebox[\textwidth][l]{%
\hspace*{0.0287425\textwidth}%
\makebox[0.1387083\textwidth]{2DGS}%
\makebox[0.1387083\textwidth]{GOF}%
\makebox[0.1387083\textwidth]{PGSR}%
\makebox[0.1387083\textwidth]{AmbiSuR}%
\makebox[0.1387083\textwidth]{PNFSurf-P}%
\makebox[0.1387083\textwidth]{PNFSurf-A}%
\makebox[0.1387083\textwidth]{Reference Image}%
}\par
\vspace{-0.1in}
\caption{Qualitative comparison of surface reconstruction on DTU (top), Tanks and Temples (middle), and Mip-NeRF~360 (bottom). Red dashed boxes mark corresponding regions, enlarged
in the lower-right insets to highlight surface continuity
and local detail.
For the \textit{garden} scene, background geometry is
omitted from all mesh visualizations for clarity.}
\label{fig:qualitative-dtu-tnt-mipnerf360}
\end{figure*}

\noindent\textbf{Scene reconstruction.}
Table~\ref{tab:tnt} reports reconstruction results on six
Tanks and Temples scenes spanning indoor and outdoor
environments.
\method{}-P increases mean F-score from PGSR's $0.50$
to $0.53$, while \method{}-A increases it from
AmbiSuR's $0.54$ to $0.56$.
\method{}-A achieves the best or tied-best score
on all six scenes.

\begin{table}[tbp]
\centering
\caption{Novel-view synthesis on Mip-NeRF~360. We report mean PSNR, SSIM, and LPIPS separately for outdoor and indoor scenes. }
\vspace{-0.1in}
\label{tab:mipnerf360}
\footnotesize
\setlength{\tabcolsep}{2.2pt}
\renewcommand{\arraystretch}{0.95}
\setlength{\aboverulesep}{1pt}
\setlength{\belowrulesep}{1pt}
\begin{tabular}{*{7}{c}}
\toprule
\multirow{2}{*}{Method} & \multicolumn{3}{c}{Outdoor} & \multicolumn{3}{c}{Indoor} \\
\cmidrule(lr){2-4}\cmidrule(lr){5-7}
& PSNR$\uparrow$ & SSIM$\uparrow$ & LPIPS$\downarrow$ & PSNR$\uparrow$ & SSIM$\uparrow$ & LPIPS$\downarrow$ \\
\midrule
NeRF~\cite{mildenhall2020nerf} & 21.46 & 0.458 & 0.515 & 26.84 & 0.790 & 0.370 \\
Instant NGP~\cite{muller2022instant} & 22.90 & 0.566 & 0.371 & 29.15 & 0.880 & 0.216 \\
Mip-NeRF 360~\cite{mipnerf360} & 24.47 & 0.691 & 0.283 & \rankfirst{\textbf{31.72}} & 0.917 & 0.180 \\
3DGS~\cite{kerbl2023} & 24.67 & 0.728 & 0.240 & \ranksecond{30.96} & 0.924 & 0.187 \\
SVRaster~\cite{svraster} & 24.68 & 0.738 & 0.206 & \rankthird{30.65} & 0.927 & 0.161 \\
SuGaR~\cite{guedon2024sugar} & 22.93 & 0.629 & 0.356 & 29.43 & 0.906 & 0.225 \\
2DGS~\cite{huang2024gs2d} & 24.34 & 0.717 & 0.278 & 30.16 & 0.916 & 0.195 \\
GOF~\cite{yu2024gof_tog} & \ranksecond{24.82} & \rankthird{0.750} & \rankthird{0.203} & 30.62 & 0.924 & 0.184 \\
VCR-GauS~\cite{chen2024vcrgaus} & 24.31 & 0.707 & 0.280 & 30.53 & 0.921 & 0.184 \\
PGSR~\cite{chen2024pgsr} & 24.76 & \ranksecond{0.752} & \rankthird{0.203} & 30.26 & \ranksecond{0.930} & \ranksecond{0.158} \\
GeoSVR~\cite{li2025geosvr} & \rankfirst{\textbf{24.83}} & 0.738 & 0.218 & 30.46 & 0.921 & 0.172 \\
AmbiSuR~\cite{li2026ambisur} & 24.74 & \ranksecond{0.752} & \ranksecond{0.202} & 30.06 & \rankthird{0.928} & \rankthird{0.159} \\
\midrule
\textbf{\method{}-P} & \rankthird{24.78} & \rankfirst{\textbf{0.753}} & \rankfirst{\textbf{0.201}} & 30.32 & \rankfirst{\textbf{0.932}} & \rankfirst{\textbf{0.155}} \\
\textbf{\method{}-A} & 24.74 & \rankfirst{\textbf{0.753}} & \rankthird{0.203} & 29.94 & \rankthird{0.928} & 0.160 \\
\bottomrule
\end{tabular}
\end{table}

\noindent\textbf{Rendering quality.}
On the three indoor benchmarks, both variants reduce
mean LPIPS relative to their respective backbones,
while SSIM improves or remains unchanged at the
reported precision (Table~\ref{tab:main}).
\method{}-P achieves the highest PSNR and SSIM on Replica
and the lowest LPIPS on ScanNet++ and MuSHRoom.
\method{}-A achieves the lowest LPIPS on Replica and
the highest SSIM on MuSHRoom.
On Mip-NeRF~360, \method{}-P improves all reported
rendering metrics over PGSR for both indoor and outdoor
scenes and achieves the highest SSIM and lowest LPIPS
among the compared methods (Table~\ref{tab:mipnerf360}).

Overall, reconstruction gains with both backbones and
competitive performance against other baselines demonstrate
the effectiveness of normal-field guidance across varied
geometries and acquisition conditions. Figure~\ref{fig:qualitative-dtu-tnt-mipnerf360} shows representative visual comparison on DTU, Tanks and Temples, and Mip-NeRF~360. The supplementary material provides additional visual
comparisons, per-scene results, and ablation studies.

\begin{table}[tbp]
\centering
\caption{Surface reconstruction on six Tanks and Temples
scenes spanning indoor and outdoor environments.
F-score is reported on a scale of $0$--$1$; higher is better.}
\vspace{-0.1in}
\label{tab:tnt}
\footnotesize
\arrayrulecolor{black}
\setlength{\tabcolsep}{2pt}
\renewcommand{\arraystretch}{1.02}
\setlength{\aboverulesep}{1pt}
\setlength{\belowrulesep}{1pt}

\resizebox{\linewidth}{!}{%
\begin{tabular}{@{}*{8}{c}@{}}
\toprule
Method
& Barn
& Caterpillar
& Courthouse
& Ignatius
& Meetingroom
& Truck
& Mean \\
\midrule

2DGS~\cite{huang2024gs2d}
& 0.39 & 0.18 & 0.15 & 0.44 & 0.17 & 0.40 & 0.28 \\

GOF~\cite{yu2024gof_tog}
& 0.43
& \rankthird{0.33}
& \rankthird{0.19}
& 0.59
& 0.20
& 0.46
& 0.36 \\

PGSR~\cite{chen2024pgsr}
& 0.64
& \ranksecond{0.49}
& \rankthird{0.19}
& \rankthird{0.75}
& 0.31
& 0.66
& 0.50 \\

AmbiSuR~\cite{li2026ambisur}
& \rankthird{0.65}
& \ranksecond{0.49}
& \rankfirst{\textbf{0.29}}
& \rankfirst{\textbf{0.77}}
& \ranksecond{0.40}
& \rankthird{0.67}
& \ranksecond{0.54} \\

\midrule

\textbf{\method{}-P}
& \ranksecond{0.66}
& \rankfirst{\textbf{0.50}}
& \ranksecond{0.21}
& \ranksecond{0.76}
& \rankthird{0.37}
& \ranksecond{0.69}
& \rankthird{0.53} \\

\textbf{\method{}-A}
& \rankfirst{\textbf{0.67}}
& \rankfirst{\textbf{0.50}}
& \rankfirst{\textbf{0.29}}
& \rankfirst{\textbf{0.77}}
& \rankfirst{\textbf{0.43}}
& \rankfirst{\textbf{0.70}}
& \rankfirst{\textbf{0.56}} \\

\bottomrule
\end{tabular}%
}
\end{table}

\begin{table}[tbp]
\centering
\caption{DTU reconstruction at matched training time. CD is in millimeters and time in hours. $\Delta$CD and $\Delta$CD (\%) give the absolute and relative CD reductions over each backbone.}
\label{tab:matched-time}
\small
\setlength{\tabcolsep}{4.5pt}
\renewcommand{\arraystretch}{0.92}
\setlength{\aboverulesep}{1pt}
\setlength{\belowrulesep}{1pt}
\begin{tabular}{@{}ccccc@{}}
\toprule
Method & CD$\downarrow$ & Time$\downarrow$ & $\Delta$CD & $\Delta$CD (\%) \\
\midrule
PGSR~\cite{chen2024pgsr} & 0.52 & 1.9 & -- & -- \\
AmbiSuR~\cite{li2026ambisur} & 0.46 & 1.7 & -- & -- \\
\midrule
\textbf{\method{}-P} & \textbf{0.45} & 1.9 & 0.07 & 13.46 \\
\textbf{\method{}-A} & \textbf{0.44} & 1.7 & 0.02 & 4.35 \\
\bottomrule
\end{tabular}
\end{table}

\section{Conclusion}
\label{sec:conclusion} 

We presented \method{}, a modular framework that guides
Gaussian surface reconstruction with projective normal fields.
Visibility- and appearance-guided neighborhoods organize
local orientation evidence, while a rendering term incorporates
depth-derived normal constraints into a strongly convex
field subproblem with fixed evidence.
Alternating field inference with Gaussian optimization
improves mean reconstruction quality with both PGSR
and AmbiSuR across object and scene benchmarks.
In particular, \method{}-A achieves the lowest mean CD
and highest mean F-score on all three indoor benchmarks.

\noindent\textbf{Limitations.} The reconstruction gains come with additional training
cost from repeated field inference. On DTU, \method{}-P and \method{}-A require 1.9 and
1.7 hours, respectively, compared with 0.8 hours for
PGSR and 0.7 hours for AmbiSuR (Table~\ref{tab:object-reconstruction}). Under matched wall-clock budgets, both variants retain a reconstruction accuracy advantage over their respective backbones, demonstrating benefits beyond simply extending backbone training (Table~\ref{tab:matched-time}). Reducing computational overhead through adaptive update schedules is a promising direction for improving the accuracy--runtime trade-off.

\clearpage
\raggedcolsend
\raggedend
\section*{LLM Usage Statement}
We used OpenAI's ChatGPT to assist with developing and refining the \method{} formulation, mathematical arguments, and manuscript. The authors reviewed and revised the AI-assisted material and take full responsibility for the methodology, theoretical claims, experimental findings, and final text.
{\small
\bibliographystyle{ieeenat_fullname}
\bibliography{CVPR}
}

\clearpage
\clubpenalty=10000
\widowpenalty=10000
\displaywidowpenalty=10000

\maketitlesupplementary
\appendix
\makeatletter
\renewcommand{\paragraph}{\@startsection{paragraph}{4}{\z@}
  {4pt plus 1pt minus 1pt}{-1em}{\normalfont\normalsize\bfseries}}
\makeatother
\setlength{\textfloatsep}{8pt plus 1pt minus 2pt}
\setlength{\dbltextfloatsep}{12pt plus 1pt minus 2pt}
\setlength{\floatsep}{10pt plus 1pt minus 2pt}
\setlength{\dblfloatsep}{10pt plus 1pt minus 2pt}
\setlength{\abovedisplayskip}{3pt plus 1pt minus 1pt}
\setlength{\belowdisplayskip}{3pt plus 1pt minus 1pt}
\setlength{\abovedisplayshortskip}{3pt plus 1pt}
\setlength{\belowdisplayshortskip}{3pt plus 1pt minus 1pt}
\numberwithin{equation}{section}
\renewcommand{\theHsection}{supp.\Alph{section}}
\renewcommand{\theHequation}{supp.\Alph{section}.\arabic{equation}}
\setcounter{figure}{0}
\setcounter{table}{0}
\setcounter{algorithm}{0}
\renewcommand{\thefigure}{S\arabic{figure}}
\renewcommand{\thetable}{S\arabic{table}}
\renewcommand{\thealgorithm}{S\arabic{algorithm}}
\renewcommand{\theHfigure}{supp.\arabic{figure}}
\renewcommand{\theHtable}{supp.\arabic{table}}
\providecommand{\theHalgorithm}{\arabic{algorithm}}
\renewcommand{\theHalgorithm}{supp.\arabic{algorithm}}

This supplementary document presents the proof of our main theoretical
result (Section~\ref{sec:analysis}), implementation details
(Section~\ref{app:implementation}), ablation studies
(Section~\ref{sec:ablation}) and detailed experimental results on seven
benchmarks covering object reconstruction and indoor and outdoor scene
reconstruction (Section~\ref{app:additional-results}).

\section{Strong convexity of rendering-aware PNF}
\label{sec:analysis}

We analyze the field subproblem used by \method{}, holding
Gaussian parameters, graph connectivity, edge directions,
weights, scatter matrices, anchors, and rendering evidence
fixed throughout each solve. Building on the positive-anchor argument of point-cloud PNF~\citep{kong2026pnf}, we show that adding the rendering loss preserves strong convexity and a unique global minimizer.

\subsection{Fixed-data formulation}
\label{app:fixed-field}

\paragraph{Field tensors and geometric energy.} Each Gaussian has a symmetric tensor $\mathbf P_i$ in the convex set
\begin{displaymath}
\mathcal{C}
=\{\mathbf{P}\in\mathbb{S}^3:
\mathbf P\succeq0,\;\operatorname{tr}(\mathbf P)=1\},
\end{displaymath}
where $\mathbb{S}^3$ is the space of real symmetric $3\times3$ matrices.
The eigenvalues are nonnegative and sum to one, so they represent weights assigned to orthogonal normal axes.
A rank-one tensor assigns all its weight to one axis; a tensor
with several positive eigenvalues distributes that weight across axes.
The representation is unoriented: $\mathbf n$ and $-\mathbf n$
define the same tensor $\mathbf n\mathbf n^\top$.

We use the Frobenius inner product $\langle\mathbf X,\mathbf Y\rangle_F
=\operatorname{tr}(\mathbf X^\top\mathbf Y)$ and the block norm $\|\mathbf{P}\|_F^2=\sum_i\|\mathbf{P}_i\|_F^2$ for the field $\mathbf P=(\mathbf P_1,\ldots,\mathbf P_N)$. The geometric energy is 
\begin{displaymath}
\begin{aligned}
&\mathcal E_{\rm geom}(\mathbf{P})
=
\sum_i\gamma_i\langle \mathbf{S}_i,\mathbf{P}_i\rangle_F
+\frac12\sum_i\rho_i\|\mathbf{P}_i-\mathbf{A}_i\|_F^2
\\
&+\frac12\sum_{(i,j)\in E_0}\omega_{ij}
\Big[
\beta_s\|\mathbf{P}_i-\mathbf{P}_j\|_F^2
+\beta_t\|(\mathbf{P}_i+\mathbf{P}_j)\mathbf{r}_{ij}\|_2^2
\\
&\qquad
+\beta_q
\big(\mathbf{r}_{ij}^\top(\mathbf{P}_i-\mathbf{P}_j)\mathbf{r}_{ij}\big)^2
\Big].
\end{aligned}
\end{displaymath}
Each undirected edge is counted once. We require $\rho_i>0$ for every
Gaussian and all other weights and coefficients to be nonnegative. The visibility and appearance factors enter through the fixed edge weights $\omega_{ij}$.

\paragraph{Rendering as a weighted average.} 
Let $p=(m,u)$ index a selected valid pixel in camera $m$.
Its fixed, normalized alpha-compositing coefficients satisfy
$b_{pi}\geq0$, and $\sum_i b_{pi}=1$.
Let $\mathbf R_m$ be the world-to-camera rotation and 
$\mathbf D_p=\hat{\mathbf n}_p^d(\hat{\mathbf n}_p^d)^\top$
the projector of a unit depth-derived normal in camera
coordinates. In world coordinates, define the blended field by $\overline{\mathbf P}_p=\sum_i b_{pi}\mathbf P_i$ and target by  
$\mathbf Q_p=\mathbf R_m^\top\mathbf D_p\mathbf R_m$. The rendered tensor is $\mathbf T_p(\mathbf P)=\mathbf R_m\overline{\mathbf P}_p\mathbf R_m^\top$. Since orthogonal conjugation preserves the Frobenius norm, \begin{displaymath}
\begin{aligned}
\mathcal E_{\rm img}(\mathbf P)
&=\frac12\sum_p\omega_p
\|\mathbf T_p(\mathbf P)-\mathbf D_p\|_F^2
\\
&=\frac12\sum_p\omega_p
\|\overline{\mathbf P}_p-\mathbf Q_p\|_F^2,
\end{aligned}
\label{eq:analysis-image}
\end{displaymath}
where $\omega_p\geq0$.
The image term compares blended field tensors with fixed normal-axis targets. 

The complete field problem is
\begin{equation}
\min_{\mathbf P\in\mathcal C^N}\quad
\mathcal E_{\rm PNF}(\mathbf P)
:={}\mathcal E_{\rm geom}(\mathbf P)
+\lambda_{\rm img}\mathcal E_{\rm img}(\mathbf P),
\label{eq:analysis-objective}
\end{equation}
with $\lambda_{\rm img}\geq0$. Only $\mathbf{P}$ varies during this minimization; the selected pixels $p$, blending coefficients $b_{pi}$, targets $\mathbf{Q}_p$, and reliability weights $\omega_p$ remain fixed.

\subsection{Strong convexity and uniqueness}
\label{app:strong-convexity}

\paragraph{Intuition.} Uniqueness is guaranteed by the anchors. Every positive anchor penalty supplies quadratic curvature when its tensor changes, including at Gaussians disconnected from the graph or absent from the selected pixels. The scatter term is linear, while the graph and image terms add only nonnegative curvature. None can remove the curvature supplied by the anchors. As a result, the midpoint of two distinct fields has energy strictly below the average of their energies, so two distinct feasible fields cannot both minimize the objective.

\begin{theorem}[Unique solution of the rendering-aware field problem]
\label{thm:rendering-convexity}
Under the fixed-data assumptions above, define
\begin{equation}
m_\rho=\min_i\rho_i>0.
\end{equation}
Then $\mathcal E_{\rm PNF}$ is $m_\rho$-strongly convex
with respect to the block Frobenius norm.
The constrained problem in
Equation~(\ref{eq:analysis-objective})
therefore admits a unique global minimizer $\mathbf{P}^\star$.
\end{theorem}

\begin{proof}
The scatter term $\sum_i\gamma_i\langle \mathbf{S}_i,\mathbf{P}_i\rangle_F$ is linear in $\mathbf{P}$ and contributes no curvature. 

The anchor term $\mathcal E_{\rm anc}(\mathbf P)
=
\frac12\sum_i\rho_i
\|\mathbf P_i-\mathbf A_i\|_F^2$ provides a uniform lower bound on the curvature. To see this, consider an arbitrary perturbation $\mathbf{H}=(\mathbf{H}_1,\cdots,\mathbf{H}_N)\in(\mathbb{S}^3)^N$ and move the field in the direction $\mathbf{H}$, 
\[
\mathbf{P}_i(t)=\mathbf{P}_i+t\mathbf{H}_i.\] Here, the anchors $\mathbf A_i$ and weights $\rho_i$ remain fixed. 

Expanding
the squared norms gives
\[
\begin{aligned}
&\mathcal E_{\rm anc}(\mathbf P(t))
=\mathcal E_{\rm anc}(\mathbf P)\\
&+t\sum_i\rho_i
\langle\mathbf P_i-\mathbf A_i,\mathbf H_i\rangle_F+\frac{t^2}{2}\sum_i\rho_i\|\mathbf H_i\|_F^2.
\end{aligned}
\]

The second directional derivative is 
\[
\begin{aligned}
D^2\mathcal E_{\rm anc}(\mathbf P)[\mathbf H,\mathbf H]
&=
\left.\frac{d^2}{dt^2}
\mathcal E_{\rm anc}(\mathbf P+t\mathbf H)\right|_{t=0}\\
&=\sum_i\rho_i\|\mathbf H_i\|_F^2\\
&\geq m_\rho\sum_i\|\mathbf H_i\|_F^2\\
&=m_\rho\|\mathbf H\|_F^2.
\end{aligned}
\]
The inequality follows from $\rho_i\geq m_\rho>0$, and the last
equality uses the definition of the block Frobenius norm.
Thus, the anchor penalty has strictly positive curvature in every
nonzero perturbation direction, with a uniform lower bound
determined by the smallest anchor weight.

Let $\mathcal E_{\rm edge}$ denote the sum of the three
edge terms in $\mathcal E_{\rm geom}$. With the edge directions
and coefficients fixed, each residual is linear in the field.
Consequently,
\[
\begin{aligned}
&D^2\mathcal E_{\rm edge}(\mathbf P)[\mathbf H,\mathbf H]\\
&=\sum_{(i,j)\in E_0}\omega_{ij}\Bigl[
  \beta_s\|\mathbf H_i-\mathbf H_j\|_F^2\\
&\qquad
  +\beta_t\|(\mathbf H_i+\mathbf H_j)\mathbf r_{ij}\|_2^2  +\beta_q\bigl(
    \mathbf r_{ij}^{\top}(\mathbf H_i-\mathbf H_j)\mathbf r_{ij}
  \bigr)^2
  \Bigr]
\geq 0,
\end{aligned}
\]
because $\omega_{ij}$, $\beta_s$, $\beta_t$, and $\beta_q$
are nonnegative. Thus, the edge terms contribute nonnegative
curvature.

The rendering term also contributes nonnegative curvature.
Since its blending coefficients and targets are fixed,
\begin{equation}
D^2\mathcal E_{\rm img}(\mathbf P)[\mathbf H,\mathbf H]
=
\sum_p\omega_p
\left\|\sum_i b_{pi}\mathbf H_i\right\|_F^2
\geq 0.
\end{equation}

Combining these contributions yields 
\begin{equation}
D^2\mathcal E_{\rm PNF}(\mathbf{P})[\mathbf{H},\mathbf{H}]
\geq
m_\rho\|\mathbf{H}\|_F^2.
\label{eq:strong-hessian}
\end{equation}
Therefore, $\mathcal E_{\rm PNF}$ is $m_\rho$-strongly convex
with respect to the block Frobenius norm.
The feasible set $\mathcal C^N$ is nonempty, compact, and convex,
and the objective is continuous. A global minimizer therefore
exists, and strong convexity makes it unique.\qedhere
\end{proof}

\paragraph{Scope of the guarantee.}
The positive-anchor argument is inherited from PNF~\citep{kong2026pnf}; the extension here is that frozen Gaussian rendering adds a convex quadratic without losing this guarantee. The rendering term alone need not determine a unique field, since different fields can produce the same rendered mixtures. The theorem applies to each field solve with fixed evidence. It does not establish joint convexity or global convergence of the alternating field and Gaussian optimization.

\section{Implementation details}
\label{app:implementation}

\subsection{Projected FISTA solver}
\label{app:pnf-solver}

We solve the fixed field problem using projected
FISTA~\citep{beck2009fista}. Each iteration takes a gradient step, projects the tensors onto $\mathcal{C}$, and extrapolates using momentum. 

\paragraph{Updates and projection.} 
Let $\mathbf P^{(t)}$ be the feasible field and $\mathbf Y^{(t)}$ the
momentum prediction.
We initialize $\mathbf P^{(0)}$ from a compatible previous field, or, otherwise, from the anchors $\mathbf{A}_i$. At each solve, we reset 
$\mathbf Y^{(0)}=\mathbf P^{(0)}$ and $q_0=1$, then iterate 
\begin{align}
\mathbf P^{(t+1)}
&=\Pi_{\mathcal C^N}
\bigl(\mathbf Y^{(t)}-\eta\nabla\mathcal E_{\rm PNF}(\mathbf Y^{(t)})\bigr),
\label{eq:solver-fista-projection}
\\
\mathbf Y^{(t+1)}
&=\mathbf P^{(t+1)}
+\frac{q_t-1}{q_{t+1}}(\mathbf P^{(t+1)}-\mathbf P^{(t)}),
\label{eq:solver-fista-extrapolation}
\end{align}
where the momentum parameter is updated as 
\begin{equation}
q_{t+1}
=\frac{1+\sqrt{1+4q_t^2}}{2}.
\label{eq:solver-fista-momentum}
\end{equation}
Here, the step size $\eta$ satisfies $0<\eta \leq 1/L$, where $L$ is a Lipschitz constant of $\nabla\mathcal{E}_{\text{PNF}}$ with respect to the block Frobenius norm.

Projection acts independently on each $3\times 3$ tensor. For 
$\mathbf X=\mathbf U\operatorname{diag}(\mathbf z)\mathbf U^\top$,
the projection is
\begin{equation}
\Pi_{\mathcal C}(\mathbf X)
=\mathbf U\operatorname{diag}(\widehat{\mathbf z})\mathbf U^\top,
\label{eq:solver-spectral-projection}
\end{equation}
with $\widehat z_k=\max(z_k-\theta,0)$, and $\theta$ enforces $\sum_{k=1}^3\widehat z_k=1$. Thus, the Frobenius projection preserves eigenvectors and projects the eigenvalues onto the probability simplex. 

\paragraph{Gradient evaluation.} We accumulate the scatter, anchor, graph, and image gradients directly. The image contribution is 
\[
\nabla_i\mathcal{E}_{\text{img}}(\mathbf{P})=\sum_p\omega_pb_{pi}\left(\sum_j b_{pj}\mathbf{P}_j-\mathbf{Q}_p\right).
\]
We first compute each pixel's blended residual, then accumulate it at the contributing Gaussians. The geometric gradient follows by differentiating $\mathcal{E}_{\text{geom}}$.

\paragraph{Stopping rule and convergence.}
We stop when the step-size-normalized root-mean-square change 
\begin{equation}
r_t=\frac{\|\mathbf P^{t+1}-\mathbf P^t\|_F}{\eta\sqrt{9N}}
\label{eq:solver-stopping-statistic}
\end{equation}
is at most $10^{-4}$ or after 200 iterations. Here $9N$ counts the entries of the $N$ full $3\times3$ tensors. 
For a fixed subproblem, exact gradients and projections, $0<\eta\leq 1/L$, and the standard uninterrupted momentum schedule, projected
FISTA has an $O(t^{-2})$ objective-gap bound~\citep{beck2009fista}.
The bound allows for non-monotonic objective values and applies to the inner solve.

\paragraph{Solver comparison.}
\label{app:solver-convergence}
Figure~\ref{fig:convergenceplots} in the main text compares projected FISTA, projected gradient descent, and projected Adam on Replica \textit{room0} at training iteration 14,999 (529,340 Gaussians and 4,150,742 edges). All methods share the graph, anchors, coefficients, and projected-anchor initialization and enforce the same tensor constraints. We compare the geometric objective ($\lambda_{\rm img}=0$) and a second subproblem with a fixed diagonal quadratic image surrogate ($\lambda_{\rm img}=0.05$), constructed from all 87 training views at a common reference field. 

The benchmark uses a common nodewise scalar preconditioner and base learning rate $0.03$. Adam uses moment coefficients $0.9$ and $0.999$ and an adaptive-metric projection tolerance of $10^{-6}$. The plotted diagnostic is the projected-gradient mapping RMS computed with a common reference step; each run stops below $10^{-4}$. Projected FISTA reaches the prescribed stopping threshold in
fewer iterations and less wall-clock time than the other
solvers on these fixed subproblems.

\paragraph{Synthetic-scene convergence.}
Figure~\ref{fig:point-normal-ablation} evaluates field inference on a synthetic scene with
ground-truth geometry, allowing us to measure normal-recovery
accuracy directly. We compare the full PNF objective with two
ablations: removing rendered-field consistency
($\lambda_{\rm img}=0$) and disabling radiance affinity
($\kappa_{\rm rad}=1$). The error maps show the spatial
distribution of normal angular errors, while the curves report
mean angular error against iteration count and solve time.
After a rapid initial decrease, the errors settle near their
final values. The full objective achieves the lowest final
angular error in both comparisons. Rendered-field consistency
provides the larger improvement, while radiance affinity
contributes a smaller additional gain. These results complement
the solver comparison in Figure~\ref{fig:convergenceplots} by
showing how the additional evidence improves the accuracy of
the inferred normal field.
\subsection{Training settings}
\label{app:parameters}

\paragraph{Training schedule.} Both \method{}-P and \method{}-A use the Depth Anything 3 (DA3)
initialization adopted by AmbiSuR. We train for 30,000 iterations, enabling field inference and all four
additional losses at iteration 15,000. Axis and tangent weights
ramp linearly to $\lambda_a=0.05$ and $\lambda_t=0.01$ over 5,000 iterations; $\lambda_s=0.10$ and $\lambda_c=0.05$ remain fixed.
Each subsequent iteration infers the field, then updates the Gaussians,
using the initialization and stopping rule in Section~\ref{app:pnf-solver}.
The field, depth-normal targets, correspondence locations, and reliability
weights remain fixed during the Gaussian update, and gradients do not
pass through field inference.

\paragraph{Graph refresh.}
After activation, we check the graph at the start of each iteration.
Rebuilding is triggered by 100 iterations since the last rebuild,
displacement of any Gaussian center
of at least $0.25s$ since the last rebuild, Gaussian addition, splitting, 
or pruning, or changes to cameras or spherical-harmonics degree that
invalidate stored observations. Between rebuilds, we reuse connectivity and refresh
the evidence. The median edge length $s$ is recomputed at each rebuild.

\paragraph{Backbone settings.}
For \method{}-P, PGSR uses weights 0.8 for image $\ell_1$,
0.2 for structural dissimilarity (DSSIM), 100 for minimum scale,
0.015 for single-view normal consistency, 0.15 for multi-view
normalized cross-correlation (NCC), and 0.03 for multi-view reprojection.
Its single- and multi-view geometric losses start after iteration 7,000.
For \method{}-A, the AmbiSuR backbone uses the metric-depth version of AmbiSuR with the same six
loss weights and starts these geometric losses at the same iteration.
We use $2\sigma$ Gaussian truncation and apply metric depth supervision
from calibrated DA3 predictions with a weight of 0.1 after iteration 1,000.
The AMR term has a weight of 0.1 and starts after iteration 7,000.
Ray-color regularization is active from iterations 5,001 through 15,000
with a weight of $10^{-5}$.

\paragraph{Baseline settings.} We \textbf{reproduce} all baselines reported in the supplementary per-scene tables~\ref{tab:scene-replica}, \ref{tab:scene-scannet}, \ref{tab:scene-mushroom}, \ref{tab:scene-dtu}, \ref{tab:scene-nerf-synthetic}, \ref{tab:scene-tnt}, and~\ref{tab:scene-mipnerf360} using the official implementations released by their authors.

 On Replica, ScanNet++, and MuSHRoom, we compare with 3DGS, 2DGS, GOF, PGSR, and AmbiSuR. Tables~\ref{tab:scene-replica}, \ref{tab:scene-scannet}, and~\ref{tab:scene-mushroom} report the per-scene results for the three datasets, respectively.

On DTU and NeRF-Synthetic, we compare with 2DGS, GOF, GS2Mesh, VCR-GauS, PGSR, MILo, GeoSVR, and AmbiSuR. Tables~\ref{tab:scene-dtu} and~\ref{tab:scene-nerf-synthetic} report the results by scan and scene, respectively. For the NeuS row in Table~\ref{tab:object-reconstruction}, we take the DTU CD and PSNR from the NeuS paper~\citep{wang2021neus} and the training-time bound from the 2DGS comparison~\citep{huang2024gs2d}. The NeRF-Synthetic CD and PSNR for NeuS come from Table~1 of 3DGSR~\citep{3DGSR}.

On Tanks and Temples and Mip-NeRF~360, we compare with 2DGS, GOF, PGSR, and AmbiSuR. Table~\ref{tab:scene-tnt} reports per-scene F-scores, and Table~\ref{tab:scene-mipnerf360} reports per-scene rendering metrics. For the Mip-NeRF~360 summary in Table~\ref{tab:mipnerf360}, we take the results for NeRF, Instant NGP, Mip-NeRF~360, 3DGS, SVRaster, SuGaR, VCR-GauS, and GeoSVR from Table~3 of GeoSVR~\citep{li2025geosvr}.

\ifdefined\appendixABpreview\else
\begin{figure*}[tp]
  \centering
  \includegraphics[width=\suppfinalfigurewidth\textwidth]{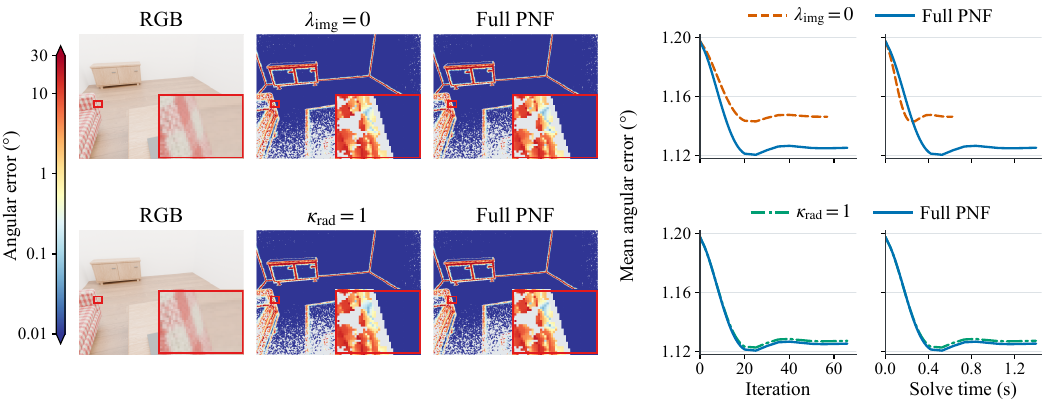}
  \caption{Point-normal recovery on a synthetic scene with ground-truth
geometry. We compare the full PNF objective with ablations that remove
rendered-field consistency ($\lambda_{\rm img}=0$, top) or disable
radiance affinity ($\kappa_{\rm rad}=1$, bottom).
Left: RGB references and normal angular-error maps in degrees.
Right: mean angular error versus iteration count and solve time.
The full objective achieves lower final mean angular error than
either ablation, with a larger improvement from rendered-field
consistency.}
  \label{fig:point-normal-ablation}
\end{figure*}

\fi

\subsection{Datasets and evaluation protocol}
\label{app:protocol}

\paragraph{Datasets.}
We evaluate seven datasets in three groups. The indoor benchmarks comprise eight Replica scenes with 100 rendered views each, four ScanNet++ DSLR sequences, and five MuSHRoom iPhone sequences. The object benchmarks comprise 15 DTU scans and eight NeRF-Synthetic scenes. The scene benchmarks comprise six Tanks and Temples scenes and nine Mip-NeRF~360 scenes. Tables~\ref{tab:scene-replica}, \ref{tab:scene-scannet}, and~\ref{tab:scene-mushroom} list the indoor scenes and their results.

\paragraph{Evaluation metrics.}
On Replica, ScanNet++, and MuSHRoom, we report Chamfer distance (CD) in centimeters and F-score and normal consistency (NC) in percent. Indoor evaluation uses 200,000 points per mesh in a common coordinate system, a 5\,cm F-score threshold, and sampling seed 0. For the object benchmarks, DTU CD is reported in millimeters, while NeRF-Synthetic CD is multiplied by $10^2$ and NC is reported in percent. Tanks and Temples F-score is reported on a $0$--$1$ scale. We average scores over the evaluated objects or scenes. Rendering quality is measured using PSNR (dB), SSIM, and LPIPS with VGG features. On Mip-NeRF~360, these metrics are averaged separately over outdoor and indoor scenes.

\section{Ablation studies}
\label{sec:ablation}

\begin{figure*}[tp]
\centering
\captionsetup{skip=4pt}
\includegraphics[width=\suppfinalfigurewidth\textwidth]{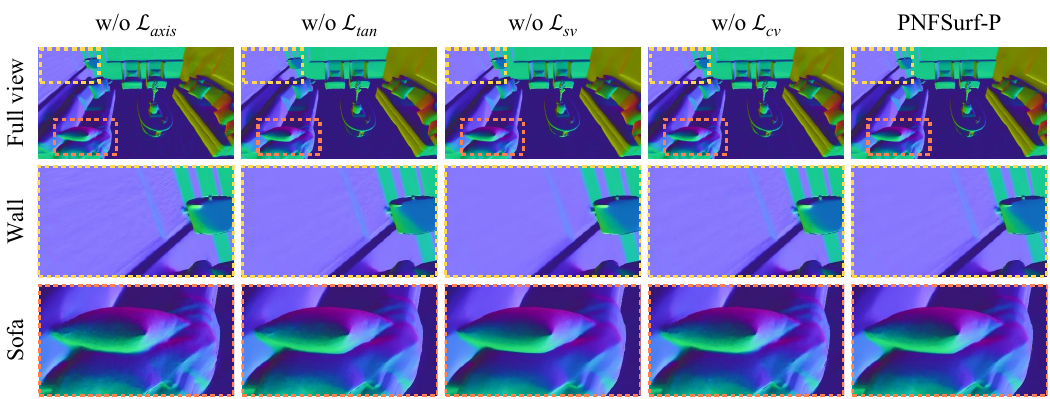}
\caption{Normal maps under individual loss ablations \red{of \method{}-P} on Replica. Yellow and orange boxes mark the wall and sofa regions.}
\label{fig:ablation-normal}
\end{figure*}

\subsection{Field inference}
\label{app:field-ablation}

\red{To evaluate rendered-field consistency and radiance affinity, we construct a fixed set of 500,000 points from a synthetic scene and use identical anchors and initialization for the full objective and both ablations. Figure~\ref{fig:point-normal-ablation} shows that rendered-field consistency improves normal accuracy by incorporating depth-normal evidence into field inference. Radiance affinity further improves the recovered normals by weighting neighboring cues according to appearance agreement.}

\subsection{Gaussian optimization losses}

We ablate the four additional Gaussian-optimization losses separately with the PGSR and AmbiSuR backbones on the eight Replica scenes. The ablations remove axis alignment ($\mathcal L_{\rm axis}$), tangent consistency ($\mathcal L_{\rm tan}$), depth-normal consistency ($\mathcal L_{\rm sv}$), or cross-view consistency ($\mathcal L_{\rm cv}$), while keeping the other losses active. All runs follow the same 30,000-iteration schedule, with field inference and the additional losses activated at iteration 15,000. Table~\ref{tab:ablation} reports scene-averaged metrics. Figure~\ref{fig:ablation-normal} shows normal maps for the PGSR backbone.

\begin{table}[tb]
\centering
\captionsetup{skip=4pt}
\caption{Component ablations with the PGSR and AmbiSuR backbones on eight Replica scenes. Results are scene averages, with metric units as in Table~\ref{tab:main}. Bold values indicate the best result within each backbone group.}
\label{tab:ablation}
\begin{minipage}{0.92\linewidth}
\centering
\small\setlength{\tabcolsep}{0.6pt}\renewcommand{\arraystretch}{0.86}
\setlength{\aboverulesep}{1pt}\setlength{\belowrulesep}{1pt}
\begin{tabular*}{\linewidth}{@{\extracolsep{\fill}}ccccccc@{}}
\toprule
Variant & \multicolumn{3}{c}{Reconstruction} & \multicolumn{3}{c}{Rendering} \\
\cmidrule(lr){2-4}\cmidrule(lr){5-7}
 & CD$\downarrow$ & F-score$\uparrow$ & NC$\uparrow$ & PSNR$\uparrow$ & SSIM$\uparrow$ & LPIPS$\downarrow$ \\
\midrule
\multicolumn{7}{l}{\textit{PGSR backbone (PNFSurf-P)}} \\
\midrule
w/o $\mathcal L_{\rm axis}$ & 5.11 & 73.90 & 86.67 & 38.90 & 0.976 & \textbf{0.073} \\
w/o $\mathcal L_{\rm tan}$ & 5.24 & 73.44 & 87.11 & 38.83 & 0.975 & 0.074 \\
w/o $\mathcal L_{\rm sv}$ & 5.37 & 72.93 & 86.04 & \textbf{38.95} & \textbf{0.977} & 0.074 \\
w/o $\mathcal L_{\rm cv}$ & 5.30 & 73.05 & 86.30 & 38.60 & 0.973 & 0.077 \\
\method{}-P & \textbf{4.95} & \textbf{74.77} & \textbf{87.97} & 38.88 & 0.976 & \textbf{0.073} \\
\midrule
\multicolumn{7}{l}{\textit{AmbiSuR backbone (PNFSurf-A)}} \\
\midrule
w/o $\mathcal L_{\rm axis}$ & 4.86 & 75.80 & 88.04 & 38.60 & 0.974 & \textbf{0.070} \\
w/o $\mathcal L_{\rm tan}$ & 5.02 & 75.34 & 88.38 & 38.56 & 0.974 & 0.071 \\
w/o $\mathcal L_{\rm sv}$ & 4.98 & 75.46 & 88.12 & \textbf{38.62} & \textbf{0.975} & 0.071 \\
w/o $\mathcal L_{\rm cv}$ & 5.14 & 75.05 & 88.17 & 38.42 & 0.973 & 0.073 \\
\method{}-A & \textbf{4.75} & \textbf{76.10} & \textbf{88.50} & 38.59 & 0.974 & \textbf{0.070} \\
\bottomrule
\end{tabular*}
\end{minipage}
\end{table}

\noindent\textbf{Surface reconstruction.} For the PGSR backbone, the full objective achieves the best or tied-best reconstruction scores in Table~\ref{tab:ablation}. Removing $\mathcal L_{\rm axis}$ weakens orientation accuracy, whereas removing $\mathcal L_{\rm tan}$ causes a larger decline in CD and F-score, supporting their complementary roles in orienting primitives and arranging their centers. Removing $\mathcal L_{\rm sv}$ causes the largest decline in reconstruction quality, indicating that direct depth-normal consistency during Gaussian optimization complements guidance from the inferred field. Removing $\mathcal L_{\rm cv}$ also degrades reconstruction, linking surface quality to consistency across viewpoints. The more coherent normal patterns in Figure~\ref{fig:ablation-normal} further illustrate the complementary effects of these constraints. With the AmbiSuR backbone, PNFSurf-A obtains the best CD, F-score, and NC in its group; each loss removal lowers at least one of these reconstruction metrics.

\noindent\textbf{Novel view synthesis.}
For the PGSR backbone, removing $\mathcal L_{\rm cv}$ causes the largest decline in all three rendering metrics, supporting the role of cross-view geometric consistency in appearance fitting. Removing $\mathcal L_{\rm tan}$ slightly worsens all three rendering metrics, suggesting that coherent center placement also benefits appearance fitting. Omitting $\mathcal L_{\rm axis}$ or $\mathcal L_{\rm sv}$ slightly improves PSNR but degrades reconstruction, indicating that their orientation constraints favor geometric accuracy over pixel agreement. SSIM and LPIPS remain unchanged at the reported precision without $\mathcal L_{\rm axis}$, whereas removing $\mathcal L_{\rm sv}$ improves SSIM but worsens LPIPS, suggesting that depth-normal consistency also benefits perceptual fidelity. The full model achieves the best or tied-best reconstruction scores and jointly lowest LPIPS.

\section{Additional experimental results}
\label{app:additional-results}

In the main text, we have reported the average results of the dataset. In the supplementary material, we present qualitative and quantitative results for each object or scene. 
Section~\ref{app:results-indoor} reports per-scene results on Replica,
ScanNet++, and MuSHRoom. Sections~\ref{app:results-objects} and
\ref{app:results-scenes} show additional reconstructions on DTU,
NeRF-Synthetic, Tanks and Temples, and Mip-NeRF~360.
Section~\ref{app:results-time} compares training time and reconstruction accuracy. All qualitative comparisons use matched cameras and crops.
ScanNet++ normal maps follow the camera-coordinate and color conventions
of the main paper. We derive the 2DGS normals from exported depth maps.
Depth colors on ScanNet++ and MuSHRoom are normalized per image to
show relative structure. This display normalization does not affect
reconstruction metrics, which are evaluated in common scene coordinates.

\subsection{Indoor reconstruction}
\label{app:results-indoor}

\begin{figure*}[tp]
\centering
\includegraphics[width=\suppfinalfigurewidth\textwidth]{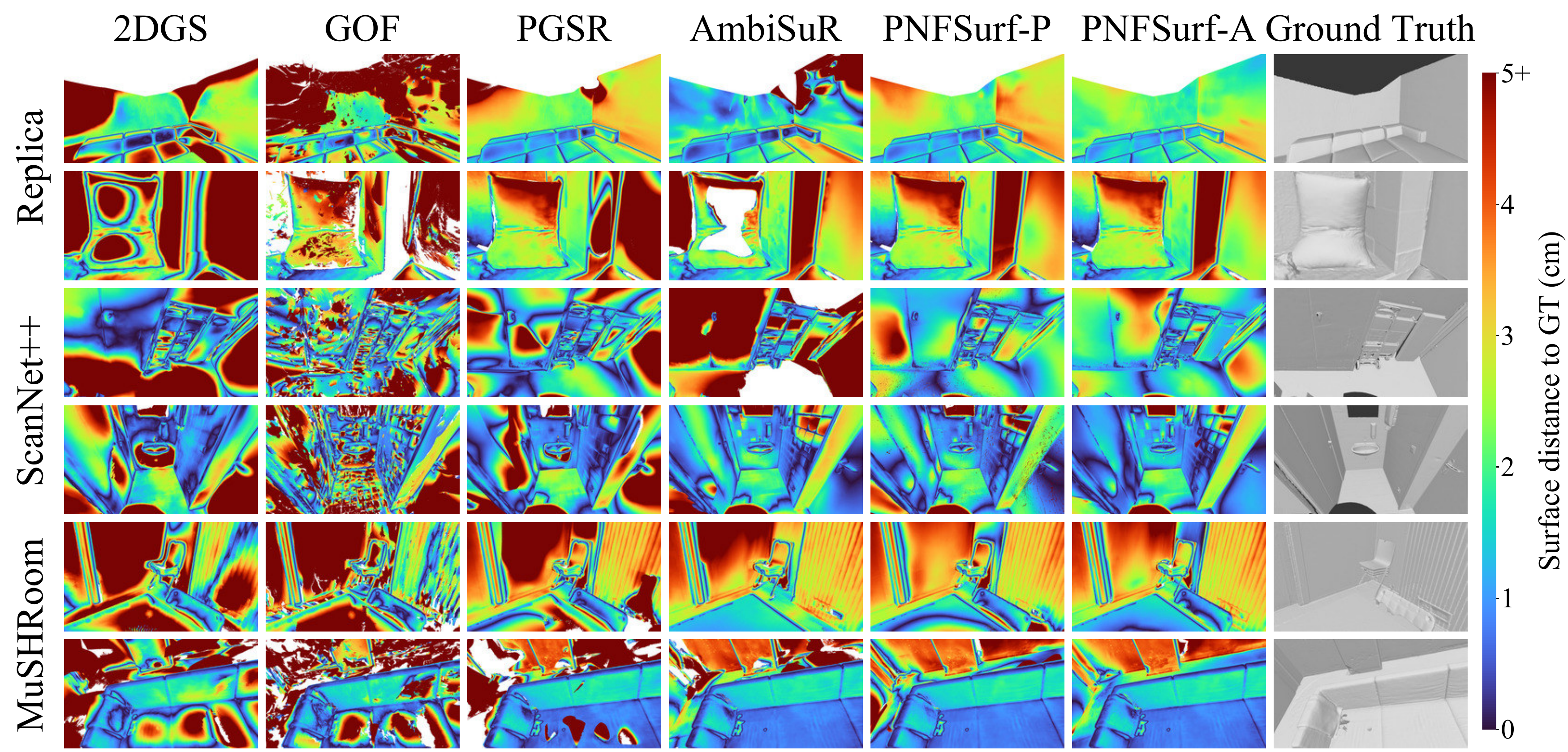}
\caption{Error maps for the scenes and viewpoints in Figure~\ref{fig:qualitative-mesh}. Colors show the distance from each visible reconstructed surface point to the nearest ground-truth surface. White color indicates no reconstructed surface.}
\label{fig:mesh-error}
\end{figure*}

\begin{figure*}[tp]
\centering
\includegraphics[width=\suppfinalfigurewidth\textwidth]{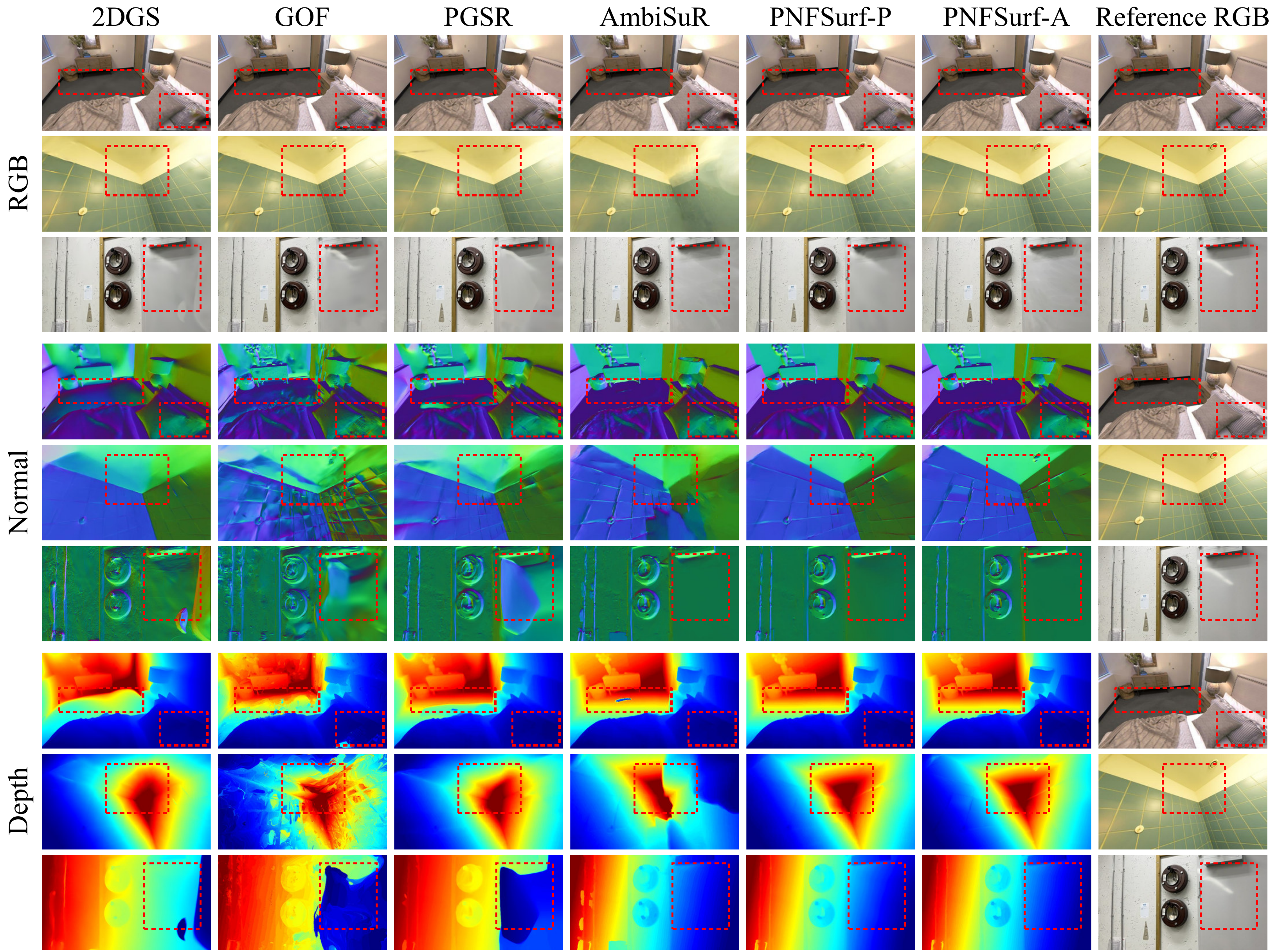}
\caption{Qualitative comparison of RGB images, normal maps, and depth maps. \red{\method{}-P and \method{}-A use PGSR and AmbiSuR as their backbones, respectively.} Red dashed boxes mark corresponding regions. }
\label{fig:qualitative}\label{fig:qualitative-rgb}
\end{figure*}

Tables~\ref{tab:scene-replica}, \ref{tab:scene-scannet}, and
\ref{tab:scene-mushroom} report per-scene results for the three indoor
benchmarks. Figure~\ref{fig:mesh-error} shows distances from visible
reconstructed points to the reference surface. White marks missing
geometry. The reported F-scores account for both accuracy and coverage.
Figure~\ref{fig:qualitative} shows RGB, normal, and depth comparisons
under matched views.

\begin{figure*}[p]
\centering
\includegraphics[width=\linewidth]{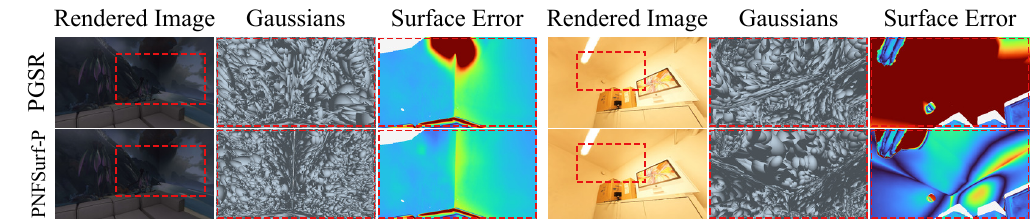}
\caption{Optimized Gaussian kernels on Replica (left) and
ScanNet++ (right), comparing PGSR with \method{}-P.
The selected crops show the primitive arrangement along walls and near
surface junctions. \method{}-P produces more regular kernel
distributions than its PGSR backbone. The Surface Error columns show
absolute rendered-depth errors against ground truth in the same crops,
from dark blue at 0\,cm to dark red at 10\,cm and above. Light gray
marks pixels outside the shared validity mask.}
\label{fig:gaussian-kernels}
\end{figure*}

Figure~\ref{fig:gaussian-kernels} compares kernels from archived
PGSR and \method{}-P checkpoints in two selected views. The ScanNet++
checkpoints use different initializations and training settings.
Table~\ref{tab:gaussian-kernel-geometry} reports kernel geometry over
each full view. In both views, \method{}-P has a smaller mean short-axis
angle. The median center distances are close, with a lower 90th
percentile for \method{}-P. The ScanNet++ crop also shows lower
rendered-depth errors near the ceiling junction.

\begin{table}[!htb]
\centering
\caption{Kernel geometry for Figure~\ref{fig:gaussian-kernels}.
Full-view statistics use visible kernels with opacity at least 0.2.
We measure center distance and unsigned short-axis angle against the
closest point and its normal on the ground-truth mesh. P90 denotes
the 90th percentile.}
\label{tab:gaussian-kernel-geometry}
\small
\setlength{\tabcolsep}{3pt}
\begin{tabular}{@{}ccccc@{}}
\toprule
\multirow{2}{*}{Dataset} & \multirow{2}{*}{Method}
 & \multicolumn{2}{c}{Center distance (cm) $\downarrow$}
 & \multirow{2}{*}{\shortstack{Mean angle\\($^\circ$) $\downarrow$}} \\
\cmidrule(lr){3-4}
 & & Median & P90 & \\
\midrule
\multirow{2}{*}{Replica} & PGSR~\cite{chen2024pgsr} & \textbf{2.15} & 14.84 & 16.0 \\
\cmidrule(lr){2-5}
 & \method{}-P & 2.26 & \textbf{3.73} & \textbf{11.2} \\
\midrule
\multirow{2}{*}{ScanNet++} & PGSR~\cite{chen2024pgsr} & 1.34 & 4.59 & 30.3 \\
\cmidrule(lr){2-5}
 & \method{}-P & \textbf{1.33} & \textbf{2.77} & \textbf{25.9} \\
\bottomrule
\end{tabular}
\end{table}

\paragraph{Replica.} For surface reconstruction, 
\method{}-P improves CD, F-score, and NC over PGSR in all eight scenes. \method{}-A improves NC over AmbiSuR in all eight scenes and improves CD and F-score in seven, with \textit{office4} as the exception. Figure~\ref{fig:replica-mesh} shows coherent surface interiors and distinct furniture boundaries. For novel view synthesis, \method{}-P improves SSIM and LPIPS over PGSR in all eight scenes and PSNR in seven. \method{}-A lowers LPIPS relative to AmbiSuR in every scene, while PSNR and SSIM improve in four and five scenes, respectively. Figure~\ref{fig:replica-qualitative} shows the RGB, normal, and depth comparisons.

\paragraph{ScanNet++.}
For surface reconstruction, \method{}-P improves CD and NC over PGSR in all four scenes and F-score in three. \method{}-A improves all three reconstruction metrics over AmbiSuR in every scene. Among the compared methods, \method{}-A achieves the lowest mean CD and highest mean F-score, while \method{}-P achieves the highest mean NC. Figure~\ref{fig:scannet-mesh} shows the reconstructed surfaces.
For novel view synthesis, \method{}-P improves PSNR and LPIPS over PGSR in all four scenes. SSIM improves in three and remains unchanged in one at the reported precision. \method{}-A improves each rendering metric over AmbiSuR in two scenes, with slightly better mean SSIM and LPIPS but lower mean PSNR. Figure~\ref{fig:scannet-rgb} shows the RGB, normal, and depth comparisons.

\paragraph{MuSHRoom.} For surface reconstruction, with either PGSR or AmbiSuR as the backbone, \method{} improves CD, F-score, and NC in all five scenes. \method{}-A achieves the lowest mean CD and highest mean F-score and NC among the compared methods, raising NC from AmbiSuR's 81.09\% to 82.54\%. These gains suggest that field guidance complements AmbiSuR's image and rendering corrections under challenging illumination. Figure~\ref{fig:mushroom-mesh} shows the reconstructed surfaces.
For novel view synthesis, \method{}-P improves all three rendering metrics over PGSR in every scene. \method{}-A improves SSIM over AmbiSuR in all five scenes and improves PSNR and LPIPS in four. \method{}-P achieves the lowest mean LPIPS, while \method{}-A obtains the highest mean SSIM. Figure~\ref{fig:mushroom-qualitative} shows preserved RGB detail with coherent normal and depth transitions.

\subsection{Object reconstruction}
\label{app:results-objects}

The object benchmarks test whether the gains observed in indoor scenes
extend to bounded objects with curved surfaces, fine details, and thin
structures. Figures~\ref{fig:dtu-mesh} and~\ref{fig:nerf-synthetic-mesh}
show all evaluated DTU scans and NeRF-Synthetic scenes, respectively.
The final column shows the reference RGB image.

\paragraph{DTU.} Table~\ref{tab:scene-dtu} reports CD, PSNR, and training
time for each scan. Table~\ref{tab:object-reconstruction} in the main paper reports mean
CD and PSNR on DTU. \method{}-P reduces mean CD from PGSR's 0.52 to
0.45\,mm, and \method{}-A reduces it from AmbiSuR's 0.46 to 0.44\,mm.
These are the two lowest mean CDs among the compared methods.
Figure~\ref{fig:dtu-mesh} shows planar surfaces, curved objects, and
sculpted details, with subtle differences from the backbones in some views. Mean PSNR decreases from 33.73 to 33.17\,dB with PGSR and increases
from 32.77 to 32.91\,dB with AmbiSuR.
Section~\ref{app:results-time} compares the methods at matched training time.

\paragraph{NeRF-Synthetic.} Table~\ref{tab:scene-nerf-synthetic} reports
CD, NC, and PSNR for each scene. On NeRF-Synthetic,
Table~\ref{tab:object-reconstruction} in the main
paper reports CD scaled by $10^2$ and NC as a percentage. \method{}-P
reduces mean CD from 1.82 to 1.58 and raises NC from 76.76\% to 78.75\%.
\method{}-A reduces CD from 1.67 to 1.61 and raises NC from 76.81\% to
78.86\%. \method{}-P achieves the lowest mean CD, and \method{}-A
achieves the highest mean NC. Figure~\ref{fig:nerf-synthetic-mesh} shows thin structures such as chair
and microphone supports, with irregularities still visible in foliage
and the ship. Mean PSNR decreases from 31.84 to 31.48\,dB with PGSR
and changes from 30.46 to 30.49\,dB with AmbiSuR.

\subsection{Scene reconstruction}
\label{app:results-scenes}

Tanks and Temples and Mip-NeRF~360 include indoor and outdoor scenes.
We report surface reconstruction scores on Tanks and Temples and
rendering scores on Mip-NeRF~360.

\paragraph{Tanks and Temples.} Table~\ref{tab:scene-tnt} lists the
per-scene F-scores corresponding to Table~\ref{tab:tnt} in the main paper.
\method{}-P increases the mean from 0.50 to 0.53 and improves every scene
at the reported precision.
Its largest gain is on Meetingroom, from 0.31 to 0.37.
\method{}-A increases mean F-score from 0.54 to 0.56, improving
four scenes and matching AmbiSuR on Courthouse and Ignatius.
It achieves the best or tied-best F-score among the compared methods
on all six scenes.
Figure~\ref{fig:tnt-mesh} shows building surfaces, roof beams,
sculpture, and vehicle geometry under shared viewpoints.

\paragraph{Mip-NeRF~360.}
Figure~\ref{fig:mipnerf360-mesh} shows mesh comparisons on Mip-NeRF~360.
Table~\ref{tab:mipnerf360} in the main paper reports rendering metrics
separately for outdoor and indoor scenes. 
Table~\ref{tab:scene-mipnerf360} gives per-scene results for 2DGS, GOF,
PGSR, AmbiSuR, \method{}-P, and \method{}-A.
With PGSR as the backbone, outdoor PSNR/SSIM/LPIPS change from
24.76/0.752/0.203 to 24.78/0.753/0.201, and indoor values change
from 30.26/0.930/0.158 to 30.32/0.932/0.155.
\method{}-P improves all three metrics in both subsets. It achieves
the lowest LPIPS in both subsets, ties for the highest outdoor SSIM,
and achieves the highest indoor SSIM. The changes with AmbiSuR are mixed. Outdoor PSNR remains
24.74\,dB, SSIM increases from 0.752 to 0.753, and LPIPS
increases from 0.202 to 0.203. Indoors, PSNR decreases from
30.06 to 29.94\,dB, SSIM remains 0.928, and LPIPS increases
from 0.159 to 0.160. The rendering changes with AmbiSuR are small
and vary across metrics.

\subsection{Training cost and accuracy}
\label{app:results-time}

\begin{table}[tbp]
\centering
\caption{Reconstruction quality and training time on Replica. Eight-scene averages; CD in cm, F-score and NC in \%. Colors mark the top three results as in Table~\ref{tab:object-reconstruction}.}
\label{tab:replica-training-time}
\small
\setlength{\tabcolsep}{1.4pt}
\renewcommand{\arraystretch}{0.88}
\setlength{\aboverulesep}{1pt}
\setlength{\belowrulesep}{1pt}
\begin{tabular}{w{c}{\dimexpr0.28\linewidth-2\tabcolsep\relax}w{c}{\dimexpr0.16\linewidth-2\tabcolsep\relax}w{c}{\dimexpr0.20\linewidth-2\tabcolsep\relax}w{c}{\dimexpr0.16\linewidth-2\tabcolsep\relax}w{c}{\dimexpr0.17\linewidth-2\tabcolsep\relax}}
\toprule
Method & CD$\downarrow$ & F-score$\uparrow$ & NC$\uparrow$ & Time$\downarrow$ \\
\midrule
2DGS~\cite{huang2024gs2d} & 11.05 & 51.13 & 79.22 & \rankfirst{0.2\,h} \\
GOF~\cite{yu2024gof_tog} & 9.71 & 52.97 & 74.34 & 1.4\,h \\
PGSR~\cite{chen2024pgsr} & 8.51 & 63.67 & 82.48 & \ranksecond{0.5\,h} \\
AmbiSuR~\cite{li2026ambisur} & \rankthird{6.15} & \rankthird{72.29} & \rankthird{86.85} & \rankthird{0.6\,h} \\
\midrule
\red{\textbf{\method{}-P}} & \ranksecond{4.95} & \ranksecond{74.77} & \ranksecond{87.97} & 1.8\,h \\
\red{\textbf{\method{}-A}} & \rankfirst{\red{\textbf{4.75}}} & \rankfirst{\red{\textbf{76.10}}} & \rankfirst{\red{\textbf{88.50}}} & \red{1.6\,h} \\
\bottomrule
\end{tabular}
\end{table}

Table~\ref{tab:replica-training-time} reports average training time
and reconstruction quality on Replica. \method{}-P takes
1.8 hours per scene, compared with 0.5 hours for PGSR, while
reducing mean CD from 8.51 to 4.95\,cm and increasing mean
F-score from 63.67\% to 74.77\%.
\method{}-A takes 1.6 hours, compared with 0.6 hours for AmbiSuR,
and achieves the lowest mean CD and highest mean F-score and
NC among the compared methods on Replica.
These results show an accuracy--runtime trade-off: repeated field
inference and the additional losses increase training cost.

The matched-time DTU comparison in Table~\ref{tab:matched-time} of the main paper
helps distinguish this effect from simply extending backbone training.
At budgets of 1.9 and 1.7 hours, \method{}-P and \method{}-A
retain CD reductions of 0.07\,mm (13.46\%) and 0.02\,mm
(4.35\%) over their respective backbones.
The accuracy gains therefore persist when the respective backbone
is trained for the same wall-clock budget.

\subsection{Summary}
\label{subsec:summary}
PNFSurf improves geometric reconstruction with both PGSR and AmbiSuR,
with particularly consistent gains on indoor scenes. On Replica,
ScanNet++, and MuSHRoom, both variants improve mean CD,
F-score, and normal consistency over their respective backbones,
reducing mean CD by 22.7--56.9\%. Normal consistency
improves in all 17 indoor scenes with both backbones, and PNFSurf-A
achieves the lowest mean CD and highest mean F-score
among the compared methods on each indoor benchmark. Improvements
in mean reconstruction accuracy on DTU, NeRF-Synthetic, and Tanks
and Temples extend these benefits to objects and larger scenes.

These gains are consistent with PNFSurf's coordination of local
surface geometry through a shared normal-axis field.
Joint field optimization over the visibility- and appearance-guided
graph combines evidence from compatible Gaussians, reducing reliance
on potentially ambiguous local normal estimates. Rendered-field
consistency further constrains the field through image-space mixtures
and depth-normal evidence. Axis-alignment and tangent-consistency
losses then transfer the inferred field to Gaussian orientations and
relative positions, encouraging neighboring Gaussians to form
coherent local surfaces.

The field and loss ablations support complementary contributions
from rendered-field consistency, radiance affinity, and the additional
geometric constraints within the tested configurations. Rendering
gains depend on the backbone and dataset. Although field inference
increases training cost, the matched-time DTU experiments retain
reconstruction gains over both backbones, showing an accuracy benefit
beyond simply extending their training on that benchmark.

\supplementarybibliography

\clearpage
\begingroup
\makeatletter
\setlength{\@fptop}{0pt}
\setlength{\@dblfptop}{0pt}
\setlength{\@dblfpsep}{6pt}
\makeatother
\clearpage
\begin{table*}[tp]
\centering
\captionsetup{skip=4pt}
\caption{Replica per-scene results. CD (cm); F-score and NC (\%); cell colors mark the top three ranks.}
\label{tab:scene-replica}
\small\setlength{\tabcolsep}{5pt}\renewcommand{\arraystretch}{0.91}
\setlength{\aboverulesep}{1pt}\setlength{\belowrulesep}{1pt}
\begin{tabular}{cccccccc}
\toprule
Scene & Method & \multicolumn{3}{c}{Reconstruction} & \multicolumn{3}{c}{Rendering} \\\cmidrule(lr){3-5}\cmidrule(lr){6-8}
 & & CD $\downarrow$ & F-score $\uparrow$ & NC $\uparrow$ & PSNR $\uparrow$ & SSIM $\uparrow$ & LPIPS $\downarrow$ \\
\midrule

\multirow{7}{*}{\texttt{office0}} & 3DGS & 13.3241 & 36.0477 & 62.8860 & 42.0433 & \rankthird{0.9817} & 0.1389 \\
   & 2DGS & 5.6208 & 71.5856 & 84.6218 & 40.8466 & 0.9792 & 0.0866 \\
   & GOF & 7.2587 & 63.9398 & 76.8198 & \rankthird{42.2661} & \ranksecond{0.9820} & 0.1288 \\
   & PGSR & 4.2604 & 83.8499 & \rankthird{88.0785} & 42.2566 & 0.9813 & 0.0758 \\
   & AmbiSuR & \rankthird{4.1101} & \rankthird{85.3371} & 88.0386 & 41.8425 & 0.9801 & \rankthird{0.0606} \\
\cmidrule(lr){2-8}
   & \red{\textbf{\method{}-P}} & \ranksecond{2.9158} & \ranksecond{91.7885} & \ranksecond{90.4766} & \rankfirst{\textbf{42.8339}} & \rankfirst{\textbf{0.9829}} & \ranksecond{0.0553} \\
   & \red{\textbf{\method{}-A}} & \rankfirst{\textbf{\red{2.6839}}} & \rankfirst{\textbf{\red{93.2486}}} & \rankfirst{\textbf{\red{90.7884}}} & \ranksecond{\red{42.7200}} & \red{0.9814} & \rankfirst{\textbf{\red{0.0534}}} \\
\midrule

\multirow{7}{*}{\texttt{office1}} & 3DGS & 22.9389 & 14.5063 & 56.6185 & \rankthird{41.9182} & 0.9781 & 0.1922 \\
   & 2DGS & 20.4457 & 18.2522 & 65.7167 & 41.0066 & 0.9720 & 0.1257 \\
   & GOF & 15.0118 & 29.3446 & 61.5285 & 41.4594 & \rankthird{0.9788} & 0.1752 \\
   & PGSR & 14.6117 & 34.8757 & 72.0047 & 39.2555 & 0.9729 & 0.1200 \\
   & AmbiSuR & \rankthird{11.8045} & \rankthird{36.4187} & \rankthird{73.6214} & 38.8855 & 0.9705 & \rankthird{0.1085} \\
\cmidrule(lr){2-8}
   & \red{\textbf{\method{}-P}} & \ranksecond{8.2512} & \ranksecond{42.4497} & \ranksecond{78.9821} & \rankfirst{\textbf{42.5707}} & \rankfirst{\textbf{0.9836}} & \ranksecond{0.0641} \\
   & \red{\textbf{\method{}-A}} & \rankfirst{\textbf{\red{7.9391}}} & \rankfirst{\textbf{\red{43.9532}}} & \rankfirst{\textbf{\red{79.3612}}} & \ranksecond{\red{42.3383}} & \ranksecond{\red{0.9820}} & \rankfirst{\textbf{\red{0.0614}}} \\
\midrule

\multirow{7}{*}{\texttt{office2}} & 3DGS & 12.0170 & 41.1788 & 64.2053 & \ranksecond{36.6469} & \rankthird{0.9704} & 0.1921 \\
   & 2DGS & 8.5558 & 52.4337 & 82.6152 & \rankthird{36.5831} & 0.9695 & 0.1321 \\
   & GOF & 8.2459 & 58.2029 & 77.3572 & \rankfirst{\textbf{36.9259}} & \ranksecond{0.9716} & 0.1645 \\
   & PGSR & 7.1829 & 65.6311 & 83.3438 & 36.3226 & 0.9691 & 0.1283 \\
   & AmbiSuR & \rankthird{5.6188} & \ranksecond{76.9384} & \ranksecond{87.8502} & 35.7696 & 0.9697 & \ranksecond{0.0956} \\
\cmidrule(lr){2-8}
   & \red{\textbf{\method{}-P}} & \ranksecond{5.2372} & \rankthird{76.8842} & \rankthird{87.7858} & 36.2414 & \rankfirst{\textbf{0.9720}} & \rankthird{0.0958} \\
   & \red{\textbf{\method{}-A}} & \rankfirst{\textbf{\red{5.1813}}} & \rankfirst{\textbf{\red{77.3269}}} & \rankfirst{\textbf{\red{88.0900}}} & \red{35.9028} & \red{0.9694} & \rankfirst{\textbf{\red{0.0864}}} \\
\midrule

\multirow{7}{*}{\texttt{office3}} & 3DGS & 12.8253 & 39.1823 & 66.8761 & \rankfirst{\textbf{36.1834}} & 0.9688 & 0.1581 \\
   & 2DGS & 8.4854 & 63.2512 & 82.5187 & 35.9720 & 0.9680 & 0.1015 \\
   & GOF & 8.8060 & 60.7574 & 78.5665 & \rankthird{36.0380} & \ranksecond{0.9706} & 0.1402 \\
   & PGSR & 8.0157 & 68.5611 & 83.4115 & 35.3468 & 0.9669 & 0.1006 \\
   & AmbiSuR & \rankthird{5.0696} & \ranksecond{76.6728} & \rankthird{87.9780} & \ranksecond{36.0920} & \rankthird{0.9698} & \rankthird{0.0818} \\
\cmidrule(lr){2-8}
   & \red{\textbf{\method{}-P}} & \ranksecond{4.4672} & \rankthird{76.5628} & \ranksecond{88.4470} & 35.9433 & \rankfirst{\textbf{0.9722}} & \ranksecond{0.0717} \\
   & \red{\textbf{\method{}-A}} & \rankfirst{\textbf{\red{4.3675}}} & \rankfirst{\textbf{\red{78.2426}}} & \rankfirst{\textbf{\red{88.5549}}} & \red{35.6060} & \rankthird{\red{0.9698}} & \rankfirst{\textbf{\red{0.0693}}} \\
\midrule

\multirow{7}{*}{\texttt{office4}} & 3DGS & 16.2824 & 29.8815 & 63.9387 & 37.2627 & 0.9720 & 0.1668 \\
   & 2DGS & 9.9160 & 56.7211 & 81.6477 & 37.5453 & 0.9715 & 0.1040 \\
   & GOF & 8.0742 & 58.3921 & 77.2306 & \rankfirst{\textbf{38.3831}} & \ranksecond{0.9749} & 0.1482 \\
   & PGSR & 6.4117 & 69.6325 & 86.4877 & 37.2167 & 0.9725 & 0.0982 \\
   & AmbiSuR & \rankfirst{\textbf{4.9262}} & \rankfirst{\textbf{72.8874}} & \ranksecond{89.8396} & 37.7318 & 0.9727 & \rankthird{0.0761} \\
\cmidrule(lr){2-8}
   & \red{\textbf{\method{}-P}} & \rankthird{5.0089} & \ranksecond{71.2700} & \rankthird{89.7003} & \ranksecond{38.0231} & \rankfirst{\textbf{0.9754}} & \ranksecond{0.0746} \\
   & \red{\textbf{\method{}-A}} & \ranksecond{\red{4.9869}} & \rankthird{\red{70.7606}} & \rankfirst{\textbf{\red{89.9671}}} & \rankthird{\red{37.7792}} & \rankthird{\red{0.9739}} & \rankfirst{\textbf{\red{0.0720}}} \\
\midrule

\multirow{7}{*}{\texttt{room0}} & 3DGS & 14.4384 & 35.6307 & 62.2519 & \rankthird{38.0387} & \rankthird{0.9710} & 0.1332 \\
   & 2DGS & 8.5716 & 60.7137 & 81.0441 & 37.5408 & 0.9699 & 0.0834 \\
   & GOF & 8.0610 & 59.1908 & 76.4319 & \rankfirst{\textbf{38.2278}} & \ranksecond{0.9720} & 0.1232 \\
   & PGSR & 7.0585 & 68.2711 & 84.4945 & 37.7276 & 0.9703 & 0.0838 \\
   & AmbiSuR & \rankthird{5.4487} & \rankthird{81.6944} & \rankthird{90.0934} & 37.8265 & 0.9697 & \rankthird{0.0695} \\
\cmidrule(lr){2-8}
   & \red{\textbf{\method{}-P}} & \ranksecond{3.9629} & \ranksecond{83.7686} & \ranksecond{90.6096} & \ranksecond{38.1458} & \rankfirst{\textbf{0.9724}} & \ranksecond{0.0687} \\
   & \red{\textbf{\method{}-A}} & \rankfirst{\textbf{\red{3.9345}}} & \rankfirst{\textbf{\red{84.0760}}} & \rankfirst{\textbf{\red{91.3842}}} & \red{37.6139} & \red{0.9698} & \rankfirst{\textbf{\red{0.0658}}} \\
\midrule

\multirow{7}{*}{\texttt{room1}} & 3DGS & 18.7568 & 26.1244 & 59.2962 & 36.5543 & 0.9688 & 0.1789 \\
   & 2DGS & 11.7889 & 46.5120 & 79.2744 & 36.3258 & 0.9685 & 0.1132 \\
   & GOF & 9.2643 & 51.6253 & 74.3308 & 36.8442 & 0.9699 & 0.1671 \\
   & PGSR & 8.0592 & 66.8854 & 82.9540 & \rankthird{37.5170} & \rankthird{0.9713} & 0.1060 \\
   & AmbiSuR & \rankthird{3.6064} & \rankthird{84.3058} & \ranksecond{90.4547} & \ranksecond{37.5429} & \ranksecond{0.9716} & \ranksecond{0.0839} \\
\cmidrule(lr){2-8}
   & \red{\textbf{\method{}-P}} & \ranksecond{3.2618} & \ranksecond{89.6590} & \rankthird{90.3802} & \rankfirst{\textbf{37.5853}} & \rankfirst{\textbf{0.9735}} & \rankthird{0.0855} \\
   & \red{\textbf{\method{}-A}} & \rankfirst{\textbf{\red{2.9963}}} & \rankfirst{\textbf{\red{91.1051}}} & \rankfirst{\textbf{\red{91.0356}}} & \red{37.4306} & \red{0.9711} & \rankfirst{\textbf{\red{0.0835}}} \\
\midrule

\multirow{7}{*}{\texttt{room2}} & 3DGS & 20.6856 & 25.0655 & 59.9800 & 38.7474 & 0.9766 & 0.1584 \\
   & 2DGS & 14.9780 & 39.5566 & 76.2921 & 38.4726 & 0.9749 & 0.0974 \\
   & GOF & 12.9670 & 42.2849 & 72.4546 & \ranksecond{39.6378} & \ranksecond{0.9780} & 0.1461 \\
   & PGSR & 12.5115 & 51.6347 & 79.0389 & 39.0863 & 0.9762 & 0.0941 \\
   & AmbiSuR & \rankthird{8.5842} & \rankthird{64.0992} & \rankthird{86.9626} & \rankthird{39.3713} & 0.9768 & \rankthird{0.0704} \\
\cmidrule(lr){2-8}
   & \red{\textbf{\method{}-P}} & \ranksecond{6.5187} & \ranksecond{65.7688} & \ranksecond{87.3970} & \rankfirst{\textbf{39.6640}} & \rankfirst{\textbf{0.9790}} & \ranksecond{0.0687} \\
   & \red{\textbf{\method{}-A}} & \rankfirst{\textbf{\red{5.9114}}} & \rankfirst{\textbf{\red{70.0762}}} & \rankfirst{\textbf{\red{88.8509}}} & \red{39.3516} & \rankthird{\red{0.9769}} & \rankfirst{\textbf{\red{0.0670}}} \\
\bottomrule
\end{tabular}
\end{table*}

\clearpage
\begin{figure*}[tp]
\centering
\includegraphics[width=\textwidth]{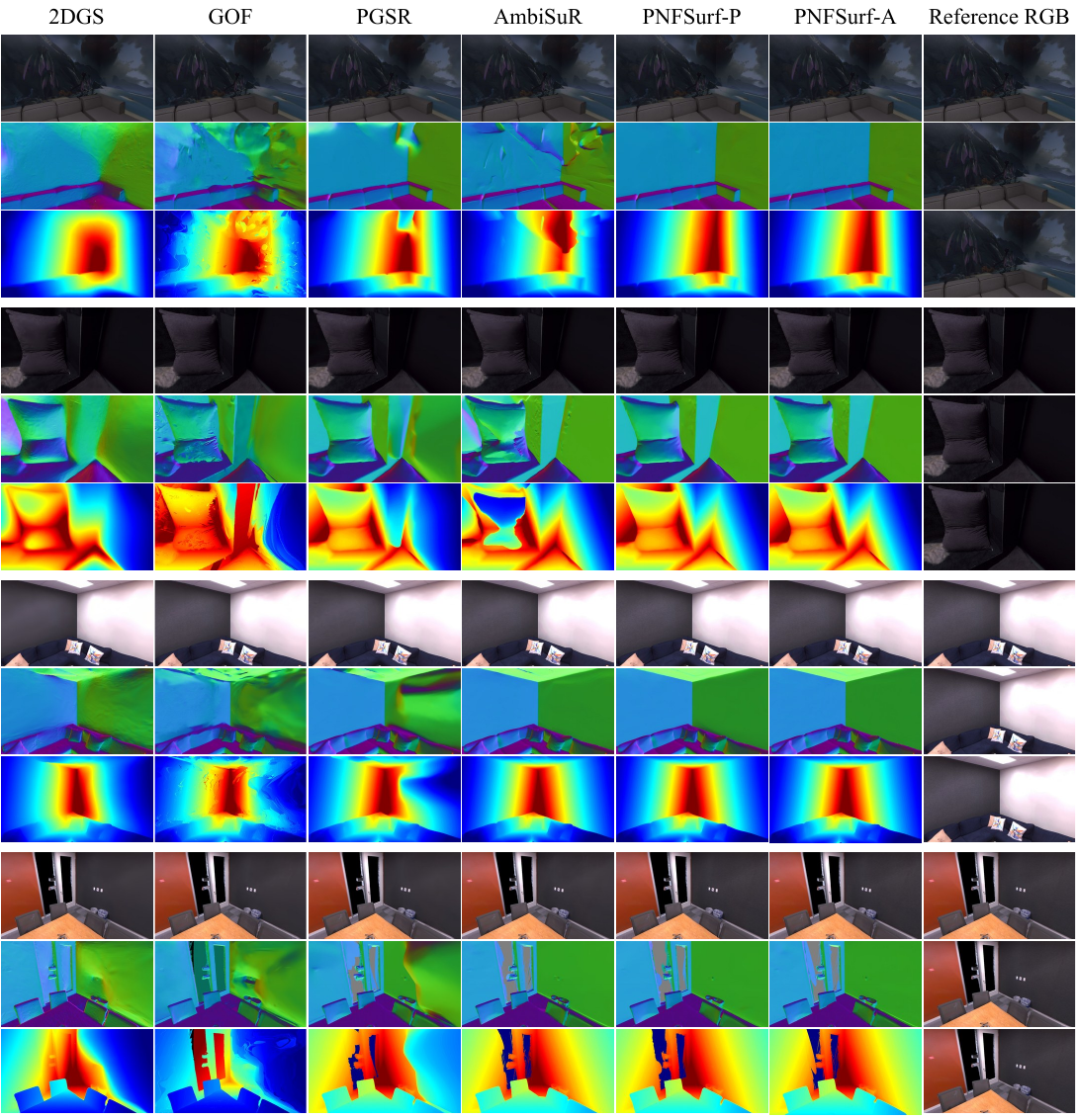}
\caption{Additional comparisons on Replica. Each scene compares RGB, normal, and depth maps from \method{}-P, \method{}-A, and the baselines under matched cameras and crops.}
\label{fig:replica-qualitative}\label{fig:additional-rgb-all}\label{fig:additional-normal-all}\label{fig:additional-depth-all}
\end{figure*}
\clearpage
\begin{figure*}[tp]
\centering
\includegraphics[width=\textwidth]{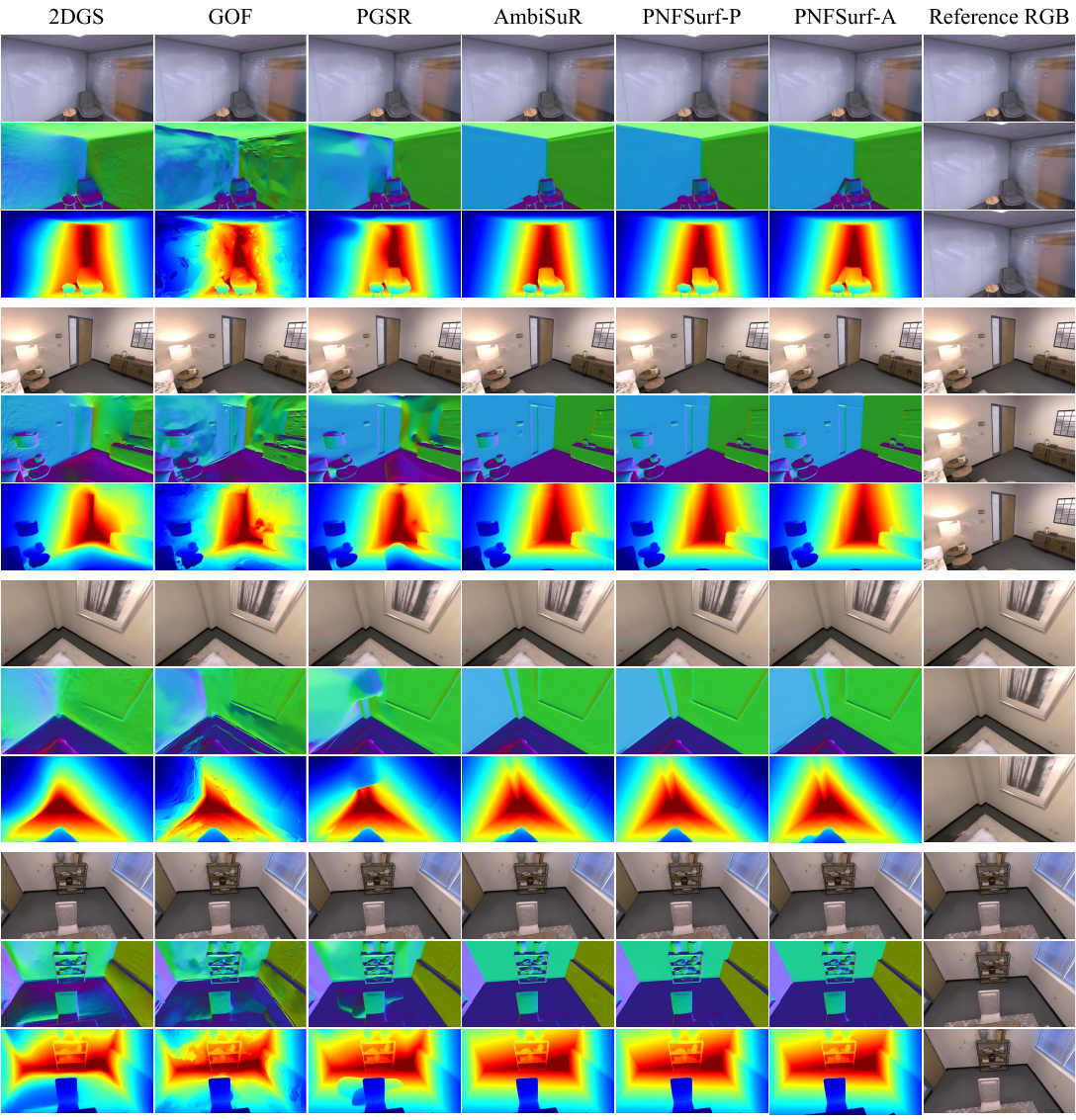}
\ContinuedFloat
\caption{Additional comparisons on Replica (continued), with RGB, normal, and depth maps for the remaining scenes.}
\end{figure*}

\clearpage
\begin{figure*}[tp]
\centering
\includegraphics[width=\textwidth]{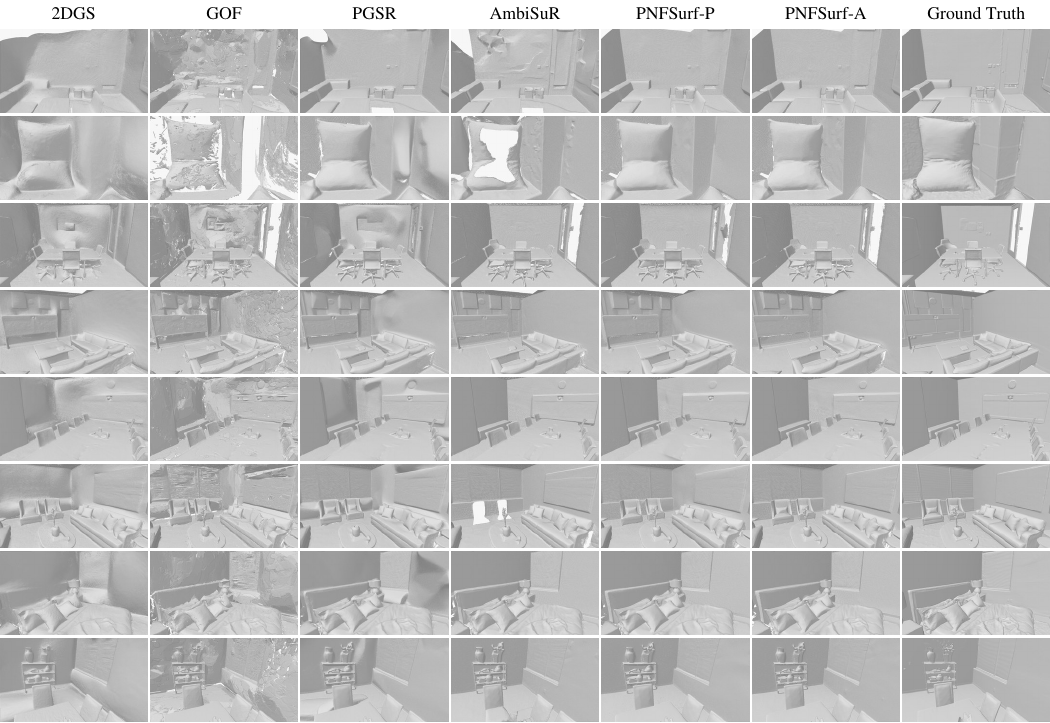}
\caption{Additional mesh comparisons on Replica. Each row shows one selected view shared by \method{}-P, \method{}-A, the baselines, and the ground-truth mesh.}
\label{fig:replica-mesh}
\end{figure*}
\clearpage

\begin{table*}[tp]
\centering
\captionsetup{skip=4pt}
\caption{ScanNet++ per-scene results. CD (cm); F-score and NC (\%); cell colors mark the top three ranks.}
\label{tab:scene-scannet}
\normalsize\setlength{\tabcolsep}{3pt}\renewcommand{\arraystretch}{0.80}
\setlength{\aboverulesep}{1pt}\setlength{\belowrulesep}{1pt}
\begin{tabular}{cccccccc}
\toprule
Scene & Method & \multicolumn{3}{c}{Reconstruction} & \multicolumn{3}{c}{Rendering} \\\cmidrule(lr){3-5}\cmidrule(lr){6-8}
 & & CD $\downarrow$ & F-score $\uparrow$ & NC $\uparrow$ & PSNR $\uparrow$ & SSIM $\uparrow$ & LPIPS $\downarrow$ \\
\midrule

\multirow{7}{*}{\texttt{66c98f4a9b}} & 3DGS & 13.1446 & 46.2660 & 61.3644 & 27.5194 & \rankthird{0.9056} & 0.2484 \\
   & 2DGS & 9.4123 & 59.2414 & 77.1099 & \rankthird{27.6267} & \ranksecond{0.9069} & \rankthird{0.1784} \\
   & GOF & \rankthird{6.4324} & 64.6005 & 66.5984 & 27.6229 & \rankthird{0.9056} & 0.2487 \\
   & PGSR & 6.7131 & \rankthird{69.8659} & \rankthird{80.7508} & \ranksecond{27.7353} & \rankfirst{\textbf{0.9071}} & \ranksecond{0.1760} \\
   & AmbiSuR & 10.5156 & 44.1918 & 73.3724 & 27.3530 & 0.9038 & 0.1852 \\
\cmidrule(lr){2-8}
   & \red{\textbf{\method{}-P}} & \rankfirst{\textbf{3.0848}} & \ranksecond{86.3047} & \rankfirst{\textbf{85.2494}} & \rankfirst{\textbf{27.7812}} & \rankfirst{\textbf{0.9071}} & \rankfirst{\textbf{0.1680}} \\
   & \red{\textbf{\method{}-A}} & \ranksecond{\red{3.1101}} & \rankfirst{\textbf{\red{87.0571}}} & \ranksecond{\red{84.1865}} & \red{25.5424} & \red{0.9001} & \red{0.1888} \\
\midrule

\multirow{7}{*}{\texttt{88cf747085}} & 3DGS & 10.5337 & 35.1755 & 61.8750 & \ranksecond{30.4231} & \rankfirst{\textbf{0.9325}} & 0.2524 \\
   & 2DGS & 5.2582 & 72.0433 & 84.2410 & 30.1638 & 0.9306 & \ranksecond{0.1855} \\
   & GOF & \rankthird{4.6521} & 72.0731 & 67.7036 & \rankthird{30.3882} & 0.9295 & 0.2641 \\
   & PGSR & 4.8012 & 75.5442 & 85.3036 & 30.3813 & \rankthird{0.9313} & \rankthird{0.1856} \\
   & AmbiSuR & 4.9047 & \rankthird{80.5122} & \rankthird{87.0917} & 28.1264 & 0.9150 & 0.2209 \\
\cmidrule(lr){2-8}
   & \red{\textbf{\method{}-P}} & \ranksecond{2.7229} & \ranksecond{88.0567} & \ranksecond{89.9684} & \rankfirst{\textbf{30.4919}} & \ranksecond{0.9314} & \rankfirst{\textbf{0.1777}} \\
   & \red{\textbf{\method{}-A}} & \rankfirst{\textbf{\red{2.5333}}} & \rankfirst{\textbf{\red{89.2272}}} & \rankfirst{\textbf{\red{90.9877}}} & \red{28.8233} & \red{0.9260} & \red{0.1955} \\
\midrule

\multirow{7}{*}{\texttt{8b5caf3398}} & 3DGS & 11.8396 & 23.1895 & 64.6658 & \rankfirst{\textbf{31.1919}} & \rankfirst{\textbf{0.9432}} & 0.2345 \\
   & 2DGS & 6.5321 & 56.7699 & \rankthird{85.3412} & \rankthird{30.8414} & \rankthird{0.9414} & 0.1461 \\
   & GOF & 6.3010 & 58.1994 & 73.7469 & \ranksecond{31.0723} & \ranksecond{0.9425} & 0.2417 \\
   & PGSR & \rankthird{5.3838} & \rankthird{71.6356} & 85.0152 & 30.5168 & 0.9395 & \rankthird{0.1455} \\
   & AmbiSuR & 10.1693 & 40.4894 & 81.5861 & 30.4610 & 0.9370 & 0.1480 \\
\cmidrule(lr){2-8}
   & \red{\textbf{\method{}-P}} & \rankfirst{\textbf{3.4177}} & \rankfirst{\textbf{87.2881}} & \rankfirst{\textbf{89.3159}} & 30.7668 & 0.9407 & \rankfirst{\textbf{0.1409}} \\
   & \red{\textbf{\method{}-A}} & \ranksecond{\red{3.5623}} & \ranksecond{\red{84.5811}} & \ranksecond{\red{88.9044}} & \red{30.5039} & \red{0.9380} & \ranksecond{\red{0.1438}} \\
\midrule

\multirow{7}{*}{\texttt{b20a261fdf}} & 3DGS & 17.8715 & 25.2270 & 67.0890 & \ranksecond{31.7590} & \ranksecond{0.9365} & 0.2480 \\
   & 2DGS & 7.5863 & \rankthird{50.2901} & 86.6161 & 31.5365 & 0.9325 & 0.1725 \\
   & GOF & 6.7708 & 46.5115 & 75.7861 & \rankfirst{\textbf{31.9836}} & \rankfirst{\textbf{0.9379}} & 0.2448 \\
   & PGSR & 7.2560 & 49.8504 & 89.0677 & 31.3072 & 0.9325 & \rankthird{0.1695} \\
   & AmbiSuR & \ranksecond{5.0803} & \ranksecond{69.3496} & \rankthird{90.1837} & 31.0084 & 0.9319 & \rankfirst{\textbf{0.1611}} \\
\cmidrule(lr){2-8}
   & \red{\textbf{\method{}-P}} & \rankthird{5.7639} & 48.6424 & \ranksecond{91.2858} & \rankthird{31.6094} & \rankthird{0.9348} & \ranksecond{0.1622} \\
   & \red{\textbf{\method{}-A}} & \rankfirst{\textbf{\red{4.0195}}} & \rankfirst{\textbf{\red{78.0173}}} & \rankfirst{\textbf{\red{91.3756}}} & \red{29.4751} & \red{0.9291} & \red{0.1789} \\
\bottomrule
\end{tabular}
\end{table*}

\begin{figure*}[tp]
\centering
\includegraphics[width=\textwidth]{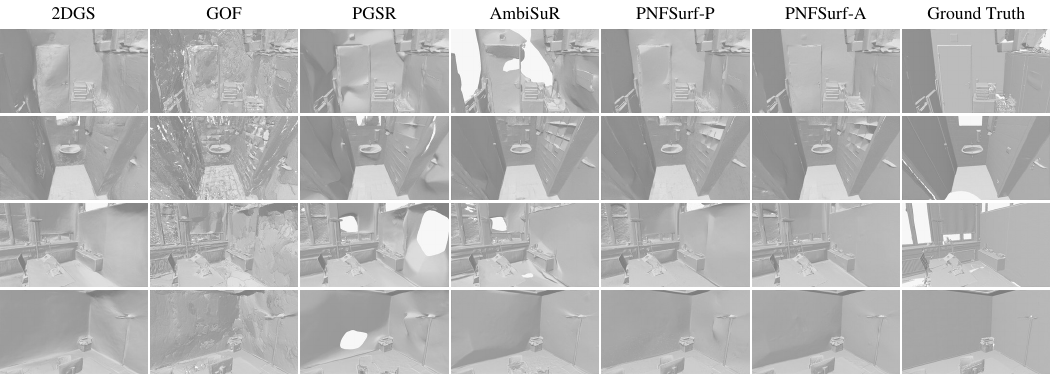}
\caption{Additional mesh comparisons on ScanNet++. Each row shows one selected view shared by \method{}-P, \method{}-A, the baselines, and the ground-truth mesh.}
\label{fig:scannet-mesh}
\end{figure*}
\clearpage
\begin{figure*}[tp]
\centering
\includegraphics[width=\textwidth]{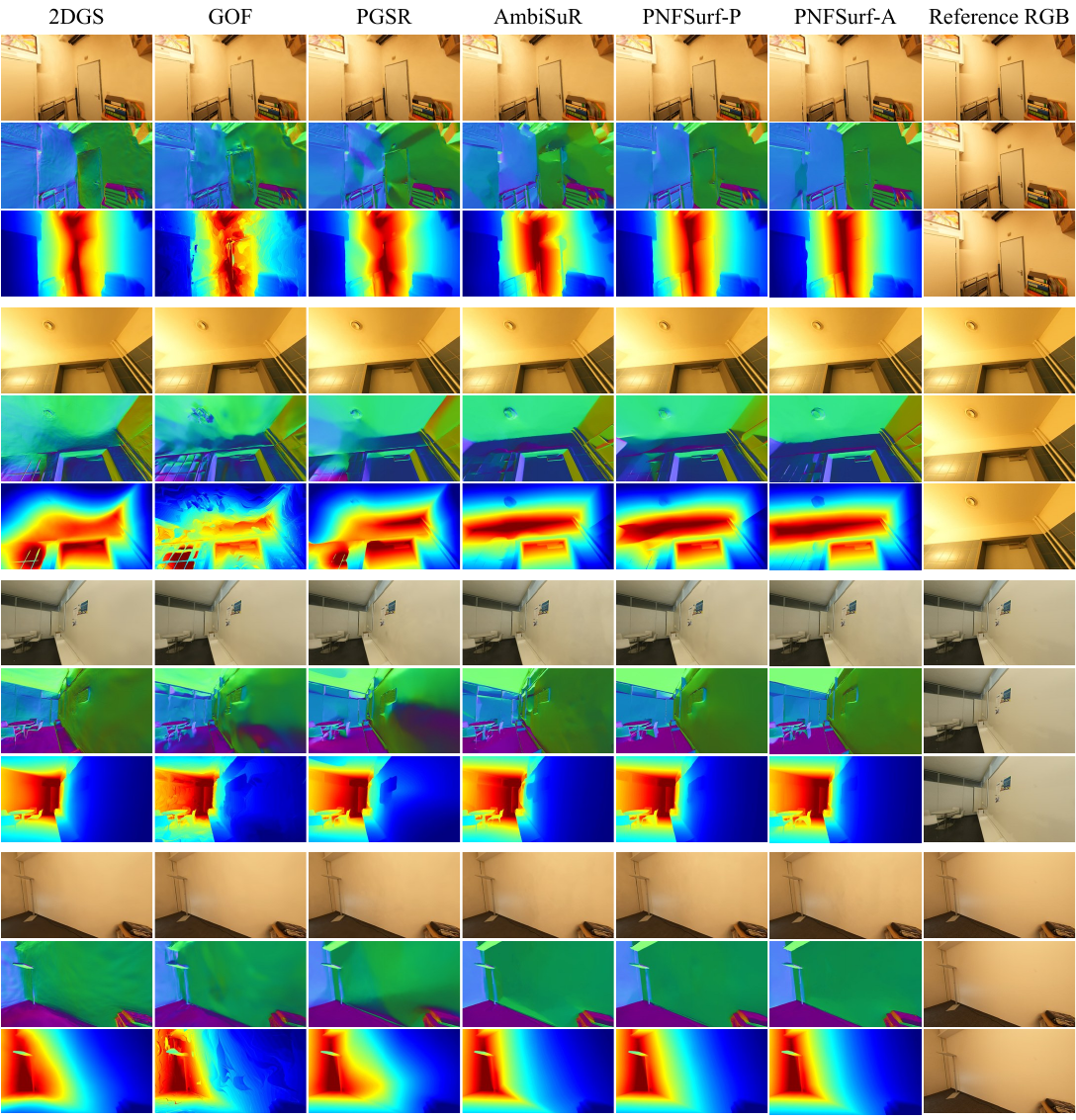}
\caption{Additional comparisons on ScanNet++. Each scene compares RGB, normal, and depth maps from \method{}-P, \method{}-A, and the baselines under matched cameras and crops. Depth colors are relative per image.}
\label{fig:scannet-rgb}\label{fig:scannet-geometry}
\end{figure*}

\clearpage

\begin{table*}[tp]
\centering
\captionsetup{skip=4pt}
\caption{MuSHRoom per-scene results. CD is in centimeters; F-score and NC are percentages.}
\label{tab:scene-mushroom}
\normalsize\setlength{\tabcolsep}{3pt}\renewcommand{\arraystretch}{0.80}
\setlength{\aboverulesep}{1pt}\setlength{\belowrulesep}{1pt}
\begin{tabular}{cccccccc}
\toprule
Scene & Method & \multicolumn{3}{c}{Reconstruction} & \multicolumn{3}{c}{Rendering} \\
\cmidrule(lr){3-5}\cmidrule(lr){6-8}
 & & CD $\downarrow$ & F-score $\uparrow$ & NC $\uparrow$ & PSNR $\uparrow$ & SSIM $\uparrow$ & LPIPS $\downarrow$ \\
\midrule
\multirow{7}{*}{classroom} & 3DGS & 15.4432 & 31.2491 & 59.1867 & \ranksecond{28.5082} & 0.8994 & 0.2356 \\
   & 2DGS & 9.6467 & 42.4638 & 72.5419 & 27.4045 & 0.8863 & 0.2075 \\
   & GOF & 12.1796 & 34.2840 & 63.4938 & 26.7651 & 0.8805 & 0.2677 \\
   & PGSR & 9.3634 & \rankthird{44.6995} & 72.0706 & 28.0655 & 0.8949 & 0.1830 \\
   & AmbiSuR & \rankthird{7.4402} & 44.4554 & \ranksecond{80.2766} & 28.2102 & \rankthird{0.9018} & \ranksecond{0.1798} \\
\cmidrule(lr){2-8}
   & \red{\textbf{\method{}-P}} & \ranksecond{6.9571} & \rankfirst{\textbf{49.6701}} & \rankthird{78.6973} & \rankfirst{\textbf{28.5967}} & \rankfirst{\textbf{0.9078}} & \rankfirst{\textbf{0.1685}} \\
   & \red{\textbf{\method{}-A}} & \rankfirst{\textbf{\red{6.5396}}} & \ranksecond{\red{47.8097}} & \rankfirst{\textbf{\red{80.9209}}} & \rankthird{\red{28.4785}} & \ranksecond{\red{0.9037}} & \rankthird{\red{0.1804}} \\
\midrule

\multirow{7}{*}{coffee\_room} & 3DGS & 11.3007 & 48.5088 & 58.6229 & \rankfirst{\textbf{25.8366}} & \rankthird{0.8926} & 0.2564 \\
   & 2DGS & 6.2451 & 67.3713 & 76.7373 & \ranksecond{25.6749} & 0.8838 & 0.2080 \\
   & GOF & 8.1170 & 60.5417 & 64.9346 & \rankthird{25.4018} & 0.8814 & 0.2589 \\
   & PGSR & 6.3422 & 72.8330 & 77.1995 & 25.2861 & 0.8852 & 0.1991 \\
   & AmbiSuR & \rankthird{3.9383} & \rankthird{84.4048} & \ranksecond{85.3061} & 24.6164 & 0.8869 & \rankthird{0.1935} \\
\cmidrule(lr){2-8}
   & \red{\textbf{\method{}-P}} & \ranksecond{3.5582} & \ranksecond{84.8605} & \rankthird{84.4366} & 25.3044 & \ranksecond{0.8939} & \rankfirst{\textbf{0.1860}} \\
   & \red{\textbf{\method{}-A}} & \rankfirst{\textbf{\red{3.3261}}} & \rankfirst{\textbf{\red{87.1861}}} & \rankfirst{\textbf{\red{86.4997}}} & \red{25.0808} & \rankfirst{\textbf{\red{0.8949}}} & \ranksecond{\red{0.1873}} \\
\midrule

\multirow{7}{*}{honka} & 3DGS & 14.6591 & 30.9260 & 59.6517 & \rankfirst{\textbf{25.1662}} & \rankthird{0.8796} & 0.2854 \\
   & 2DGS & 8.5073 & 51.0919 & 70.6900 & \ranksecond{24.8607} & 0.8639 & 0.2445 \\
   & GOF & 10.0658 & 46.4173 & 62.5754 & 24.3229 & 0.8509 & 0.3230 \\
   & PGSR & 8.8268 & 56.9425 & 70.5720 & 24.2705 & 0.8582 & 0.2450 \\
   & AmbiSuR & \ranksecond{4.6453} & \ranksecond{74.7604} & \ranksecond{81.8751} & 23.9814 & 0.8718 & \rankthird{0.2291} \\
\cmidrule(lr){2-8}
   & \red{\textbf{\method{}-P}} & \rankthird{5.3586} & \rankthird{71.5166} & \rankthird{78.8595} & \rankthird{24.5480} & \ranksecond{0.8801} & \rankfirst{\textbf{0.2212}} \\
   & \red{\textbf{\method{}-A}} & \rankfirst{\textbf{\red{4.2924}}} & \rankfirst{\textbf{\red{77.6989}}} & \rankfirst{\textbf{\red{82.7917}}} & \red{24.0706} & \rankfirst{\textbf{\red{0.8815}}} & \ranksecond{\red{0.2258}} \\
\midrule

\multirow{7}{*}{kokko} & 3DGS & 17.1674 & 24.8470 & 56.8617 & \ranksecond{23.6218} & \rankthird{0.8581} & 0.2419 \\
   & 2DGS & 12.2541 & 44.2670 & 66.8812 & 22.7407 & 0.8362 & \rankthird{0.2291} \\
   & GOF & 13.1209 & 45.1063 & 59.5013 & 22.1272 & 0.8127 & 0.3008 \\
   & PGSR & 18.7991 & 52.6555 & 67.4084 & 23.0714 & 0.8333 & 0.2292 \\
   & AmbiSuR & \rankthird{7.9362} & \rankthird{68.8709} & \rankthird{76.2583} & 22.2927 & 0.8326 & 0.2433 \\
\cmidrule(lr){2-8}
   & \red{\textbf{\method{}-P}} & \ranksecond{7.1114} & \ranksecond{70.4390} & \ranksecond{76.5127} & \rankfirst{\textbf{23.7537}} & \ranksecond{0.8603} & \rankfirst{\textbf{0.2025}} \\
   & \red{\textbf{\method{}-A}} & \rankfirst{\textbf{\red{5.0989}}} & \rankfirst{\textbf{\red{79.7144}}} & \rankfirst{\textbf{\red{79.1851}}} & \rankthird{\red{23.0720}} & \rankfirst{\textbf{\red{0.8680}}} & \ranksecond{\red{0.2102}} \\
\midrule

\multirow{7}{*}{vr\_room} & 3DGS & 19.5276 & 37.6440 & 58.6762 & \ranksecond{27.2735} & \rankthird{0.9005} & 0.2964 \\
   & 2DGS & 14.4595 & 52.2522 & 71.9979 & \rankthird{27.2391} & 0.8898 & 0.2640 \\
   & GOF & 15.1160 & 48.1164 & 63.2516 & 25.7153 & 0.8870 & 0.3171 \\
   & PGSR & 13.1665 & 54.7205 & 73.2111 & 26.7304 & 0.8938 & 0.2398 \\
   & AmbiSuR & \rankthird{7.6430} & \rankthird{65.3267} & \ranksecond{81.7565} & 26.8846 & 0.8979 & \rankthird{0.2370} \\
\cmidrule(lr){2-8}
   & \red{\textbf{\method{}-P}} & \ranksecond{6.5502} & \ranksecond{65.4285} & \rankthird{79.8793} & \rankfirst{\textbf{27.6315}} & \rankfirst{\textbf{0.9098}} & \rankfirst{\textbf{0.2128}} \\
   & \red{\textbf{\method{}-A}} & \rankfirst{\textbf{\red{5.1147}}} & \rankfirst{\textbf{\red{69.5686}}} & \rankfirst{\textbf{\red{83.2970}}} & \red{26.8353} & \ranksecond{\red{0.9062}} & \ranksecond{\red{0.2246}} \\
\bottomrule
\end{tabular}
\end{table*}

\begin{figure*}[tp]
\centering
\includegraphics[width=0.90\textwidth]{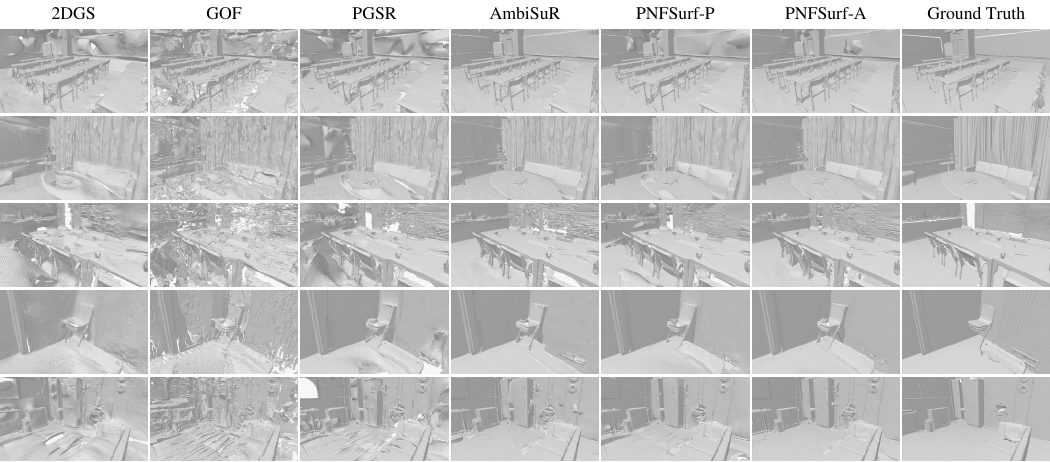}
\caption{Additional mesh comparisons on MuSHRoom. Each row shows one selected view shared by \method{}-P, \method{}-A, the baselines, and the ground-truth mesh.}
\label{fig:mushroom-mesh}
\end{figure*}
\begin{figure*}[tp]
\centering
\includegraphics[width=\textwidth]{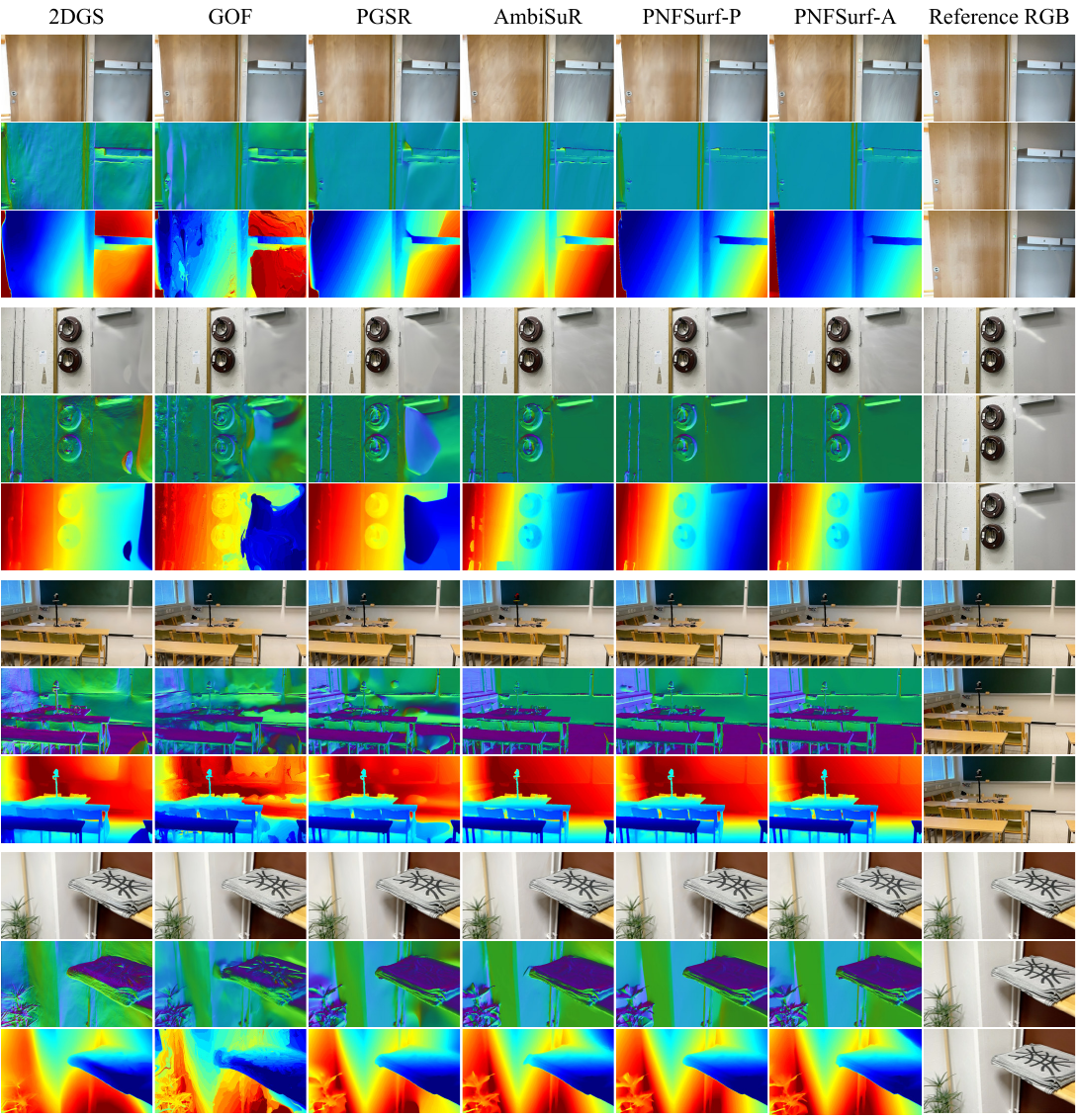}
\caption{Additional comparisons on MuSHRoom. Each scene compares RGB, normal, and depth maps from \method{}-P, \method{}-A, and the baselines under matched cameras and crops. Depth colors are relative per image.}
\label{fig:mushroom-qualitative}
\end{figure*}

\clearpage

\begin{table*}[tp]
\centering
\captionsetup{skip=4pt}
\caption{Per-scan results on DTU. CD is in millimeters, PSNR in dB, and training time in hours. Cell colors mark the three best distinct values for each scene and metric.}
\label{tab:scene-dtu}
\small
\setlength{\tabcolsep}{4pt}
\renewcommand{\arraystretch}{1.12}
\setlength{\aboverulesep}{1pt}
\setlength{\belowrulesep}{1pt}
\begin{minipage}[t]{0.485\linewidth}
\centering
\begin{tabular}[t]{w{c}{44pt}w{c}{52pt}w{c}{30pt}w{c}{30pt}w{c}{40pt}}
\toprule
Scene & Method & CD $\downarrow$ & PSNR $\uparrow$ & Time $\downarrow$ \\
\midrule
\multirow{10}{*}{\texttt{scan24}} & 2DGS & 0.50 & \rankthird{34.22} & \ranksecond{0.3} \\
 & GOF & 0.43 & \ranksecond{34.48} & 2.2 \\
 & GS2Mesh & 0.71 & 34.15 & \rankfirst{\textbf{0.1}} \\
 & VCR-GauS & 0.58 & 31.77 & \rankthird{0.5} \\
 & PGSR & 0.36 & 32.44 & 0.9 \\
 & MILo & 0.44 & \rankfirst{\textbf{34.87}} & 1.8 \\
 & GeoSVR & \rankthird{0.33} & 27.65 & 1.3 \\
 & AmbiSuR & \ranksecond{0.32} & 31.93 & 0.7 \\
\cmidrule(lr){2-5}
 & \textbf{\method{}-P} & \ranksecond{0.32} & 31.63 & 2.2 \\
 & \textbf{\method{}-A} & \rankfirst{\textbf{0.31}} & 32.18 & 1.9 \\
\midrule
\multirow{10}{*}{\texttt{scan37}} & 2DGS & 0.83 & \rankthird{31.52} & \ranksecond{0.3} \\
 & GOF & 0.76 & \ranksecond{32.18} & 1.6 \\
 & GS2Mesh & 0.85 & 29.86 & \rankfirst{\textbf{0.1}} \\
 & VCR-GauS & 0.88 & 28.23 & \rankthird{0.4} \\
 & PGSR & 0.55 & 27.89 & 0.9 \\
 & MILo & 0.73 & \rankfirst{\textbf{32.48}} & 1.7 \\
 & GeoSVR & 0.49 & 24.75 & 1.3 \\
 & AmbiSuR & \rankthird{0.47} & 28.19 & 0.8 \\
\cmidrule(lr){2-5}
 & \textbf{\method{}-P} & \ranksecond{0.45} & 27.11 & 2.4 \\
 & \textbf{\method{}-A} & \rankfirst{\textbf{0.43}} & 27.91 & 1.8 \\
\midrule
\multirow{10}{*}{\texttt{scan40}} & 2DGS & 0.36 & \rankthird{33.40} & \ranksecond{0.3} \\
 & GOF & \rankfirst{\textbf{0.28}} & \ranksecond{34.66} & 1.6 \\
 & GS2Mesh & 0.68 & 33.13 & \rankfirst{\textbf{0.1}} \\
 & VCR-GauS & 0.44 & 31.29 & \rankthird{0.5} \\
 & PGSR & 0.42 & 31.83 & 0.9 \\
 & MILo & 0.31 & \rankfirst{\textbf{35.13}} & 0.9 \\
 & GeoSVR & \rankthird{0.30} & 28.97 & 1.2 \\
 & AmbiSuR & 0.31 & 32.03 & 0.8 \\
\cmidrule(lr){2-5}
 & \textbf{\method{}-P} & 0.31 & 32.14 & 2.3 \\
 & \textbf{\method{}-A} & \ranksecond{0.29} & 32.05 & 2.0 \\
\midrule
\multirow{10}{*}{\texttt{scan55}} & 2DGS & 0.44 & 33.88 & \ranksecond{0.3} \\
 & GOF & \rankfirst{\textbf{0.31}} & \ranksecond{35.33} & 1.4 \\
 & GS2Mesh & 0.52 & \rankfirst{\textbf{37.39}} & \rankfirst{\textbf{0.1}} \\
 & VCR-GauS & 0.42 & \rankthird{34.74} & \rankthird{0.4} \\
 & PGSR & 0.35 & 34.41 & 0.8 \\
 & MILo & 0.36 & 34.54 & 2.3 \\
 & GeoSVR & \rankthird{0.33} & 29.86 & 1.3 \\
 & AmbiSuR & \rankthird{0.33} & 32.72 & 0.7 \\
\cmidrule(lr){2-5}
 & \textbf{\method{}-P} & \rankthird{0.33} & 33.47 & 2.1 \\
 & \textbf{\method{}-A} & \ranksecond{0.32} & 32.71 & 2.2 \\
\bottomrule
\end{tabular}
\end{minipage}%
\hfill
\begin{minipage}[t]{0.485\linewidth}
\centering
\begin{tabular}[t]{w{c}{44pt}w{c}{52pt}w{c}{30pt}w{c}{30pt}w{c}{40pt}}
\toprule
Scene & Method & CD $\downarrow$ & PSNR $\uparrow$ & Time $\downarrow$ \\
\midrule
\multirow{10}{*}{\texttt{scan63}} & 2DGS & 1.39 & \rankthird{36.98} & \ranksecond{0.3} \\
 & GOF & 1.27 & \ranksecond{37.45} & 0.9 \\
 & GS2Mesh & 0.74 & 33.34 & \rankfirst{\textbf{0.1}} \\
 & VCR-GauS & 1.00 & 32.38 & \ranksecond{0.3} \\
 & PGSR & 0.78 & 34.97 & 0.8 \\
 & MILo & 0.79 & \rankfirst{\textbf{37.89}} & 1.0 \\
 & GeoSVR & 0.72 & 28.15 & 1.3 \\
 & AmbiSuR & \rankthird{0.66} & 33.63 & \rankthird{0.7} \\
\cmidrule(lr){2-5}
 & \textbf{\method{}-P} & \rankfirst{\textbf{0.58}} & 34.23 & 1.7 \\
 & \textbf{\method{}-A} & \ranksecond{0.62} & 33.44 & 1.5 \\
\midrule
\multirow{10}{*}{\texttt{scan65}} & 2DGS & 0.93 & \rankthird{34.49} & \ranksecond{0.3} \\
 & GOF & 0.85 & 33.98 & 1.1 \\
 & GS2Mesh & 1.02 & \rankfirst{\textbf{36.40}} & \rankfirst{\textbf{0.1}} \\
 & VCR-GauS & 0.93 & 34.37 & \rankthird{0.4} \\
 & PGSR & 0.58 & 33.64 & 0.8 \\
 & MILo & 0.73 & \ranksecond{35.30} & 1.1 \\
 & GeoSVR & \ranksecond{0.48} & 31.32 & 1.2 \\
 & AmbiSuR & \rankfirst{\textbf{0.47}} & 32.33 & 0.7 \\
\cmidrule(lr){2-5}
 & \textbf{\method{}-P} & 0.53 & 32.48 & 1.7 \\
 & \textbf{\method{}-A} & \rankthird{0.50} & 32.30 & 1.5 \\
\midrule
\multirow{10}{*}{\texttt{scan69}} & 2DGS & 0.83 & 31.80 & \ranksecond{0.3} \\
 & GOF & 0.72 & \ranksecond{33.41} & 1.1 \\
 & GS2Mesh & 0.67 & \rankfirst{\textbf{34.29}} & \rankfirst{\textbf{0.1}} \\
 & VCR-GauS & 0.72 & 31.61 & \rankthird{0.4} \\
 & PGSR & 0.49 & 32.22 & 0.8 \\
 & MILo & 0.67 & \rankthird{33.38} & 1.0 \\
 & GeoSVR & \rankfirst{\textbf{0.42}} & 29.54 & 1.3 \\
 & AmbiSuR & \ranksecond{0.43} & 30.53 & 0.7 \\
\cmidrule(lr){2-5}
 & \textbf{\method{}-P} & \rankthird{0.44} & 31.55 & 1.7 \\
 & \textbf{\method{}-A} & \ranksecond{0.43} & 30.93 & 1.6 \\
\midrule
\multirow{10}{*}{\texttt{scan83}} & 2DGS & 1.24 & \ranksecond{33.95} & \ranksecond{0.3} \\
 & GOF & 1.09 & 31.94 & 1.0 \\
 & GS2Mesh & 1.07 & \rankfirst{\textbf{34.60}} & \rankfirst{\textbf{0.1}} \\
 & VCR-GauS & 1.36 & \rankthird{33.71} & \rankthird{0.4} \\
 & PGSR & 1.06 & 32.83 & 0.7 \\
 & MILo & 1.17 & 32.20 & 0.8 \\
 & GeoSVR & 1.05 & 30.03 & 1.2 \\
 & AmbiSuR & \rankthird{0.98} & 32.09 & 0.7 \\
\cmidrule(lr){2-5}
 & \textbf{\method{}-P} & \ranksecond{0.93} & 32.37 & 1.7 \\
 & \textbf{\method{}-A} & \rankfirst{\textbf{0.91}} & 32.99 & 1.6 \\
\bottomrule
\end{tabular}
\end{minipage}%
\end{table*}

\begin{table*}[tp]
\centering
\captionsetup{skip=4pt}
\ContinuedFloat
\caption{Per-scan results on DTU (continued). CD is in millimeters, PSNR in dB, and training time in hours. The bottom-right block reports averages over all 15 scans. Cell colors mark the three best distinct values for each scene and metric.}
\small
\setlength{\tabcolsep}{4pt}
\renewcommand{\arraystretch}{1.12}
\setlength{\aboverulesep}{1pt}
\setlength{\belowrulesep}{1pt}
\begin{minipage}[t]{0.485\linewidth}
\centering
\begin{tabular}[t]{w{c}{44pt}w{c}{52pt}w{c}{30pt}w{c}{30pt}w{c}{40pt}}
\toprule
Scene & Method & CD $\downarrow$ & PSNR $\uparrow$ & Time $\downarrow$ \\
\midrule
\multirow{10}{*}{\texttt{scan97}} & 2DGS & 1.01 & 31.27 & \ranksecond{0.3} \\
 & GOF & 1.00 & \ranksecond{32.78} & 1.4 \\
 & GS2Mesh & 0.98 & \rankfirst{\textbf{33.16}} & \rankfirst{\textbf{0.1}} \\
 & VCR-GauS & 1.37 & 31.46 & \rankthird{0.4} \\
 & PGSR & 0.63 & \rankthird{31.81} & 0.8 \\
 & MILo & 1.22 & 30.94 & 1.2 \\
 & GeoSVR & 0.62 & 27.06 & 1.3 \\
 & AmbiSuR & \rankthird{0.60} & 29.96 & 0.7 \\
\cmidrule(lr){2-5}
 & \textbf{\method{}-P} & \rankfirst{\textbf{0.54}} & 30.72 & 1.9 \\
 & \textbf{\method{}-A} & \ranksecond{0.59} & 30.18 & 1.7 \\
\midrule
\multirow{10}{*}{\texttt{scan105}} & 2DGS & 0.63 & \rankfirst{\textbf{33.93}} & \ranksecond{0.3} \\
 & GOF & 0.71 & 32.68 & 1.0 \\
 & GS2Mesh & \rankfirst{\textbf{0.45}} & 32.73 & \rankfirst{\textbf{0.1}} \\
 & VCR-GauS & 0.84 & 31.69 & \rankthird{0.4} \\
 & PGSR & 0.58 & \ranksecond{33.77} & 0.7 \\
 & MILo & 0.64 & 33.09 & 0.9 \\
 & GeoSVR & 0.56 & 29.87 & 1.3 \\
 & AmbiSuR & 0.54 & 33.19 & 0.7 \\
\cmidrule(lr){2-5}
 & \textbf{\method{}-P} & \ranksecond{0.48} & \rankthird{33.63} & 1.8 \\
 & \textbf{\method{}-A} & \rankthird{0.49} & 33.14 & 1.6 \\
\midrule
\multirow{10}{*}{\texttt{scan106}} & 2DGS & 0.66 & 36.20 & \ranksecond{0.3} \\
 & GOF & 0.64 & 37.43 & 1.0 \\
 & GS2Mesh & 0.52 & \rankfirst{\textbf{40.49}} & \rankfirst{\textbf{0.1}} \\
 & VCR-GauS & 0.64 & \ranksecond{37.77} & \rankthird{0.4} \\
 & PGSR & 0.47 & 36.46 & 0.7 \\
 & MILo & 0.62 & \rankthird{37.63} & 0.9 \\
 & GeoSVR & \rankfirst{\textbf{0.33}} & 33.82 & 1.3 \\
 & AmbiSuR & \rankthird{0.37} & 35.60 & 0.7 \\
\cmidrule(lr){2-5}
 & \textbf{\method{}-P} & 0.44 & 36.28 & 1.8 \\
 & \textbf{\method{}-A} & \ranksecond{0.36} & 35.61 & 1.6 \\
\midrule
\multirow{10}{*}{\texttt{scan110}} & 2DGS & 1.59 & 34.57 & \ranksecond{0.3} \\
 & GOF & 1.21 & \rankthird{35.56} & 0.9 \\
 & GS2Mesh & 0.71 & \rankfirst{\textbf{37.24}} & \rankfirst{\textbf{0.1}} \\
 & VCR-GauS & 1.19 & 35.09 & \rankthird{0.4} \\
 & PGSR & 0.51 & 35.28 & 0.7 \\
 & MILo & 0.94 & \ranksecond{36.37} & 0.6 \\
 & GeoSVR & \rankthird{0.44} & 29.29 & 1.3 \\
 & AmbiSuR & 0.45 & 32.90 & 0.7 \\
\cmidrule(lr){2-5}
 & \textbf{\method{}-P} & \ranksecond{0.41} & 34.84 & 1.6 \\
 & \textbf{\method{}-A} & \rankfirst{\textbf{0.40}} & 33.49 & 1.5 \\
\bottomrule
\end{tabular}
\end{minipage}%
\hfill
\begin{minipage}[t]{0.485\linewidth}
\centering
\begin{tabular}[t]{w{c}{44pt}w{c}{52pt}w{c}{30pt}w{c}{30pt}w{c}{40pt}}
\toprule
Scene & Method & CD $\downarrow$ & PSNR $\uparrow$ & Time $\downarrow$ \\
\midrule
\multirow{10}{*}{\texttt{scan114}} & 2DGS & 0.42 & 32.85 & \ranksecond{0.3} \\
 & GOF & 0.47 & 33.48 & 1.0 \\
 & GS2Mesh & 0.39 & \rankfirst{\textbf{35.69}} & \rankfirst{\textbf{0.1}} \\
 & VCR-GauS & 0.50 & \rankthird{33.51} & \rankthird{0.4} \\
 & PGSR & \rankthird{0.31} & 33.04 & 0.9 \\
 & MILo & 0.35 & \ranksecond{33.62} & 0.9 \\
 & GeoSVR & \rankthird{0.31} & 30.19 & 1.4 \\
 & AmbiSuR & \ranksecond{0.29} & 32.09 & 0.7 \\
\cmidrule(lr){2-5}
 & \textbf{\method{}-P} & 0.32 & 32.77 & 1.8 \\
 & \textbf{\method{}-A} & \rankfirst{\textbf{0.27}} & 32.11 & 1.7 \\
\midrule
\multirow{10}{*}{\texttt{scan118}} & 2DGS & 0.66 & 37.39 & \ranksecond{0.3} \\
 & GOF & 0.91 & \rankthird{39.21} & 0.9 \\
 & GS2Mesh & 0.45 & \rankfirst{\textbf{42.15}} & \rankfirst{\textbf{0.1}} \\
 & VCR-GauS & 0.59 & \ranksecond{39.79} & \rankthird{0.4} \\
 & PGSR & \rankthird{0.37} & 37.79 & 0.8 \\
 & MILo & 0.75 & 39.13 & 0.7 \\
 & GeoSVR & \rankfirst{\textbf{0.34}} & 35.63 & 1.4 \\
 & AmbiSuR & \ranksecond{0.35} & 37.26 & 0.6 \\
\cmidrule(lr){2-5}
 & \textbf{\method{}-P} & \ranksecond{0.35} & 37.40 & 1.6 \\
 & \textbf{\method{}-A} & \ranksecond{0.35} & 37.43 & 1.6 \\
\midrule
\multirow{10}{*}{\texttt{scan122}} & 2DGS & 0.51 & 37.75 & \ranksecond{0.3} \\
 & GOF & 0.45 & \rankthird{39.08} & 0.9 \\
 & GS2Mesh & 0.44 & \rankfirst{\textbf{41.63}} & \rankfirst{\textbf{0.1}} \\
 & VCR-GauS & 0.54 & 37.04 & \ranksecond{0.3} \\
 & PGSR & \rankthird{0.34} & 37.57 & 0.8 \\
 & MILo & 0.48 & \ranksecond{39.18} & 0.7 \\
 & GeoSVR & \ranksecond{0.33} & 35.82 & 1.4 \\
 & AmbiSuR & \ranksecond{0.33} & 37.10 & \rankthird{0.6} \\
\cmidrule(lr){2-5}
 & \textbf{\method{}-P} & \rankfirst{\textbf{0.32}} & 36.93 & 2.2 \\
 & \textbf{\method{}-A} & \ranksecond{0.33} & 37.18 & 1.7 \\
\midrule
\multirow{10}{*}{\texttt{Mean}} & 2DGS & 0.80 & 34.28 & \ranksecond{0.3} \\
 & GOF & 0.74 & \rankthird{34.91} & 1.2 \\
 & GS2Mesh & 0.68 & \rankfirst{\textbf{35.75}} & \rankfirst{\textbf{0.1}} \\
 & VCR-GauS & 0.80 & 33.63 & \rankthird{0.4} \\
 & PGSR & 0.52 & 33.73 & 0.8 \\
 & MILo & 0.68 & \ranksecond{35.05} & 1.1 \\
 & GeoSVR & 0.47 & 30.13 & 1.3 \\
 & AmbiSuR & \rankthird{0.46} & 32.77 & 0.7 \\
\cmidrule(lr){2-5}
 & \textbf{\method{}-P} & \ranksecond{0.45} & 33.17 & 1.9 \\
 & \textbf{\method{}-A} & \rankfirst{\textbf{0.44}} & 32.91 & 1.7 \\
\bottomrule
\end{tabular}
\end{minipage}%
\end{table*}

\begin{table*}[tp]
\centering
\captionsetup{skip=4pt}
\caption{Per-scene results on NeRF-Synthetic. CD is scaled by $10^{2}$, NC is a percentage, and PSNR is in dB. Cell colors mark the three best distinct values for each scene and metric.}
\label{tab:scene-nerf-synthetic}
\small
\setlength{\tabcolsep}{4pt}
\renewcommand{\arraystretch}{1.12}
\setlength{\aboverulesep}{1pt}
\setlength{\belowrulesep}{1pt}
\begin{minipage}[t]{0.485\linewidth}
\centering
\begin{tabular}[t]{w{c}{44pt}w{c}{52pt}w{c}{30pt}w{c}{30pt}w{c}{40pt}}
\toprule
\multirow{2}{*}{Scene} & \multirow{2}{*}{Method} & \multicolumn{2}{c}{Reconstruction} & \multicolumn{1}{c}{Rendering} \\
\cmidrule(lr){3-4}\cmidrule(lr){5-5}
 & & CD $\downarrow$ & NC $\uparrow$ & PSNR $\uparrow$ \\
\midrule
\multirow{10}{*}{\texttt{chair}} & 2DGS & 1.96 & 74.79 & 35.24 \\
 & GOF & 2.36 & 75.47 & \rankthird{35.85} \\
 & GS2Mesh & 1.83 & 80.04 & \ranksecond{35.86} \\
 & VCR-GauS & 1.81 & \rankfirst{\textbf{81.20}} & 35.22 \\
 & PGSR & \rankthird{1.77} & 80.02 & 34.93 \\
 & MILo & \rankfirst{\textbf{1.61}} & 80.36 & \rankfirst{\textbf{36.37}} \\
 & GeoSVR & 1.82 & 78.49 & 34.39 \\
 & AmbiSuR & 2.04 & 78.66 & 31.49 \\
\cmidrule(lr){2-5}
 & \textbf{\method{}-P} & \ranksecond{1.65} & \rankthird{80.87} & 34.55 \\
 & \textbf{\method{}-A} & 2.04 & \ranksecond{81.14} & 31.61 \\
\midrule
\multirow{10}{*}{\texttt{drums}} & 2DGS & 1.97 & 75.75 & \rankthird{26.13} \\
 & GOF & 1.34 & 80.57 & \ranksecond{26.15} \\
 & GS2Mesh & 4.74 & 72.06 & \ranksecond{26.15} \\
 & VCR-GauS & 1.62 & 77.70 & 25.93 \\
 & PGSR & 1.40 & 79.18 & 25.75 \\
 & MILo & 1.43 & 75.95 & \rankfirst{\textbf{26.27}} \\
 & GeoSVR & 1.29 & 76.24 & 25.17 \\
 & AmbiSuR & \ranksecond{1.00} & \rankthird{80.93} & 25.46 \\
\cmidrule(lr){2-5}
 & \textbf{\method{}-P} & \rankthird{1.19} & \ranksecond{82.23} & 25.73 \\
 & \textbf{\method{}-A} & \rankfirst{\textbf{0.98}} & \rankfirst{\textbf{83.15}} & 25.49 \\
\midrule
\multirow{10}{*}{\texttt{ficus}} & 2DGS & 2.49 & 73.45 & \rankfirst{\textbf{35.42}} \\
 & GOF & \ranksecond{0.83} & 80.83 & \rankthird{35.03} \\
 & GS2Mesh & 11.00 & 74.05 & 34.84 \\
 & VCR-GauS & 0.98 & 77.49 & 34.02 \\
 & PGSR & 1.01 & \ranksecond{82.02} & 31.71 \\
 & MILo & 1.09 & 76.65 & \ranksecond{35.23} \\
 & GeoSVR & 1.10 & 74.18 & 33.52 \\
 & AmbiSuR & \rankthird{0.86} & \rankfirst{\textbf{82.24}} & 31.07 \\
\cmidrule(lr){2-5}
 & \textbf{\method{}-P} & \ranksecond{0.83} & 81.08 & 31.51 \\
 & \textbf{\method{}-A} & \rankfirst{\textbf{0.79}} & \rankthird{81.71} & 31.00 \\
\midrule
\multirow{10}{*}{\texttt{hotdog}} & 2DGS & 3.08 & 80.70 & \rankthird{37.43} \\
 & GOF & 3.61 & \rankfirst{\textbf{87.02}} & 37.29 \\
 & GS2Mesh & \rankfirst{\textbf{2.88}} & 81.65 & \ranksecond{37.69} \\
 & VCR-GauS & 3.20 & 84.62 & 36.98 \\
 & PGSR & 3.07 & 84.88 & 35.57 \\
 & MILo & 3.18 & 82.10 & \rankfirst{\textbf{37.83}} \\
 & GeoSVR & 3.08 & 84.21 & 36.28 \\
 & AmbiSuR & \ranksecond{3.02} & 84.88 & 34.71 \\
\cmidrule(lr){2-5}
 & \textbf{\method{}-P} & 3.09 & \rankthird{86.68} & 35.26 \\
 & \textbf{\method{}-A} & \rankthird{3.06} & \ranksecond{86.84} & 34.63 \\
\bottomrule
\end{tabular}
\end{minipage}%
\hfill
\begin{minipage}[t]{0.485\linewidth}
\centering
\begin{tabular}[t]{w{c}{44pt}w{c}{52pt}w{c}{30pt}w{c}{30pt}w{c}{40pt}}
\toprule
\multirow{2}{*}{Scene} & \multirow{2}{*}{Method} & \multicolumn{2}{c}{Reconstruction} & \multicolumn{1}{c}{Rendering} \\
\cmidrule(lr){3-4}\cmidrule(lr){5-5}
 & & CD $\downarrow$ & NC $\uparrow$ & PSNR $\uparrow$ \\
\midrule
\multirow{10}{*}{\texttt{lego}} & 2DGS & \rankfirst{\textbf{1.74}} & 59.66 & 35.16 \\
 & GOF & 2.36 & \rankfirst{\textbf{63.30}} & \rankthird{35.43} \\
 & GS2Mesh & 2.20 & 59.10 & \rankfirst{\textbf{35.79}} \\
 & VCR-GauS & 2.29 & 60.35 & 33.10 \\
 & PGSR & 2.06 & 60.96 & 33.53 \\
 & MILo & \rankthird{1.95} & \rankthird{61.28} & \ranksecond{35.65} \\
 & GeoSVR & 2.03 & 60.53 & 32.92 \\
 & AmbiSuR & 1.98 & 60.54 & 32.38 \\
\cmidrule(lr){2-5}
 & \textbf{\method{}-P} & \ranksecond{1.90} & \ranksecond{61.78} & 33.02 \\
 & \textbf{\method{}-A} & 1.96 & 61.20 & 32.21 \\
\midrule
\multirow{10}{*}{\texttt{materials}} & 2DGS & \ranksecond{1.39} & \ranksecond{84.77} & 29.71 \\
 & GOF & \rankfirst{\textbf{1.33}} & 81.24 & \ranksecond{30.03} \\
 & GS2Mesh & 1.64 & 79.94 & \rankthird{30.00} \\
 & VCR-GauS & 1.52 & \rankfirst{\textbf{91.00}} & 29.18 \\
 & PGSR & 1.65 & 73.03 & 28.62 \\
 & MILo & \rankfirst{\textbf{1.33}} & \rankthird{84.12} & \rankfirst{\textbf{30.42}} \\
 & GeoSVR & 1.49 & 76.65 & 29.98 \\
 & AmbiSuR & 1.47 & 73.48 & 26.68 \\
\cmidrule(lr){2-5}
 & \textbf{\method{}-P} & 1.44 & 76.93 & 27.46 \\
 & \textbf{\method{}-A} & \rankthird{1.42} & 77.35 & 26.63 \\
\midrule
\multirow{10}{*}{\texttt{mic}} & 2DGS & 1.77 & 67.78 & 35.04 \\
 & GOF & 1.06 & 73.63 & \ranksecond{35.59} \\
 & GS2Mesh & 1.61 & 66.79 & \rankthird{35.39} \\
 & VCR-GauS & 1.02 & 74.86 & 34.67 \\
 & PGSR & 0.98 & \rankthird{75.62} & 34.26 \\
 & MILo & 1.73 & 68.95 & \rankfirst{\textbf{35.90}} \\
 & GeoSVR & \ranksecond{0.91} & 73.91 & 33.23 \\
 & AmbiSuR & 0.93 & 75.23 & 32.48 \\
\cmidrule(lr){2-5}
 & \textbf{\method{}-P} & \rankthird{0.92} & \ranksecond{77.29} & 33.78 \\
 & \textbf{\method{}-A} & \rankfirst{\textbf{0.89}} & \rankfirst{\textbf{77.62}} & 32.63 \\
\midrule
\multirow{10}{*}{\texttt{ship}} & 2DGS & 2.64 & 68.86 & 30.59 \\
 & GOF & 5.43 & 71.86 & \rankthird{30.63} \\
 & GS2Mesh & 2.50 & 74.69 & \ranksecond{30.92} \\
 & VCR-GauS & 3.32 & \rankthird{79.18} & 29.54 \\
 & PGSR & 2.62 & 78.37 & 30.35 \\
 & MILo & 1.84 & 78.91 & \rankfirst{\textbf{31.61}} \\
 & GeoSVR & \rankthird{1.80} & 73.15 & 29.87 \\
 & AmbiSuR & 2.06 & 78.52 & 29.41 \\
\cmidrule(lr){2-5}
 & \textbf{\method{}-P} & \rankfirst{\textbf{1.62}} & \rankfirst{\textbf{83.14}} & 30.53 \\
 & \textbf{\method{}-A} & \ranksecond{1.74} & \ranksecond{81.87} & 29.72 \\
\bottomrule
\end{tabular}
\end{minipage}%
\end{table*}

\begin{table*}[tp]
\centering
\captionsetup{skip=4pt}
\caption{Per-scene results on Tanks and Temples. F-score is on a $0$--$1$ scale. Cell colors mark the three best distinct values for each scene.}
\label{tab:scene-tnt}
\small
\setlength{\tabcolsep}{4pt}
\renewcommand{\arraystretch}{0.94}
\setlength{\aboverulesep}{1pt}
\setlength{\belowrulesep}{1pt}
\begin{minipage}[t]{0.485\linewidth}
\centering
\begin{tabular}[t]{w{c}{68pt}w{c}{68pt}w{c}{77pt}}
\toprule
Scene & Method & F-score $\uparrow$ \\
\midrule
\multirow{6}{*}{\texttt{Barn}} & 2DGS & 0.39 \\
 & GOF & 0.43 \\
 & PGSR & 0.64 \\
 & AmbiSuR & \rankthird{0.65} \\
\cmidrule(lr){2-3}
 & \textbf{\method{}-P} & \ranksecond{0.66} \\
 & \textbf{\method{}-A} & \rankfirst{\textbf{0.67}} \\
\midrule
\multirow{6}{*}{\texttt{Caterpillar}} & 2DGS & 0.18 \\
 & GOF & \rankthird{0.33} \\
 & PGSR & \ranksecond{0.49} \\
 & AmbiSuR & \ranksecond{0.49} \\
\cmidrule(lr){2-3}
 & \textbf{\method{}-P} & \rankfirst{\textbf{0.50}} \\
 & \textbf{\method{}-A} & \rankfirst{\textbf{0.50}} \\
\midrule
\multirow{6}{*}{\texttt{Courthouse}} & 2DGS & 0.15 \\
 & GOF & \rankthird{0.19} \\
 & PGSR & \rankthird{0.19} \\
 & AmbiSuR & \rankfirst{\textbf{0.29}} \\
\cmidrule(lr){2-3}
 & \textbf{\method{}-P} & \ranksecond{0.21} \\
 & \textbf{\method{}-A} & \rankfirst{\textbf{0.29}} \\
\bottomrule
\end{tabular}
\end{minipage}%
\hfill
\begin{minipage}[t]{0.485\linewidth}
\centering
\begin{tabular}[t]{w{c}{68pt}w{c}{68pt}w{c}{77pt}}
\toprule
Scene & Method & F-score $\uparrow$ \\
\midrule
\multirow{6}{*}{\texttt{Ignatius}} & 2DGS & 0.44 \\
 & GOF & 0.59 \\
 & PGSR & \rankthird{0.75} \\
 & AmbiSuR & \rankfirst{\textbf{0.77}} \\
\cmidrule(lr){2-3}
 & \textbf{\method{}-P} & \ranksecond{0.76} \\
 & \textbf{\method{}-A} & \rankfirst{\textbf{0.77}} \\
\midrule
\multirow{6}{*}{\texttt{Meetingroom}} & 2DGS & 0.17 \\
 & GOF & 0.20 \\
 & PGSR & 0.31 \\
 & AmbiSuR & \ranksecond{0.40} \\
\cmidrule(lr){2-3}
 & \textbf{\method{}-P} & \rankthird{0.37} \\
 & \textbf{\method{}-A} & \rankfirst{\textbf{0.43}} \\
\midrule
\multirow{6}{*}{\texttt{Truck}} & 2DGS & 0.40 \\
 & GOF & 0.46 \\
 & PGSR & 0.66 \\
 & AmbiSuR & \rankthird{0.67} \\
\cmidrule(lr){2-3}
 & \textbf{\method{}-P} & \ranksecond{0.69} \\
 & \textbf{\method{}-A} & \rankfirst{\textbf{0.70}} \\
\bottomrule
\end{tabular}
\end{minipage}%
\end{table*}

\begin{table*}[tp]
\centering
\captionsetup{skip=4pt}
\caption{Per-scene rendering results on Mip-NeRF~360. PSNR is in dB. Cell colors mark the three best distinct values for each scene and metric.}
\label{tab:scene-mipnerf360}
\small
\setlength{\tabcolsep}{4pt}
\renewcommand{\arraystretch}{0.94}
\setlength{\aboverulesep}{1pt}
\setlength{\belowrulesep}{1pt}
\begin{minipage}[t]{0.485\linewidth}
\centering
\begin{tabular}[t]{w{c}{44pt}w{c}{52pt}w{c}{30pt}w{c}{30pt}w{c}{40pt}}
\toprule
\multicolumn{5}{c}{\textbf{Outdoor}} \\
\midrule
Scene & Method & PSNR $\uparrow$ & SSIM $\uparrow$ & LPIPS $\downarrow$ \\
\midrule
\multirow{6}{*}{\texttt{Bicycle}} & 2DGS & 24.98 & 0.745 & 0.264 \\
 & GOF & 25.56 & 0.790 & \rankfirst{\textbf{0.175}} \\
 & PGSR & \rankfirst{\textbf{25.67}} & \rankfirst{\textbf{0.794}} & 0.185 \\
 & AmbiSuR & \rankthird{25.64} & \rankthird{0.792} & \ranksecond{0.183} \\
\cmidrule(lr){2-5}
 & \textbf{\method{}-P} & 25.62 & \rankthird{0.792} & \rankthird{0.184} \\
 & \textbf{\method{}-A} & \ranksecond{25.66} & \ranksecond{0.793} & \ranksecond{0.183} \\
\midrule
\multirow{6}{*}{\texttt{Flowers}} & 2DGS & 21.19 & 0.589 & 0.366 \\
 & GOF & \rankfirst{\textbf{21.71}} & \rankfirst{\textbf{0.641}} & 0.274 \\
 & PGSR & 21.52 & 0.637 & \rankfirst{\textbf{0.264}} \\
 & AmbiSuR & \ranksecond{21.68} & \rankthird{0.638} & \ranksecond{0.269} \\
\cmidrule(lr){2-5}
 & \textbf{\method{}-P} & 21.56 & \rankthird{0.638} & \rankfirst{\textbf{0.264}} \\
 & \textbf{\method{}-A} & \rankthird{21.64} & \ranksecond{0.639} & \rankthird{0.271} \\
\midrule
\multirow{6}{*}{\texttt{Garden}} & 2DGS & 26.80 & 0.849 & \rankthird{0.142} \\
 & GOF & \rankfirst{\textbf{27.43}} & \rankfirst{\textbf{0.875}} & \rankfirst{\textbf{0.103}} \\
 & PGSR & \ranksecond{27.42} & \rankthird{0.872} & \rankfirst{\textbf{0.103}} \\
 & AmbiSuR & \rankthird{27.24} & 0.871 & \rankfirst{\textbf{0.103}} \\
\cmidrule(lr){2-5}
 & \textbf{\method{}-P} & 27.15 & \ranksecond{0.873} & \ranksecond{0.105} \\
 & \textbf{\method{}-A} & 27.21 & \rankthird{0.872} & \rankfirst{\textbf{0.103}} \\
\midrule
\multirow{6}{*}{\texttt{Stump}} & 2DGS & 26.32 & 0.767 & 0.250 \\
 & GOF & 26.94 & 0.793 & \rankfirst{\textbf{0.189}} \\
 & PGSR & 26.97 & \rankthird{0.798} & \rankthird{0.191} \\
 & AmbiSuR & \rankthird{27.02} & \ranksecond{0.799} & \ranksecond{0.190} \\
\cmidrule(lr){2-5}
 & \textbf{\method{}-P} & \rankfirst{\textbf{27.09}} & 0.797 & \rankthird{0.191} \\
 & \textbf{\method{}-A} & \ranksecond{27.07} & \rankfirst{\textbf{0.800}} & \rankthird{0.191} \\
\midrule
\multirow{6}{*}{\texttt{Treehill}} & 2DGS & \rankthird{22.41} & 0.635 & 0.368 \\
 & GOF & \ranksecond{22.46} & 0.651 & 0.274 \\
 & PGSR & 22.22 & 0.659 & 0.272 \\
 & AmbiSuR & 22.12 & \rankthird{0.660} & \ranksecond{0.265} \\
\cmidrule(lr){2-5}
 & \textbf{\method{}-P} & \rankfirst{\textbf{22.48}} & \rankfirst{\textbf{0.665}} & \rankfirst{\textbf{0.261}} \\
 & \textbf{\method{}-A} & 22.12 & \ranksecond{0.661} & \rankthird{0.267} \\
\bottomrule
\end{tabular}
\end{minipage}%
\hfill
\begin{minipage}[t]{0.485\linewidth}
\centering
\begin{tabular}[t]{w{c}{44pt}w{c}{52pt}w{c}{30pt}w{c}{30pt}w{c}{40pt}}
\toprule
\multicolumn{5}{c}{\textbf{Indoor}} \\
\midrule
Scene & Method & PSNR $\uparrow$ & SSIM $\uparrow$ & LPIPS $\downarrow$ \\
\midrule
\multirow{6}{*}{\texttt{Bonsai}} & 2DGS & 31.40 & 0.934 & 0.203 \\
 & GOF & \rankfirst{\textbf{31.69}} & 0.942 & 0.186 \\
 & PGSR & 31.55 & \rankthird{0.945} & \rankthird{0.168} \\
 & AmbiSuR & 31.57 & 0.944 & \rankthird{0.168} \\
\cmidrule(lr){2-5}
 & \textbf{\method{}-P} & \ranksecond{31.68} & \rankfirst{\textbf{0.947}} & \rankfirst{\textbf{0.165}} \\
 & \textbf{\method{}-A} & \rankthird{31.59} & \ranksecond{0.946} & \ranksecond{0.167} \\
\midrule
\multirow{6}{*}{\texttt{Counter}} & 2DGS & 28.21 & 0.897 & 0.216 \\
 & GOF & \rankfirst{\textbf{28.79}} & 0.909 & 0.200 \\
 & PGSR & \rankthird{28.35} & \ranksecond{0.914} & \ranksecond{0.172} \\
 & AmbiSuR & 28.21 & 0.912 & \rankthird{0.174} \\
\cmidrule(lr){2-5}
 & \textbf{\method{}-P} & \ranksecond{28.49} & \rankfirst{\textbf{0.916}} & \rankfirst{\textbf{0.170}} \\
 & \textbf{\method{}-A} & 28.24 & \rankthird{0.913} & 0.175 \\
\midrule
\multirow{6}{*}{\texttt{Kitchen}} & 2DGS & 30.10 & 0.918 & 0.140 \\
 & GOF & \ranksecond{30.91} & 0.922 & 0.142 \\
 & PGSR & \rankthird{30.84} & \ranksecond{0.933} & \ranksecond{0.113} \\
 & AmbiSuR & 30.30 & \rankthird{0.929} & \rankthird{0.116} \\
\cmidrule(lr){2-5}
 & \textbf{\method{}-P} & \rankfirst{\textbf{30.94}} & \rankfirst{\textbf{0.935}} & \rankfirst{\textbf{0.109}} \\
 & \textbf{\method{}-A} & 29.89 & 0.926 & 0.120 \\
\midrule
\multirow{6}{*}{\texttt{Room}} & 2DGS & \ranksecond{30.93} & 0.915 & 0.221 \\
 & GOF & \rankfirst{\textbf{31.09}} & 0.923 & 0.208 \\
 & PGSR & \rankthird{30.30} & \ranksecond{0.928} & \rankthird{0.179} \\
 & AmbiSuR & 30.16 & \rankthird{0.927} & \ranksecond{0.178} \\
\cmidrule(lr){2-5}
 & \textbf{\method{}-P} & 30.17 & \rankfirst{\textbf{0.930}} & \rankfirst{\textbf{0.176}} \\
 & \textbf{\method{}-A} & 30.04 & \rankthird{0.927} & \ranksecond{0.178} \\
\bottomrule
\end{tabular}
\end{minipage}%
\end{table*}

\clearpage

\begin{figure*}[tp]
\centering
\includegraphics[width=\textwidth]{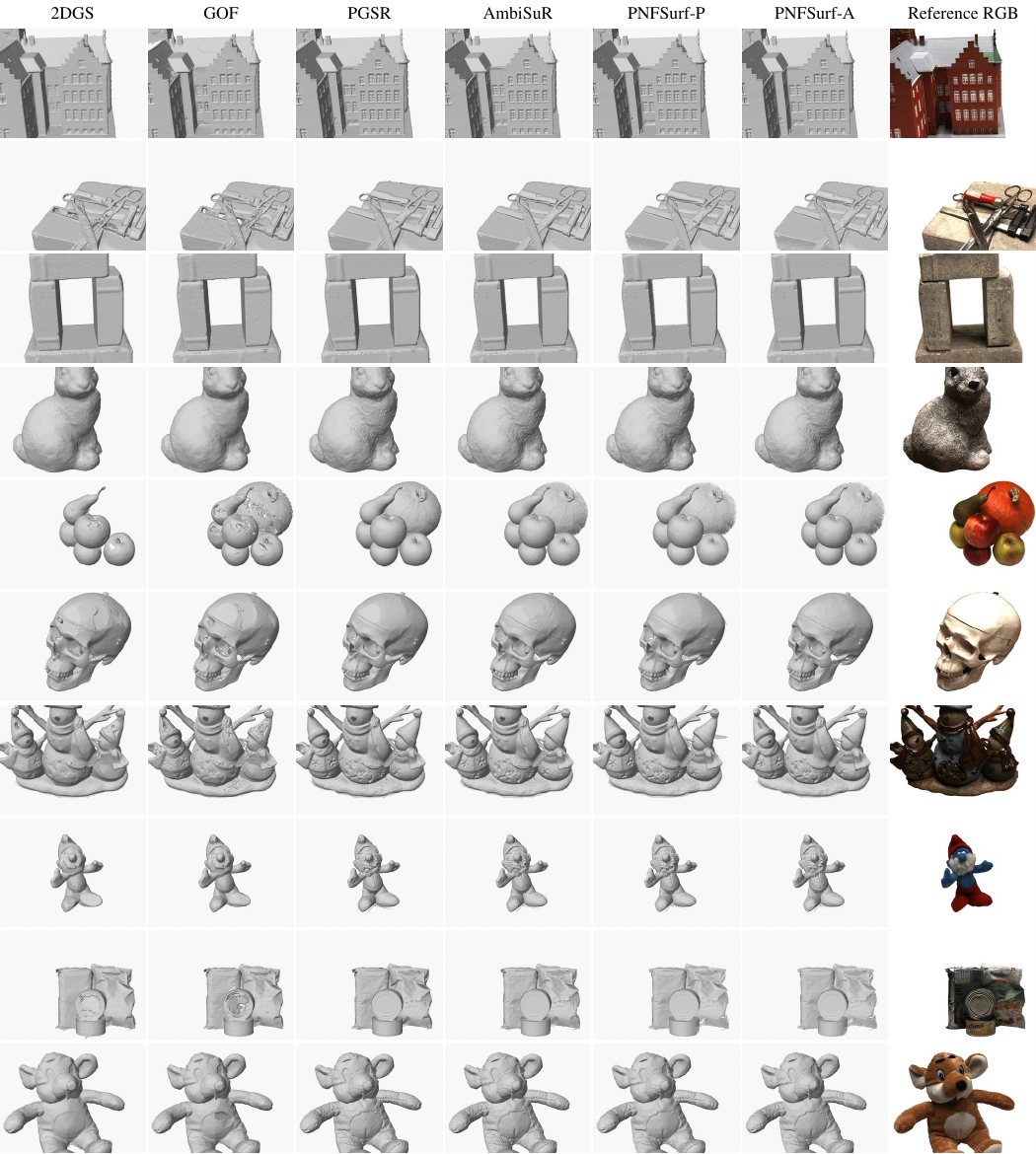}
\caption{Additional mesh comparisons on DTU. Each scan compares reconstructed surfaces from \method{}-P, \method{}-A, and the baselines under matched cameras and crops. The last column shows the reference RGB images.}
\label{fig:dtu-mesh}
\end{figure*}
\clearpage

\begin{figure*}[tp]
\centering
\includegraphics[width=0.975\textwidth]{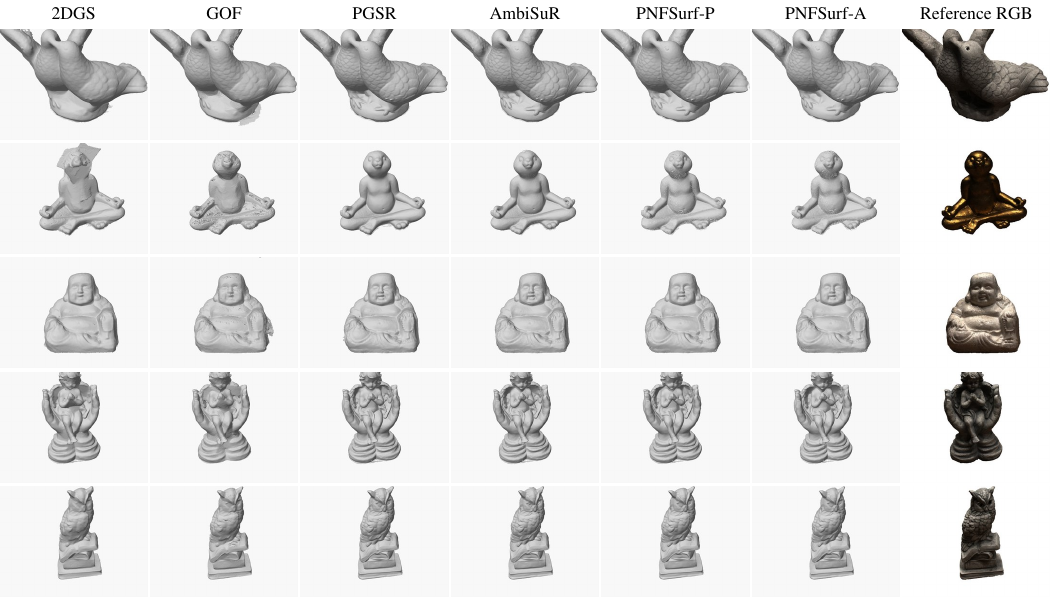}
\ContinuedFloat
\caption{Additional mesh comparisons on DTU (continued). Reconstructed surfaces and reference RGB images for the remaining scans.}
\end{figure*}

\begin{figure*}[tp]
\centering
\includegraphics[width=\textwidth]{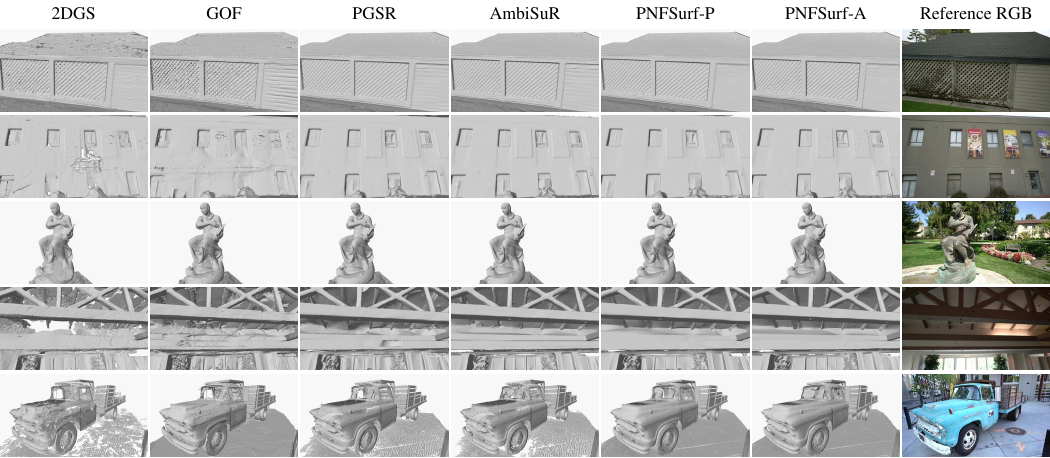}
\caption{Additional mesh comparisons on Tanks and Temples. Each row shows the same viewpoint across methods. The last column shows the reference RGB images.}
\label{fig:tnt-mesh}
\end{figure*}

\begin{figure*}[tp]
\centering
\vbox{%
  \offinterlineskip
  \hbox{\includegraphics[width=0.92\textwidth]{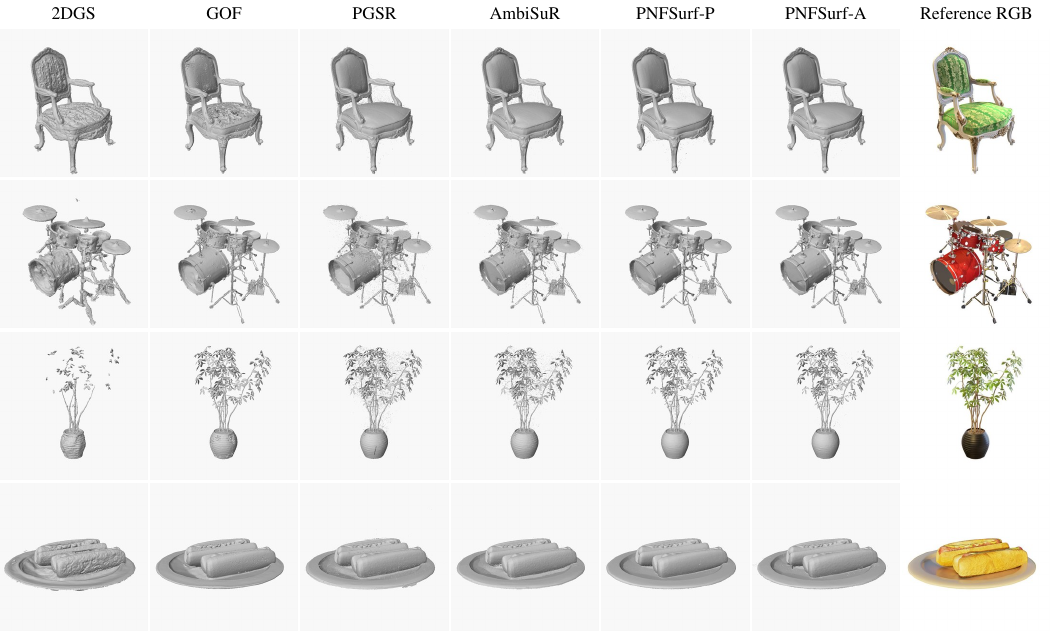}}%
  \hbox{\includegraphics[trim=0 0 0 12.5bp,clip,width=0.92\textwidth]{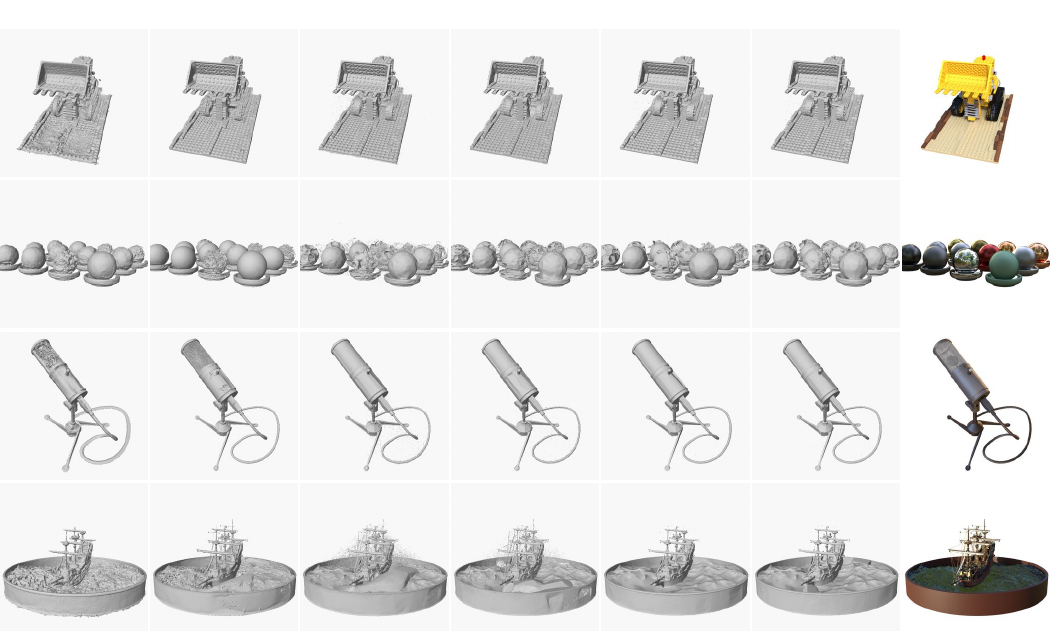}}%
}
\caption{Additional mesh comparisons on NeRF-Synthetic. The last column shows the reference RGB images.}
\label{fig:nerf-synthetic-mesh}
\end{figure*}

\clearpage

\begin{figure*}[tp]
\centering
\includegraphics[width=\textwidth]{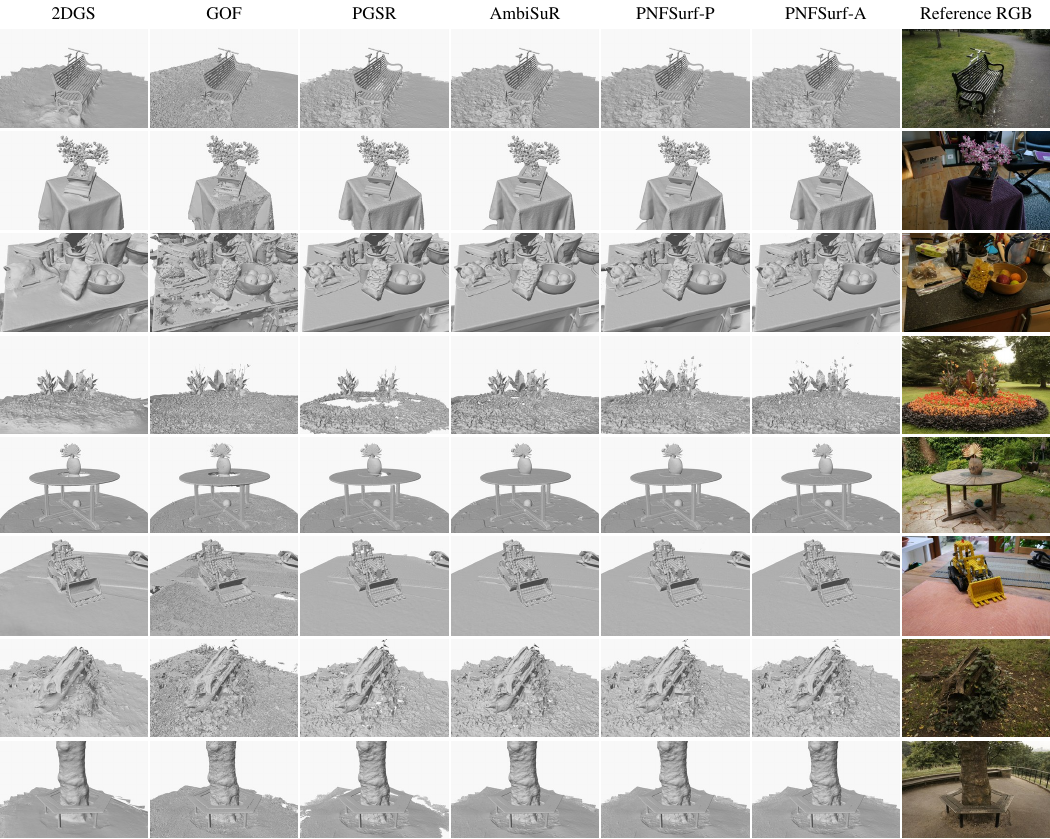}
\caption{Additional mesh comparisons on Mip-NeRF~360. Each row shows the same viewpoint across methods. The last column shows the reference RGB images.}
\label{fig:mipnerf360-mesh}
\end{figure*}

\clearpage
\endgroup

\end{document}